\documentclass[11pt,a4paper]{article}

\usepackage[margin=1in]{geometry}
\usepackage[utf8]{inputenc}
\usepackage[T1]{fontenc}
\usepackage{lmodern}
\usepackage{microtype}
\usepackage{amsmath,amssymb,amsthm}
\usepackage{booktabs}
\usepackage{tabularx}
\usepackage[skip=5pt]{caption}
\usepackage{graphicx}
\usepackage{natbib}
\usepackage{xcolor}
\usepackage{enumitem}
\usepackage[colorlinks=true,linkcolor=blue!60!black,citecolor=blue!60!black,urlcolor=blue!60!black]{hyperref}



\newtheorem{proposition}{Proposition}
\newtheorem{remark}{Remark}

\newcommand{\R}{\mathbb{R}}
\newcommand{\E}{\mathbb{E}}
\newcommand{\Prob}{\mathbb{P}}
\newcommand{\Ind}{\mathbb{I}}
\newcommand{\Dctx}{\mathcal{D}_{\mathrm{ctx}}}
\newcommand{\Dfit}{\mathcal{D}_{\mathrm{fit}}}
\newcommand{\Nev}{N_{\mathrm{ev}}}
\newcommand{\IBS}{\mathrm{IBS}}
\newcommand{\CRPS}{\mathrm{CRPS}}
\newcommand{\RMST}{\mathrm{RMST}}
\newcommand{\Dlate}{\Delta_{\mathrm{late}}}

\hypersetup{
  pdftitle={From Bounded Priors to First-Hitting-Time SDEs: Aligning Survival Foundation Models to Real-World Cohorts},
  pdfauthor={Chulong Zhang, Guang Yang, Jiaming Wu, Xiaosheng Zhuang, Jing Cai, Tian Li, Chenghao Qiu}
}

\title{\Large\bfseries
  From Bounded Priors to First-Hitting-Time SDEs:\\
  Aligning Survival Foundation Models to Real-World Cohorts}

\author{%
  \begin{minipage}[t]{\dimexpr\textwidth-2\tabcolsep\relax}
    \centering
    \large
    Chulong Zhang\textsuperscript{1}\qquad
    Guang Yang\textsuperscript{2}\qquad
    Jiaming Wu\textsuperscript{1}\\[3pt]
    Xiaosheng Zhuang\textsuperscript{3}\qquad
    Jing Cai\textsuperscript{1}\qquad
    Tian Li\textsuperscript{1,\textasteriskcentered}\qquad
    Chenghao Qiu\textsuperscript{3,\textasteriskcentered}\endgraf
    \vspace{9pt}
    \small
    \textsuperscript{1}Department of Health Technology and Informatics,\\
    The Hong Kong Polytechnic University, Hong Kong SAR, China\\[2pt]
    \textsuperscript{2}School of Computer Science and Technology, Beijing Jiaotong University, Beijing, China\\[2pt]
    \textsuperscript{3}Department of Mathematics, City University of Hong Kong, Hong Kong SAR, China\endgraf
    \vspace{7pt}
    \footnotesize
    \textsuperscript{\textasteriskcentered}Corresponding authors:
    Tian Li (\href{mailto:litian.li@polyu.edu.hk}{litian.li@polyu.edu.hk}) and
    Chenghao Qiu (\href{mailto:chenghqiu2-c@my.cityu.edu.hk}{chenghqiu2-c@my.cityu.edu.hk}).
  \end{minipage}%
}

\date{}

\begin{document}

\maketitle
\begingroup
  \renewcommand{\thefootnote}{}
  \footnotetext[0]{arXiv preprint. Reproducible evaluation scripts and benchmark artifacts will be released upon publication.}
\endgroup

\begin{abstract}
Prior-data fitted networks (PFNs) amortize Bayesian survival estimation via offline forward simulation---bypassing ill-posed per-cohort inverse fitting---yet current pretrained survival PFNs predominantly sample event times directly from bounded-support ($\Prob(T^* \le b) = 1$) or strictly proper ($\Prob(T^* < \infty) = 1$) distribution families, assigning zero prior probability to long-term survivor plateaus and diverging across sparse late tails. Shifting prior design from prescribing closed-form survival curves directly to projecting a latent health-reserve process onto an absorbing failure boundary, we introduce a continuous-time first-hitting-time stochastic differential equation (FHT SDE) prior---blending bounded priors with exact closed-form hitting times of a drifted Wiener diffusion in multimodal operational time. Through a continuous drift phase transition onto the compactified half-line $(0, \infty]$, this boundary projection unifies conventional decay, heavy tails, crossing curves, multimodal hazards, and improper cure plateaus ($\Prob(T^* = \infty \mid x) > 0$) without discretization error, supervised via cure-compatible latent-time bounded-grid CRPS on an open-ended terminal bin. Controlled $\mathrm{Bias}^2$--Variance decompositions reveal an inherent marginalization trade-off governed by observed event count $\Nev$: when events are plentiful, observations constrain the marginal trajectory and the FHT SDE prior eliminates the asymptotic support bias of bounded priors; when events are scarce, sparse censored endpoints admit wide families of tail mechanisms, inflating posterior marginalization variance and over-retaining tail mass on uncured cohorts. Guided by this mechanism, we combine frozen bounded and FHT SDE experts via evidence-adaptive Generalized-Bayes shrinkage pooling and post-pooling recalibration, shrinking scarce-event or uncured cohorts toward the low-variance bounded prior while releasing the FHT SDE expert when out-of-fold proper-score evidence supports it. Across $2{,}272$ synthetic benchmarks (including independent non-FHT mechanisms) and 63 real-world cohorts against 11 classical, tuned-tree, and foundation baselines, our framework outperforms both single-model constituents and all external baselines, achieving the lowest multi-horizon IBS ($0.1393$) and strongest calibration ($94.9\%$ pass rate) with fast, zero-gradient inference.
\end{abstract}

\section{Introduction}
\label{sec:intro}

Predicting a full, calibrated individual survival distribution $\hat{S}(t \mid x) = \Prob(T^* > t \mid X = x)$ from tabular covariates is central to clinical prognosis, health technology assessment, and industrial reliability engineering \citep{haider2020effective,latimer2013survival}.
Unlike standard regression or classification, time-to-event observations are routinely coarsened by right-censoring, and real-world cohorts span orders of magnitude in sample size, censoring intensity, hazard modality, and the fraction of long-term survivors.
Conventional pipelines fit and tune an estimator separately on each target cohort---ranging from semi-parametric Cox proportional-hazards regression \citep{cox1972regression} and random survival forests \citep{ishwaran2008random} to neural survival models---demanding substantial per-dataset effort while remaining fragile when observed events are scarce \citep{harrell2015regression}.
More fundamentally, although failure and mortality naturally arise from an unobserved latent health process deteriorating toward a critical threshold \citep{lee2006threshold}, standard survival tables record no intermediate longitudinal trajectories---only static baseline covariates paired with a single right-censored endpoint $(T, \Delta)$.
Inverting this many-to-one boundary projection on an individual cohort---attempting to disentangle initial reserve, drift rate, non-linear time warping, and long-term cure fractions from a single coarsened marginal endpoint---constitutes a severely ill-posed inverse problem under finite follow-up \citep{lee2006threshold,rutherford2020nice}.

Motivated by the success of prior-data fitted networks (PFNs) and tabular foundation models in classification and regression \citep{muller2022transformers,nagler2023statistical,hollmann2025accurate,qu2025tabicl}, recent studies have brought amortized in-context Bayesian inference to right-censored survival analysis \citep{qi2026survivalpfn,seletkov2026sic,bohm2026survpfn,lyu2026survfm,kim2026tfm4survival,alberge2026survicl}.
Beyond eliminating per-dataset gradient optimization and hyperparameter search, this paradigm fundamentally reverses the asymmetry between forward simulation and inverse estimation.
Rather than inverting latent parameters from right-censored marginals on each cohort, pretraining constructs the complete joint generative law offline---sampling latent data-generating mechanisms, uncensored event times, and censoring processes in the well-posed forward direction.
At test time, conditioned directly on a target cohort's context set $\Dctx$, the Transformer amortizes Bayesian marginalization across all observationally compatible mechanisms in function space, outputting a unique posterior predictive marginal survival curve in a single zero-gradient forward pass.

\begin{figure}[t]
  \centering
  \includegraphics[width=\textwidth]{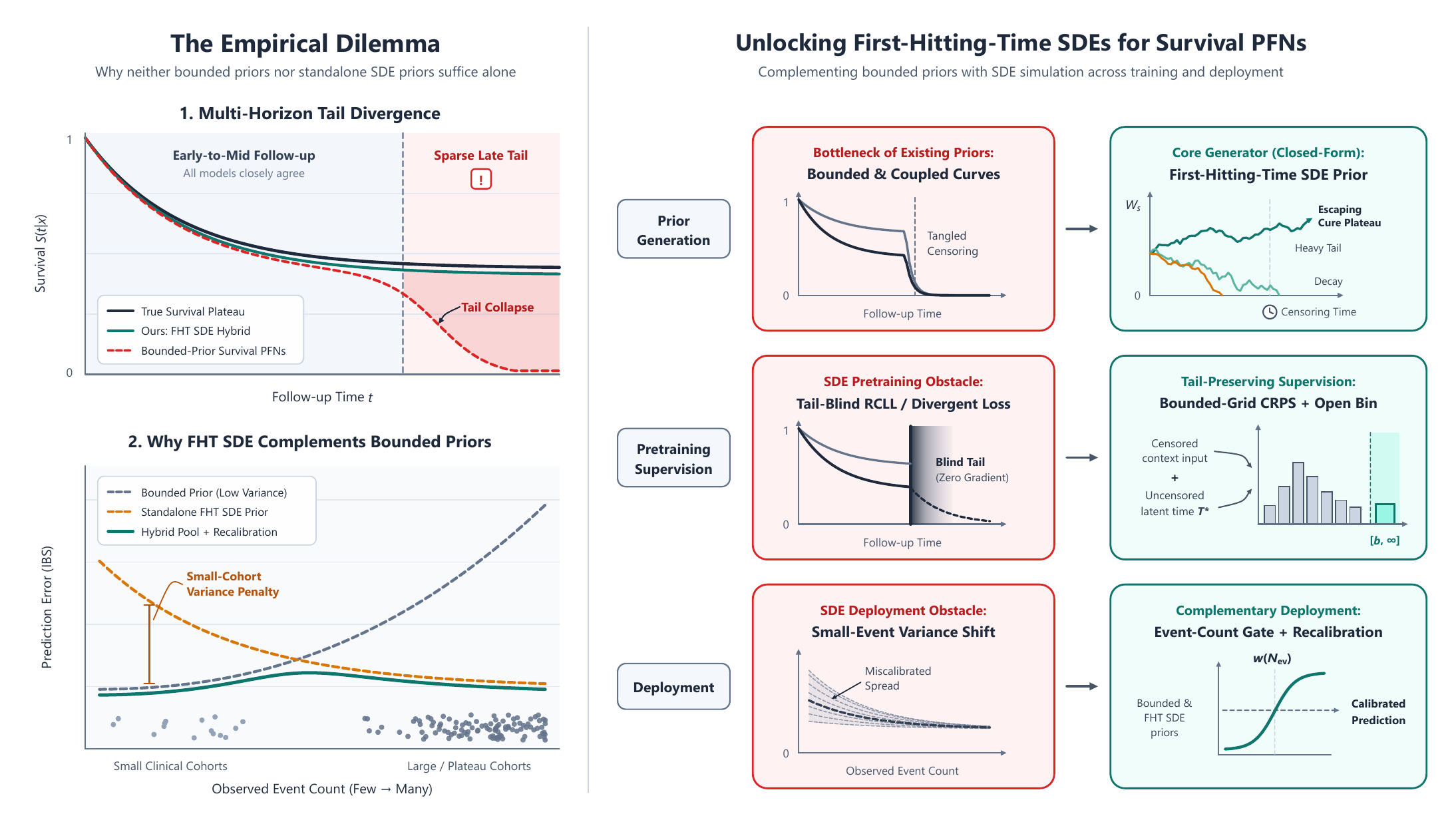}
  \caption{Motivation, two-regime empirical dilemma, and statistical alignment for unlocking first-hitting-time SDEs in survival PFNs.
  \emph{Left (The Empirical Dilemma):} (1)~Bounded-support and proper-only survival foundation models track ground truth closely through early-to-mid follow-up yet suffer sharp tail collapse across sparse late-follow-up plateaus; (2)~replacing a bounded prior with a standalone FHT SDE prior reverses the error profile---improving large plateau cohorts while inflicting a small-cohort variance penalty---whereas an evidence-adaptive hybrid pool with recalibration hugs the lower error envelope across all event counts.
  \emph{Right (Unlocking First-Hitting-Time SDEs for Survival PFNs):} Complementing bounded priors with closed-form FHT SDE simulation pairs the stochastic-process generator with cure-compatible latent-time bounded-grid CRPS supervision and complementary evidence-adaptive pooled deployment (\texttt{Static}, \texttt{OOF-GBMA}, \texttt{OOF-Stack}) with post-pooling recalibration (alongside finite-horizon RMST evaluation).}
  \label{fig:overview}
\end{figure}

Despite unlocking forward joint simulation, current survival foundation models remain constrained in how they represent long-horizon event dynamics: adaptations of general tabular foundation models operate only within finite truncation windows \citep{kim2026tfm4survival,lyu2026survfm}, while dedicated survival-pretrained PFNs predominantly sample event times directly from prescribed algebraic or parametric survival curves rather than latent boundary-hitting dynamics.
Specifically, three probability support classes must be distinguished:
(i)~\emph{bounded-support distributions}, where $\Prob(T^* \le b \mid x) = 1$ for a finite upper cutoff $b < \infty$, as in the default monotone Bernstein survival-distribution prior of the released \texttt{SurvivalPFN} checkpoint \citep{qi2026survivalpfn};
(ii)~\emph{unbounded but strictly proper distributions}, which span $(0, \infty)$ yet enforce almost-sure eventual failure $\Prob(T^* < \infty \mid x) = 1$ ($\lim_{t \to \infty} S(t \mid x) = 0$), as in Freiburg \texttt{SurvPFN} \citep{bohm2026survpfn} (which samples Weibull times with per-subject shapes on $50\%$ of tasks to allow crossing curves), \texttt{SIC} \citep{seletkov2026sic}, and \texttt{SurvICL} \citep{alberge2026survicl} (whose single-index proportional-odds prior forbids crossing trajectories); and
(iii)~\emph{improper distributions with a cure atom}, where $\Prob(T^* = \infty \mid x) = \pi(x) > 0$ on the compactified half-line $(0, \infty]$ yields an asymptotic long-term survivor plateau $\lim_{t \to \infty} S(t \mid x) = \pi(x) > 0$ \citep{amico2018cure,peng2021cure}.
Because mainstream pretrained survival PFNs draw exclusively from the first two classes, their priors assign zero probability to genuine cure atoms and lack a unified stochastic-process mechanism coupling heavy tails, endogenous crossing curves, and multi-wave hazards.
Auditing 63 deduplicated real-world cohorts across progressively longer horizons exposes the resulting two-sided empirical dilemma: existing survival foundation models rival strong tree ensembles through early-to-mid follow-up yet diverge sharply across sparse late tails and survivor plateaus such as industrial hard-drive failure (\texttt{hdfail}; Figure~\ref{fig:hdfail}), whereas naively replacing a bounded prior with a broad tail-aware prior inflates posterior marginalization variance on small clinical cohorts where late-horizon evidence is scarce (Figure~\ref{fig:overview}, left).

To relax these distributional restrictions without sacrificing tractable pretraining, we shift synthetic prior design from prescribing failure timestamps directly to projecting a latent stochastic process onto an absorbing failure boundary, introducing a structured \emph{continuous-time first-hitting-time stochastic differential equation (FHT SDE) prior} blended with the base bounded prior (Figure~\ref{fig:overview}, right).
Grounded in threshold regression \citep{lee2006threshold}, we model an individual's latent health reserve as a drifted Wiener diffusion evolving above a zero-reserve barrier along a multimodal internal \emph{operational time} clock decoupled from calendar time, defining latent failure time as the first-hitting stopping-time functional $T^* = \inf\{t > 0 : Y(t) \le 0\}$ on $(0, \infty]$.
This boundary-projection geometry induces a natural dynamical phase transition through a single covariate-dependent drift parameter: negative drift toward the barrier yields proper inverse Gaussian decay, critical zero drift yields heavy-tailed $\alpha = 1/2$ L\'evy decay, and positive drift away from the barrier allows trajectories to escape indefinitely, endogenously generating improper cure plateaus ($\Prob(T^* = \infty \mid x) > 0$) without stitching separate classification and survival models.
Simultaneously, decoupling initial health reserve from drift produces endogenous crossing survival curves, while operational-time warping separates \emph{whether} failure eventually occurs from \emph{when} hazard waves peak.
Crucially, because this diffusion admits exact closed-form hitting-time laws, forward pretraining samples continuous-time outcomes directly with zero numerical SDE discretization error and causally isolated censoring, while test-time PFN inference marginalizes over non-identifiable latent trajectories in zero gradient steps.

Relaxing prior support onto the compactified half-line $(0, \infty]$, however, surfaces three coupled statistical challenges that bounded priors previously concealed, motivating our statistical alignment framework:
\begin{enumerate}[leftmargin=*,itemsep=2pt]
  \item \emph{Cure-compatible latent supervision on compactified grids.} Observed right-censored likelihoods cannot identify survival mass beyond the censoring support and suffer finite-context censoring tilt \citep{jonkers2026proper}, whereas standard unbounded continuous CRPS and high-quantile pinball losses diverge to infinity when the SDE generator produces cured outcomes ($T^* = \infty$) \citep{alberge2026survicl}. Exploiting complete latent simulator outcomes during pretraining, we equip a finite output grid with an open-ended terminal bin $[b_{K-1}, \infty]$ that compactly absorbs post-grid and infinite survival mass, pairing threshold-weighted bounded-grid CRPS \citep{gneiting2011comparing} with lightweight open-bin histogram smoothing so cure atoms yield finite, proper gradients alongside distance-sensitive interior $L^2$ geometry.
  \item \emph{Controlling finite-sample marginalization variance via shrinkage pooling.} In right-censored cohorts, effective statistical evidence scales with the observed event count $\Nev$ rather than total sample size \citep{harrell2015regression}. When $\Nev$ is large, observations tightly constrain the marginal trajectory and the FHT SDE prior eliminates the asymptotic misspecification bias of bounded priors; when $\Nev$ is small, sparse censored endpoints are compatible with wide families of heavy-tailed and cure mechanisms, inflating posterior marginalization variance \citep{rutherford2020nice}---while single-checkpoint dynamic-context scaling faces an irreducible small-versus-large-cohort Pareto trade-off. We therefore combine frozen bounded and FHT SDE experts via an evidence-adaptive linear opinion pool---using either an analytic $\Nev$ gate or fit-only out-of-fold IPCW-IBS Generalized-Bayes model averaging (\texttt{OOF-GBMA}) and regularized convex stacking (\texttt{OOF-Stack})---followed by post-pooling recalibration \citep{ranjan2010combining,qi2024conditional}, automatically shrinking scarce-event or strictly uncured cohorts toward the low-variance bounded prior while releasing the FHT SDE prior when out-of-fold evidence supports it.
  \item \emph{Plateau-compatible evaluation.} Whenever long-term survivor plateaus exceed $50\%$, median survival time becomes infinite and collapses low-risk subjects into tied rankings. Pairing multi-horizon IBS and distributional calibration (D-calibration; \citealp{haider2020effective}) with finite-horizon restricted mean survival time (RMST) concordance \citep{royston2013restricted,lillelund2026position} restores bounded, order-preserving discrimination, enabling rigorous verification across $2{,}272$ homologous and independent non-FHT synthetic tasks and 63 real-world cohorts against 11 external baselines at $0.174\,\mathrm{s}$ median GPU latency.
\end{enumerate}

In summary, this paper makes four contributions:
\begin{enumerate}[leftmargin=*,itemsep=2pt]
  \item \textbf{Closed-form FHT SDE boundary-projection prior.} We introduce a task-level mixture prior blending bounded curves with exact first-hitting-time sampling of a drifted Wiener SDE in multimodal operational time, unifying conventional decay, heavy-tailed L\'evy decay, crossing survival curves, and improper cure plateaus on $(0, \infty]$ via a continuous drift phase transition with zero numerical discretization error and causally isolated censoring.
  \item \textbf{Compactified cure-compatible supervision theory and objective.} We formalize post-follow-up non-identifiability and finite-context censoring confounding under observed right-censored likelihoods, establish grid-$L^2$ projection optimality and cure compatibility for threshold-weighted bounded-grid CRPS on an open-ended terminal bin $[b_{K-1}, \infty]$, and verify both censoring confounding and single-factor loss attribution through matched synthetic ablations.
  \item \textbf{Variance-controlled Generalized-Bayes shrinkage pooling and recalibration.} Revealing via exact $\mathrm{Bias}^2$--Variance decompositions and dynamic-context ablations why expressive tail priors trade lower large-event bias against higher small-event marginalization variance, we pair frozen bounded and FHT SDE experts through analytic event-count gating and fit-only out-of-fold IPCW-IBS pooling (\texttt{OOF-GBMA}, \texttt{OOF-Stack}) with post-pooling recalibration, achieving Pareto-consistent gains while preserving zero-gradient inference.
  \item \textbf{Mechanistic attribution and 63-cohort multi-horizon validation.} Across $2{,}272$ synthetic tasks (including $480$ independent non-FHT benchmarks) and 63 real-world cohorts against 11 classical, tuned-tree, and foundation baselines (including \texttt{RSF-Tuned}, \texttt{GBSA-Tuned}, and \texttt{SurvFM+MTLR}), our framework attains state-of-the-art multi-horizon IBS ($0.1393$) and D-calibration ($94.9\%$ pass rate) with verified multi-seed stability ($\pm 0.00014$ IBS) and order-preserving RMST discrimination.
\end{enumerate}

The remainder of the paper is organized as follows.
Section~\ref{sec:related} situates our work within survival foundation models, threshold regression, proper scoring rules, and forecast pooling.
Section~\ref{sec:fht-sde} introduces our first-hitting-time SDE prior paradigm and contrasts boundary-hitting projection with bounded survival priors.
Section~\ref{sec:unlocking} develops the compactified supervision, shrinkage pooling, and plateau-compatible evaluation designs required to unlock FHT SDE priors across heterogeneous cohorts.
Section~\ref{sec:synthetic} validates prior--supervision attribution and $\mathrm{Bias}^2$--Variance mechanisms on controlled synthetic benchmarks, Section~\ref{sec:realworld} evaluates the complete framework across 63 real-world cohorts, and Sections~\ref{sec:limitations}--\ref{sec:conclusion} discuss limitations and conclude.

\section{Related Work}
\label{sec:related}

\paragraph{Prior-data fitted networks and survival foundation models.}
Prior-data fitted networks (PFNs) train a Transformer over synthetic tasks drawn from a generative prior so that a single forward pass approximates the Bayesian posterior predictive marginal distribution, replacing per-dataset inverse optimization with amortized in-context marginalization \citep{muller2022transformers,nagler2023statistical}.
Following the strong tabular performance of TabPFN \citep{hollmann2025accurate} and TabICL \citep{qu2025tabicl}, two lines of survival foundation models have emerged.
Along the dedicated survival-pretraining route, \citet{qi2026survivalpfn} introduce \texttt{SurvivalPFN} and explore several synthetic prior families---including monotone Bernstein survival-distribution maps, Weibull/log-normal mixtures, and composite priors---together with multiple query supervision modes.
Their default training configuration and publicly released checkpoint (\texttt{survivalpfn\_v0.1}) adopt the bounded Bernstein survival-distribution prior ($\Prob(T^* \le b) = 1$) under dual event/censoring right-censored discrete negative log-likelihood (\texttt{query\_strategy="both"} on observed $\min(E^*, C^*)$); while multi-dimensional Bernstein maps flexibly capture non-proportional trajectories inside $[0, b]$, this default bounded prior cannot preserve event times beyond $b$ and excludes cure atoms.
\texttt{SIC} \citep{seletkov2026sic} pretrains on a proper extended-hazard synthetic prior and augments its censored likelihood with a pairwise ranking loss, trading away probabilistic calibration; notably, \citet{seletkov2026sic} also observe that scaling pretraining toward larger cohorts degrades error on small clinical datasets.
Freiburg \texttt{SurvPFN} \citep{bohm2026survpfn} pretrains on structural causal models with unbounded Weibull event times, introducing subject-specific Weibull shape parameters with $50\%$ probability---thereby breaking proportional hazards and permitting crossing survival curves---under an IPCW-weighted right-censored likelihood with optional ranking regularization; however, Weibull distributions remain strictly proper ($\Prob(T^* < \infty) = 1$), assigning zero probability to cure atoms ($\Prob(T^* = \infty) > 0$) and lacking operational-time multi-wave decoupling.
Most closely related in latent-time supervision, \texttt{SurvICL} \citep{alberge2026survicl} introduces an unbounded proper proportional-odds synthetic prior and trains against uncensored latent event times using a multi-quantile pinball loss; however, single-index proportional-odds curves remain strictly non-crossing for distinct risk scores, and uncompactified pinball loss diverges at quantiles $\tau > 1 - \pi(x)$ whenever a subject has a positive cure probability $\pi(x) = \Prob(T^* = \infty \mid x) > 0$.
Along the adaptation route without dedicated survival pretraining, \citet{kim2026tfm4survival} reduce survival estimation to discrete-time binary classification over finite horizons, while \texttt{SurvFM} \citep{lyu2026survfm} regresses truncated RMST pseudo-observations via TabPFN or TabICL; in Section~\ref{sec:realworld}, we additionally evaluate equipping frozen TabPFN and TabICL representations with per-dataset trainable multi-task logistic regression (\texttt{MTLR}) survival heads, revealing a sharp sample-size divide between large-cohort gains and small-cohort overfitting.
Table~\ref{tab:model-taxonomy} summarizes these distinctions.
Our work complements this literature by shifting synthetic prior generation from prescribed bounded or proper curves to latent boundary-hitting SDE projection on the compactified half-line $(0, \infty]$---explicitly unifying heavy tails, endogenous crossing curves, and cure atoms ($\Prob(T^* = \infty \mid x) > 0$)---and coordinating it with cure-compatible grid supervision and variance-controlled pooled deployment.

\begin{table}[t]
\centering
\caption{Taxonomy of contemporary survival foundation models across evaluated versions, synthetic prior support, crossing curves, cure atoms ($\Prob(T^* = \infty) > 0$), pretraining supervision, and tail representation. \textsuperscript{$a$}\citet{qi2026survivalpfn} also explore proper Weibull/log-normal mixtures; our bounded-prior critique targets the default Bernstein prior and released \texttt{v0.1} checkpoint. \textsuperscript{$b$}\texttt{SurvivalPFN} also supports a non-default \texttt{random} latent HL-Gaussian mode.}
\label{tab:model-taxonomy}
\scriptsize
\setlength{\tabcolsep}{3pt}
\renewcommand{\arraystretch}{1.05}
\begin{tabularx}{\textwidth}{
  >{\raggedright\arraybackslash}p{0.155\textwidth}
  >{\raggedright\arraybackslash}X
  >{\centering\arraybackslash}p{0.105\textwidth}
  >{\centering\arraybackslash}p{0.080\textwidth}
  >{\raggedright\arraybackslash}p{0.185\textwidth}
  >{\raggedright\arraybackslash}p{0.165\textwidth}
}
\toprule
Model (Version) & Synthetic Prior \& Support Class & Crossing? & Cure? & Pretraining Supervision & Terminal / Tail Rule \\
\midrule
\texttt{SurvivalPFN} (\texttt{v0.1}; \citealp{qi2026survivalpfn}) & Bounded Bernstein survival prior ($\Prob(T^* \le b)=1$)\textsuperscript{$a$} & Yes (Bernstein) & No ($0$) & Obs.\ $(T,\Delta)$ dual discrete RCLL\textsuperscript{$b$} & $1024$-bin grid; $\approx 0$ mass past $b$ \\
\addlinespace[1.5pt]
\texttt{SIC} \citep{seletkov2026sic} & Proper extended-hazard prior ($\Prob(T^* < \infty)=1$) & Yes & No ($0$) & Obs.\ $(T,\Delta)$ NLL + ranking loss & Piecewise grid; no cure atom \\
\addlinespace[1.5pt]
Freiburg \texttt{SurvPFN} \citep{bohm2026survpfn} & Unbounded proper Weibull SCM ($\Prob(T^* < \infty)=1$) & Yes ($50\%$ $k_i$) & No ($0$) & Obs.\ $(T,\Delta)$ IPCW NLL (+ rank) & Proper decay ($\lim_{t\to\infty}\hat{S}=0$) \\
\addlinespace[1.5pt]
\texttt{SurvFM} \citep{lyu2026survfm} & General tabular prior (\texttt{TabPFN}/\texttt{TabICL}); finite window & Per-horizon & No & Truncated RMST (or fitted MTLR) & Horizon-wise + isotonic proj. \\
\addlinespace[1.5pt]
\texttt{SurvICL} \citep{alberge2026survicl} & Unbounded proper proportional-odds ($\Prob(T^* < \infty)=1$) & No (PO) & No ($0$) & Latent $T^*$ pinball (diverges at $\infty$) & Finite quantile grid $\{S^{-1}(\tau_m)\}$ \\
\addlinespace[1.5pt]
\textbf{Ours (\texttt{FHT-CRPS} + \texttt{Pool})} & $50/50$ bounded + FHT SDE on $(0,\infty]$ ($\Prob(T^*=\infty)=\pi(x)\ge 0$) & \textbf{Yes} ($(y_0,\mu)$) & \textbf{Yes} ($\mu>0$) & Latent $(E^*,C^*)$ grid CRPS + $0.1$ HL & Open $[b_{K-1},\infty]$ + OOF pool \& recal. \\
 
\bottomrule
\end{tabularx}
\end{table}

\paragraph{Threshold regression, continuous-time survival dynamics, and cure extrapolation.}
Modeling failure times mechanistically as the first passage of a latent health or degradation process to an absorbing boundary originates in classical process-based hazard theory and threshold regression \citep{aalen2001understanding,lee2006threshold}.
Crucially, \citet{aalen2001understanding} and \citet{lee2006threshold} show that when longitudinal intermediate biomarkers are unavailable and only static baseline covariates with a single right-censored endpoint are observed, latent initial reserve, drift rate, and non-linear operational-time transformations are structurally non-identifiable from marginal survival curves alone---forcing classical single-cohort estimators to freeze parametric time clocks or impose restrictive linear links.
Similarly, continuous-time neural differential-equation survival models such as \texttt{SODEN} \citep{tang2022soden} still solve an inverse estimation problem from scratch on each target cohort via numerical ODE solvers and gradient descent, remaining vulnerable to small-sample overfitting when observed events are scarce.
Long-term survivor plateaus and multimodal hazards also motivate classical mixture and promotion-time cure models \citep{amico2018cure,peng2021cure,latimer2013survival}, where NICE Technical Support Document 21 \citep{rutherford2020nice} highlights why standard proper curves misrepresent immuno-oncology plateaus while simultaneously warning against fitting unconstrained cure models to small or immature cohorts where plateau height cannot be separated from censoring.
Our framework resolves both tensions by repurposing operational-time drifted Wiener FHT SDEs from a per-cohort inverse regression model into an offline closed-form PFN task meta-prior---sampling exact hitting times across proper inverse Gaussian decay, heavy-tailed L\'evy decay, crossing trajectories, and improper cure atoms without numerical SDE discretization error, while controlling small-cohort marginalization variance via downstream shrinkage pooling.

\paragraph{Proper scoring rules, shrinkage pooling, and survival calibration.}
Strictly proper scoring rules incentivize honest probabilistic forecasts \citep{gneiting2007strictly}, and \citet{gneiting2011comparing} introduced threshold- and quantile-weighted CRPS to localize strictly proper evaluation onto bounded regions.
Our bounded-grid CRPS \eqref{eq:bounded-crps} is a uniformly threshold-weighted CRPS on $[b_0, b_{K-1}]$ paired with an open-ended terminal bin $[b_{K-1}, \infty]$, preserving finite, grid-proper gradients on the compactified half-line $(0, \infty]$ when cure atoms $\Prob(T^* = \infty) > 0$ are present.
For right-censored data, \citet{avati2020countdown} proposed Survival-CRPS, while \citet{rindt2022survival}, \citet{yanagisawa2023proper}, and \citet{jonkers2026proper} proved that observed-data proper scores identify the survival law only within the censoring support; our analysis extends this principle to simulation-based meta-learning, explaining why observed-RCLL pretraining loses post-follow-up tail mass and suffers finite-context censoring tilt.
At deployment, we draw on Generalized-Bayes proper-score model averaging and convex forecast pooling to trade off the low small-sample variance of bounded priors against the low asymptotic tail bias of FHT SDE priors across event counts $\Nev$.
Because linear opinion pools generally lose calibration even when individual experts are calibrated \citep{ranjan2010combining}, we adapt censored conformal survival distribution calibration \citep{qi2024conformalized,qi2024conditional} into an event-count-shrunk post-pooling recalibrator, and evaluate predictions across multi-horizon IBS \citep{graf1999assessment}, D-calibration \citep{haider2020effective}, and plateau-compatible finite-horizon RMST concordance \citep{royston2013restricted,lillelund2026position}.

\section{First-Hitting-Time SDE Simulation for Survival Priors}
\label{sec:fht-sde}

\subsection{Amortized Marginalization on \texorpdfstring{$(0, \infty]$}{(0, infinity]} and Limits of Prescribed Curve Priors}

Let $X \in \R^d$ denote baseline tabular covariates and let $T^* \in \overline{\R}_+ := (0, \infty] = (0, \infty) \cup \{\infty\}$ denote the latent event time defined on the one-point compactified positive half-line, where the point at infinity $\{T^* = \infty\}$ represents non-susceptible or permanently cured individuals.
Under right-censoring by $C \in (0, \infty)$, an analyst observes only coarsened endpoints $(T, \Delta)$ with $T = \min(T^*, C)$ and $\Delta = \Ind(T^* \le C)$.
In a prior-data fitted survival network, a synthetic task is generated offline by drawing a latent data-generating mechanism $\theta \sim \Pi$ from a meta-prior $\Pi$, sampling a finite observed context cohort $\Dctx = \{(X_i, T_i, \Delta_i)\}_{i=1}^{n}$, and predicting the conditional survival distribution of $T_*^*$ for a query subject $X_*$.
The Bayes-optimal predictive target is the posterior predictive marginal survival function
\begin{equation}
  S_{\Pi}(t \mid X_*, \Dctx)
  \;=\;
  \Prob_{\Pi}(T_*^* > t \mid X_*, \Dctx)
  \;=\;
  \int S_{\theta}(t \mid X_*)\, \Pi(d\theta \mid \Dctx),
  \label{eq:bayes-posterior}
\end{equation}
where $S_{\theta}(t \mid x) = \Prob(T^* > t \mid X = x, \theta)$ satisfies $\lim_{t \to \infty} S_{\theta}(t \mid x) = \Prob(T^* = \infty \mid X = x, \theta) = \pi_{\theta}(x) \ge 0$.

Equation~\eqref{eq:bayes-posterior} clarifies why prior-fitted amortization unlocks mechanistic latent-process models that are intractable for classical single-cohort estimation.
When only static baseline covariates and a single right-censored endpoint $(T_i, \Delta_i)$ are observed without intermediate longitudinal biomarkers, the inverse mapping from marginal survival data back to latent trajectory parameters $\theta$ (initial reserve, drift rate, and non-linear time warping) is many-to-one and structurally non-identifiable \citep{aalen2001understanding,lee2006threshold}, causing per-cohort maximum-likelihood or differential-equation fitting to become ill-posed when events are scarce.
Computing the marginal predictive target \eqref{eq:bayes-posterior}, however, never requires $\theta$ to be point-identifiable: as long as the joint generative law $(\theta, T^*, C)$ can be simulated accurately in the forward direction during pretraining, integrating $S_{\theta}(t \mid X_*)$ over the entire equivalence class of mechanisms weighted by $\Pi(d\theta \mid \Dctx)$ yields a unique, well-posed marginal survival curve, naturally converting parameter non-identifiability into calibrated epistemic tail uncertainty.

At the same time, \eqref{eq:bayes-posterior} implies that every survival prediction spans two distinct information regimes: the early-to-mid follow-up window, where dense event and at-risk counts tightly constrain $\Pi(d\theta \mid \Dctx)$, and the sparse late or post-follow-up tail, where the risk set thins out and predictions revert toward the Inductive bias of $\Pi$.
Existing survival foundation models remain restrictive in this tail regime: adaptations of general tabular foundation models operate only within truncated horizons \citep{kim2026tfm4survival,lyu2026survfm}, whereas dedicated survival-pretrained PFNs draw $\theta$ exclusively from prescribed survival curves without cure atoms---either \emph{bounded-support} priors enforcing $\Prob_\theta(T^* \le b \mid x) = 1$ ($\lim_{t \to b} S_\theta(t \mid x) = 0$, as in the default monotone Bernstein prior of released \texttt{SurvivalPFN}; \citealp{qi2026survivalpfn}) or \emph{unbounded strictly proper} priors enforcing $\Prob_\theta(T^* < \infty \mid x) = 1$ ($\lim_{t \to \infty} S_\theta(t \mid x) = 0$, as in \texttt{SIC}, \citealp{seletkov2026sic}; Freiburg \texttt{SurvPFN}, \citealp{bohm2026survpfn}; and \texttt{SurvICL}, \citealp{alberge2026survicl}).
Because $\Pi(\{\theta : \pi_\theta(x) > 0\}) = 0$ under both classes---and single-index proportional-hazards \citep{cox1972regression} or proportional-odds \citep{alberge2026survicl} laws further forbid crossing curves---a network pretrained solely on bounded or proper-only priors systematically pulls late survival plateaus toward zero under heavy right-censoring.

\subsection{Drifted Wiener SDEs in Multimodal Operational Time}
\label{sec:fht-prior}

To relax these support and shape restrictions from first principles, we shift synthetic prior design from prescribing closed-form timestamp curves directly to projecting a continuous-time latent health process onto an absorbing failure boundary.
Specifically, we introduce a \emph{first-hitting-time stochastic differential equation (FHT SDE)} task generator rooted in threshold regression \citep{aalen2001understanding,lee2006threshold} and blend it at the task level ($50/50$) with the base bounded survival prior so that conventional monotone cohorts remain anchored while heavy-tail and plateau regimes receive positive prior mass (Figure~\ref{fig:framework}, Stage~1; full hyperparameters in Appendix~\ref{app:impl}).

\begin{figure}[t]
  \centering
  \includegraphics[width=\textwidth]{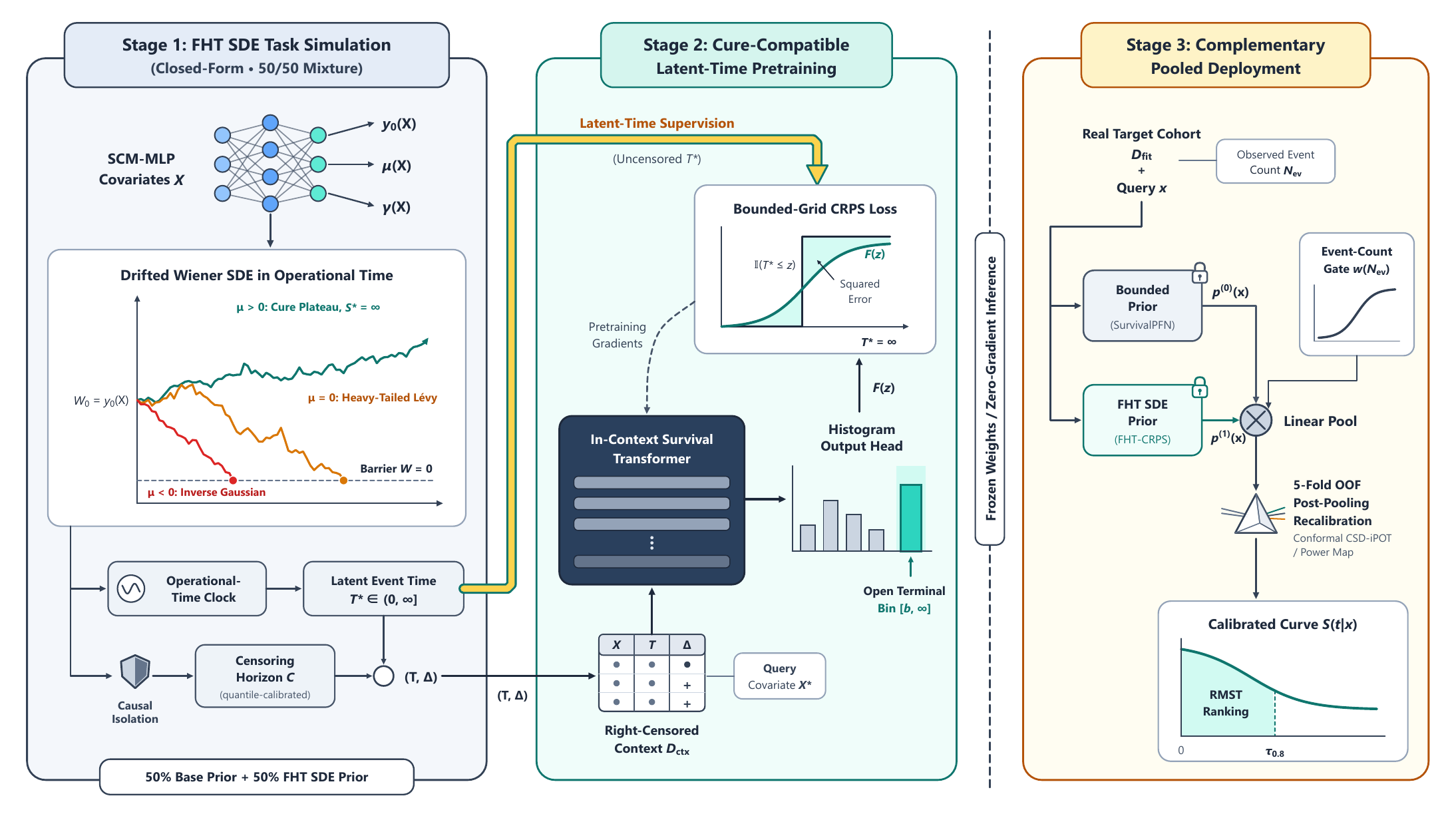}
  \caption{End-to-end framework centered on closed-form FHT SDE simulation, cure-compatible pretraining, and complementary pooled deployment.
  \emph{Stage~1 (FHT SDE Task Simulation):} Structural-causal covariates $X$ parameterize a drifted Wiener SDE $W_s$ starting at $W_0 = y_0(X)$ above absorbing barrier $W = 0$, spanning inverse Gaussian ($\mu < 0$), heavy-tailed L\'evy ($\mu = 0$), and escaping cure-plateau ($\mu > 0$, $S^* = \infty$) regimes; a strictly increasing unbounded operational-time clock maps $S^*$ to uncensored latent event times $T^* \in (0,\infty]$, while causally isolated censoring $C$ generates observed context pairs $(T,\Delta)$ within a $50/50$ mixture prior.
  \emph{Stage~2 (Cure-Compatible Latent-Time Pretraining):} Right-censored context $\Dctx$ and query $X_*$ enter the survival Transformer outputting a histogram with open-ended terminal bin $[b_{K-1},\infty]$, while complete latent outcomes bypass censoring to supervise predictions via bounded-grid CRPS paired with lightweight open-bin histogram smoothing ($\lambda_{\mathrm{HL}} = 0.1$).
  \emph{Stage~3 (Complementary Pooled Deployment):} Frozen bounded (\texttt{SurvivalPFN}) and FHT SDE (\texttt{FHT-CRPS}) experts are combined via an event-count gate or fit-only out-of-fold evidence-adaptive pooling (\texttt{OOF-GBMA} / \texttt{OOF-Stack}), followed by $5$-fold out-of-fold post-pooling recalibration and finite-horizon RMST evaluation.}
  \label{fig:framework}
\end{figure}

For each subject with covariates $X$, we model latent health reserve $W_s$ evolving in dimensionless \emph{operational time} $s \ge 0$ via a drifted Wiener diffusion starting at initial reserve $y_0(X) > 0$ with drift rate $\mu(X) \in \R$:
\begin{equation}
  dW_s \;=\; \mu(X)\, ds + dB_s, \qquad W_0 \;=\; y_0(X) > 0,
  \label{eq:wiener}
\end{equation}
where $B_s$ is standard Brownian motion; unit volatility ($\sigma_B \equiv 1$) entails no loss of generality because any constant diffusion scale $\sigma_B > 0$ is absorbed into $(y_0/\sigma_B, \mu/\sigma_B)$ and the operational-time clock \citep{lee2006threshold}.
Latent failure is defined as the geometric boundary-projection (stopping-time) functional of the trajectory hitting the zero-reserve absorbing wall, $S^* = \inf\{s > 0 : W_s \le 0\} \in (0, \infty]$, taking the compactified value $S^* = \infty$ whenever $\inf_{s > 0} W_s > 0$ ($\inf \emptyset = \infty$).
By the Bachelier--Schr\"odinger reflection principle \citep{lee2006threshold}, the operational-time survival function of \eqref{eq:wiener} admits the exact closed form
\begin{equation}
  \Prob(S^* > s \mid X)
  \;=\;
  \Phi\!\left(\frac{y_0(X) + \mu(X) s}{\sqrt{s}}\right)
  - \exp\!\big(-2\mu(X) y_0(X)\big)\,
    \Phi\!\left(\frac{-y_0(X) + \mu(X) s}{\sqrt{s}}\right),
  \label{eq:fht-surv}
\end{equation}
where $\Phi$ is the standard normal cumulative distribution function.
To map internal operational time into observable calendar time without introducing artificial clock-arrested cures, $S^*$ is transformed through a strictly increasing, unbounded bijection $\Lambda_0 : [0, \infty) \to [0, \infty)$ satisfying $\Lambda_0(0) = 0$ and $\lim_{t \to \infty} \Lambda_0(t) = \infty$ (drawn from Weibull, log-logistic, Gaussian-bump multi-wave hazards anchored by a positive baseline slope $h_0 > 0$, and monotone log-odds Bernstein splines) paired with an individual time-acceleration factor $e^{\gamma(X)}$:
\begin{equation}
  T^*
  \;=\;
  \begin{cases}
    e^{-\gamma(X)} \Lambda_0^{-1}(S^*), & S^* < \infty, \\
    \infty, & S^* = \infty,
  \end{cases}
  \label{eq:calendar-map}
\end{equation}
equivalently $S^* = \Lambda_0(e^{\gamma(X)} T^*)$ on $\{T^* < \infty\}$.
Although $e^{\gamma(X)}$ would be absorbed into $(y_0, \mu)$ under a trivial linear clock $\Lambda_0(t) = t$ by Brownian self-similarity, under a non-linear or multimodal clock $\Lambda_0$ it acts as a covariate-dependent accelerated-failure-time (AFT) phase shift controlling \emph{when} an individual encounters calendar-time hazard waves while leaving the asymptotic cure probability strictly invariant.

\begin{figure}[t]
  \centering
  \includegraphics[width=\textwidth]{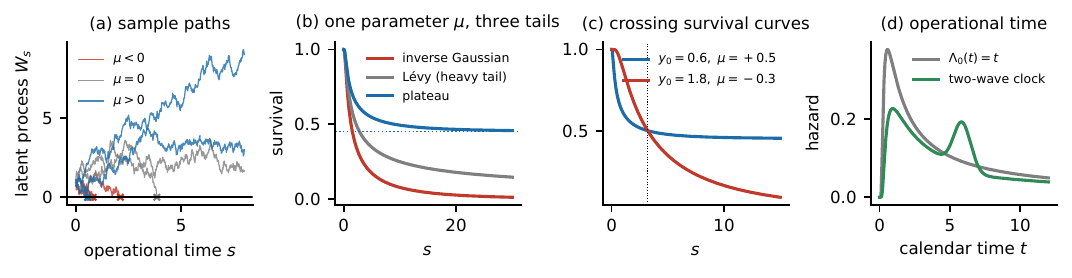}
  \caption{Analytical behavior of the first-hitting-time (FHT) SDE prior.
  (a)~Sample trajectories of the latent health reserve $W_s$ governed by the drifted Wiener SDE \eqref{eq:wiener} for negative, zero, and positive drift $\mu$.
  (b)~A single continuous drift parameter $\mu$ spans proper inverse Gaussian decay ($\mu < 0$), heavy-tailed L\'evy decay ($\mu = 0$), and an improper long-term survivor plateau $1 - e^{-2\mu y_0}$ ($\mu > 0$, dotted horizontal line).
  (c)~Decoupling initial reserve $y_0(X)$ from drift $\mu(X)$ naturally generates crossing survival curves: a subject with low initial reserve ($y_0 = 0.6$) but positive recovery drift ($\mu = +0.5$) has higher early risk yet stabilizes at a positive plateau, crossing a subject with higher initial reserve ($y_0 = 1.8$) and persistent decline ($\mu = -0.3$).
  (d)~Mapping operational time back to calendar time via a nonlinear operational-time clock $\Lambda_0$ produces multi-wave hazards without altering asymptotic survival mass.}
  \label{fig:fht-prior}
\end{figure}

Figure~\ref{fig:fht-prior} highlights five structural properties that make the FHT SDE boundary-projection prior \eqref{eq:wiener}--\eqref{eq:calendar-map} particularly suited for survival PFN pretraining:
\begin{itemize}[leftmargin=*,itemsep=2pt]
  \item \emph{Continuous dynamical phase transition across three tail regimes.} Rather than stitching disconnected classification and survival laws as in two-part mixture cure models, a single continuous drift $\mu(X)$ crossing zero induces an exact measure-theoretic phase transition on $(0, \infty]$: $\mu(X) < 0$ (net deterioration toward the barrier) yields proper inverse Gaussian decay with $\Prob(T^* < \infty \mid X) = 1$; critical $\mu(X) = 0$ yields a heavy-tailed $\alpha = 1/2$-stable L\'evy hitting time with polynomial $s^{-3/2}$ density tail and infinite mean; and $\mu(X) > 0$ (net recovery away from the barrier) permits trajectories to escape indefinitely, endogenously generating an improper cure atom $\pi(X) = \Prob(T^* = \infty \mid X) = 1 - \exp(-2\mu(X)y_0(X)) > 0$.
  \item \emph{Endogenous crossing survival curves via reserve--drift decoupling.} Single-index proportional-hazards \citep{cox1972regression} and proportional-odds \citep{alberge2026survicl} models compress covariates into one scalar risk score, algebraically forbidding crossing curves (while Freiburg \texttt{SurvPFN} \citep{bohm2026survpfn} induces crossing externally by randomizing subject-level Weibull shapes on half of its tasks). By contrast, \eqref{eq:wiener} endogenously decouples acute baseline fragility $y_0(X)$ from long-term drift $\mu(X)$: an initially depleted subject undergoing recovery ($y_0$ small, $\mu > 0$) suffers higher early mortality yet plateaus above a high-reserve subject undergoing steady decline ($y_0$ large, $\mu < 0$), coupling crossing hazards directly to differential long-term survival (Figure~\ref{fig:fht-prior}c).
  \item \emph{Decoupling ``whether'' from ``when'' via unbounded operational time.} Because $\Lambda_0 : [0, \infty) \to [0, \infty)$ is an unbounded bijection, \eqref{eq:calendar-map} maps $\{S^* = \infty\}$ bijectively to $\{T^* = \infty\}$: multi-wave hazard timing shaped by $(\Lambda_0, \gamma(X))$ is cleanly orthogonal to asymptotic cure propensity shaped by $(y_0(X), \mu(X))$ (Figure~\ref{fig:fht-prior}d). Because $\mu(X)$ depends on baseline covariates, crossing trajectories reflect baseline reserve--drift heterogeneity rather than mid-follow-up time-varying treatment switching.
  \item \emph{Exact closed-form simulation with zero SDE discretization error.} Time-stepped numerical SDE solvers (e.g., Euler--Maruyama) incur barrier-overshoot bias near $W = 0$ and must truncate integration at a finite horizon $s_{\max}$, making exact cure draws $S^* = \infty$ impossible. By Doob's optional stopping theorem and $h$-transform ($h(y) = e^{-2\mu y}$), a positively drifted path ($\mu > 0$) escapes with exact probability $\pi(X) = 1 - e^{-2\mu(X)y_0(X)}$ and, conditional on hitting zero ($S^* < \infty$), obeys the exact reflected inverse Gaussian law $S^* \mid (S^* < \infty) \sim \mathrm{IG}(y_0(X)/\mu(X),\, y_0(X)^2)$. Evaluating the rationalized Michael--Schucany--Haas root smoothly connects $|\mu| > 0$ to the exact L\'evy limit $y_0(X)^2 / Z^2$ ($Z \sim \mathcal{N}(0,1)$) as $\mu \to 0$ without $1/|\mu|$ cancellation.
  \item \emph{Within-task causal censoring isolation without event-time mutation.} Upstream censoring-rate controllers enforce target censoring proportions by rescaling or shifting generated event times across both context and query splits---mutating the true conditional query law $P(T_*^* \mid X_*, \theta)$, leaking query realizations into normalization, and risking floating-point overflow on heavy-tailed L\'evy draws. Instead, we leave latent hitting times $T^*$ completely untouched and calibrate censoring horizons $C$ solely against uncured event-time quantiles of the \emph{context split}, strictly preserving within-task conditional independent censoring $T_*^* \perp C_* \mid (X_*, \theta)$ and an uncorrupted query ground truth. Notably, targeting realistic censoring rates across heterogeneous tasks still induces \emph{cross-task} prior correlation between event and censoring scales $(\theta_E, \theta_C)$---explaining why observed-data likelihoods nonetheless suffer posterior hazard tilt in Section~\ref{sec:crps} and why latent-time query supervision is essential.
\end{itemize}

\section{Unlocking FHT SDE Priors Across Supervision, Deployment, and Evaluation}
\label{sec:unlocking}

Relaxing synthetic prior support onto the compactified half-line $(0, \infty]$ cannot be unlocked by changing the task generator alone; it surfaces three coupled statistical challenges that bounded priors previously masked: transmitting post-follow-up and infinite cure mass through finite-grid pretraining supervision, controlling finite-sample posterior marginalization variance across cohorts with vastly different event counts, and ranking plateau-aware survival curves without infinite-median degeneracies.
We resolve each challenge while preserving the native histogram predictive interface of \texttt{SurvivalPFN} \citep{qi2026survivalpfn} and strictly zero-gradient test-time inference (implementation specifications in Appendix~\ref{app:impl}).

\subsection{Compactified Tail-Preserving Supervision: Bounded-Grid CRPS}
\label{sec:crps}

A survival PFN pretrained on an FHT SDE prior must condition on realistic right-censored contexts $\Dctx = \{(X_i, T_i, \Delta_i)\}_{i=1}^{n}$ yet accurately supervise query predictions across $(0, \infty]$.
Doing so requires clearing two sequential hurdles: (i)~eliminating the post-censoring non-identifiability and finite-context censoring tilt inherent to observed right-censored likelihoods---as used in the default \texttt{both} mode of released \texttt{SurvivalPFN} \citep{qi2026survivalpfn} and in IPCW/ranking-augmented form by Freiburg \texttt{SurvPFN} \citep{bohm2026survpfn}, in contrast to uncensored latent-time query supervision in \texttt{SurvICL} \citep{alberge2026survicl} (and \texttt{SurvivalPFN}'s non-default \texttt{random} mode); and (ii)~remaining finite, strictly proper on the predictive grid, and distance-sensitive when simulated latent outcomes take the compactified cure value $T_*^* = \infty$.
Consider first the classical observed right-censored negative log-likelihood (RCLL),
\begin{equation}
  \mathcal{L}_{\mathrm{RCLL}}(\hat{S}; T_*, \Delta_*)
  \;=\;
  -\Delta_* \log \hat{f}(T_*) - (1 - \Delta_*) \log \hat{S}(T_*),
  \label{eq:rcll}
\end{equation}
with $\hat{f}(t) = -\frac{d}{dt}\hat{S}(t)$.

\begin{proposition}[Non-identifiability beyond follow-up under observed RCLL]
\label{prop:nonident}
Suppose that for a task $\theta$, censoring satisfies $C_* \le c_{\max}$ almost surely given $(X_*, \theta)$.
Let $\hat{S}_1$ and $\hat{S}_2$ be any two valid survival functions that coincide on $[0, c_{\max}]$, i.e., $\hat{S}_1(t) = \hat{S}_2(t)$ for all $t \in [0, c_{\max}]$, regardless of how they allocate the remaining probability mass $\hat{S}_1(c_{\max}) = \hat{S}_2(c_{\max})$ across $(c_{\max}, \infty]$.
Then $\mathcal{L}_{\mathrm{RCLL}}(\hat{S}_1; T_*, \Delta_*) = \mathcal{L}_{\mathrm{RCLL}}(\hat{S}_2; T_*, \Delta_*)$ almost surely.
\end{proposition}

Proposition~\ref{prop:nonident} (consistent with \citet{jonkers2026proper}) confirms that observed RCLL supplies zero gradient signal distinguishing delayed post-follow-up failure from permanent cure ($T_*^* = \infty$); empirically, continuing pretraining under observed RCLL leaves terminal survival mass collapsed near zero ($0.0006$ in Section~\ref{sec:synthetic}).
Furthermore, a second distortion arises \emph{inside} the observable follow-up window whenever task censoring scales co-vary with event scales across a finite context.

\begin{proposition}[Finite-context induced marginal censoring dependence]
\label{prop:confounding}
Assume conditional independent censoring within every task, $T_*^* \perp C_* \mid (X_*, \theta)$, with censoring survival function $G_\theta(t \mid x) = \Prob(C_* > t \mid X_* = x, \theta) > 0$.
Given a finite observed context $\Dctx$ and query covariate $X_*$, the true Bayes posterior predictive hazard is
\[
  h_{\Pi}(t \mid X_*, \Dctx)
  \;=\;
  \frac{\E_{\theta \mid \Dctx}\!\left[f_{\theta}(t \mid X_*)\right]}{\E_{\theta \mid \Dctx}\!\left[S_{\theta}(t \mid X_*)\right]},
\]
whereas the population minimizer of expected observed RCLL $\E[\mathcal{L}_{\mathrm{RCLL}}(\hat{S}; T_*, \Delta_*) \mid X_*, \Dctx]$ has hazard
\begin{equation}
  h_{\mathrm{RCLL}}(t \mid X_*, \Dctx)
  \;=\;
  \frac{\E_{\theta \mid \Dctx}\!\left[f_{\theta}(t \mid X_*)\, G_{\theta}(t \mid X_*)\right]}{\E_{\theta \mid \Dctx}\!\left[S_{\theta}(t \mid X_*)\, G_{\theta}(t \mid X_*)\right]}.
  \label{eq:rcll-tilt}
\end{equation}
Consequently, $h_{\mathrm{RCLL}} = h_{\Pi}$ holds in general only if $G_\theta(t \mid X_*)$ is invariant across the posterior support of $\theta \mid \Dctx$---or if event and censoring parameters $(\theta_E, \theta_C)$ are independent under the task prior $\Pi$ (preserving $\theta_E \perp \theta_C \mid \Dctx$ under the factorized right-censored likelihood so $\E[G_{\theta_C}(t \mid X_*) \mid \Dctx]$ cancels).
Whenever the pretraining prior couples event and censoring scales across tasks---for example, calibrating censoring horizons to achieve realistic censoring proportions so faster-failing tasks also censor earlier---\eqref{eq:rcll-tilt} reweights the posterior by $G_\theta(t \mid X_*)$, tilting predictions toward slower-censoring tasks and systematically underestimating the true predictive hazard.
\end{proposition}

In an equal-weight two-scale exponential mixture with matched $50\%$ within-task independent censoring---rates $(\lambda_1, \nu_1) = (2.0, 2.0)$ versus $(\lambda_2, \nu_2) = (0.5, 0.5)$---RCLL underestimates the true Bayes hazard $h_{\Pi}(0.5) = 0.9812$ by $-21.2\%$ ($h_{\mathrm{RCLL}}(0.5) = 0.7736$), widening to $-26.2\%$ at $t = 1.0$.
Although this tilt vanishes asymptotically as $n \to \infty$, it persists across small-to-moderate clinical event counts.

\paragraph{Compactified open-terminal-bin bounded-grid CRPS.}
Because our forward simulator retains each query's complete latent event and censoring outcomes $(E_*^*, C_*^*)$ with $E_*^* = T_*^* \in (0, \infty]$, supervising query predictions directly against latent simulator targets removes $G_\theta$ from \eqref{eq:rcll-tilt} at every context size $n \ge 1$.
On the compactified half-line $(0, \infty]$, however, genuine cure atoms $T_*^* = \infty$ cause \emph{unbounded continuous} CRPS ($\int_0^\infty (F(z) - \Ind(T^* \le z))^2 dz = \infty$) and high-quantile pinball losses ($\tau > 1 - \pi(x)$; \citealp{alberge2026survicl}) to diverge to infinity.
We therefore map normalized time onto the network's $K$-bin histogram grid comprising $K-1$ finite interior intervals $[b_0, b_1), \dots, [b_{K-2}, b_{K-1})$ with masses $p_0, \dots, p_{K-2}$ together with a compactified \emph{open-ended terminal bin} $[b_{K-1}, \infty]$ carrying total post-grid and infinite survival mass $p_{K-1} = 1 - \sum_{k=0}^{K-2} p_k$ (onto which $T^* = \infty$ maps deterministically under any monotone context-time normalization).
Let $F_p(z)$ denote the induced piecewise-linear cumulative distribution function on $[b_0, b_{K-1}]$ satisfying $F_p(b_{K-1}) = 1 - p_{K-1}$.
Drawing on threshold-weighted proper scoring rules \citep{gneiting2011comparing}, we supervise $(p_0, \dots, p_{K-1})$ via the uniformly threshold-weighted bounded-grid CRPS over $[b_0, b_{K-1}]$:
\begin{equation}
  \CRPS_{\mathrm{grid}}(p, T^*)
  \;=\;
  \frac{1}{b_{K-1} - b_0}
  \int_{b_0}^{b_{K-1}}
  \Big(F_p(z) - \Ind(T^* \le z)\Big)^2 \, dz,
  \label{eq:bounded-crps}
\end{equation}
where $\Ind(\infty \le z) \equiv 0$ for all $z \in [b_0, b_{K-1}]$.
The integrand is bounded in $[0, 1]$, evaluates in exact piecewise-quadratic closed form across all $K-1$ interior bins, and remains strictly finite at $T^* = \infty$, targeting the interior cumulative distribution $F^*$ alongside total post-grid survival mass $p_{K-1}^* = \Prob(T^* \ge b_{K-1} \mid x)$ on $[b_{K-1}, \infty]$.

\begin{proposition}[$L^2$-projection optimality and cure-compatibility of bounded-grid CRPS]
\label{prop:crps}
Let $T^* \in (0, \infty]$ have conditional distribution $P^*$ with cumulative distribution function $F^*(z) = \Prob(T^* \le z)$ and total post-grid survival probability $p_{K-1}^* = \Prob(T^* \ge b_{K-1})$.
Then expected bounded-grid CRPS satisfies
\[
  \E_{T^* \sim P^*}\!\big[\CRPS_{\mathrm{grid}}(p, T^*)\big]
  \;=\;
  \frac{1}{b_{K-1} - b_0}
  \int_{b_0}^{b_{K-1}} \big(F_p(z) - F^*(z)\big)^2 \, dz \;+\; C(P^*),
\]
where $C(P^*)$ does not depend on $p$.
Consequently, $\E[\CRPS_{\mathrm{grid}}(p, T^*)]$ is strictly convex over the probability simplex $\mathcal{P}_K$ and uniquely minimized by the $L^2$ projection of $F^*$ onto piecewise-linear cumulative distribution functions on $[b_0, b_{K-1}]$; in particular, if $P^*$ is piecewise-uniform on the finite bins, the unique minimizer is $p = p^*$, recovering exact finite-bin probabilities and total post-grid survival mass $p_{K-1}^*$.
\end{proposition}

Notice the complementary gradient geometry between \eqref{eq:bounded-crps} and open-terminal-bin categorical cross-entropy (which maps $T^* \ge b_{K-1}$, including $T^* = \infty$, to $-\log p_{K-1}$).
Across the $K-1$ interior bins, categorical cross-entropy treats intervals as unordered classes unless wide smoothing kernels are tuned, whereas \eqref{eq:bounded-crps} endows the grid with the exact ordered cumulative-$L^2$ distance geometry measured at deployment by IBS.
At the terminal bin $p_{K-1}$, however, when continuing pretraining from a bounded-prior checkpoint initialized near $p_{K-1} \approx 0$, pure quadratic CRPS exhibits a bounded linear restoring gradient $\propto (1 - p_{K-1})$ on cured draws, whereas $-\log p_{K-1}$ provides a steep $-1/p_{K-1}$ barrier gradient that rapidly lifts collapsed terminal mass out of zero saturation.
Pairing \eqref{eq:bounded-crps} with a lightweight $\lambda_{\mathrm{HL}} = 0.1$ open-terminal-bin Gaussian-smoothed cross-entropy ($\sigma_{\mathrm{HL}} = 0.05$ on interior bins, mapping $T^* = \infty$ strictly to $-\log p_{K-1}$; Appendices~\ref{app:proofs} and~\ref{app:impl}) captures both ordered cumulative-$L^2$ curve accuracy and fast terminal-plateau recovery.
Maintaining exact architectural parity with the dual-query head of \texttt{survivalpfn\_v0.1} (\texttt{query\_strategy="both"}), we apply this latent CRPS+HL loss independently to the event channel against $E_*^* = T_*^*$ and the censoring channel against $C_*^*$ (evaluating only the event channel at test time), yielding \texttt{FHT-CRPS} under the $50/50$ FHT SDE prior and the matched control \texttt{Base-CRPS} under the bounded base prior.

\subsection{Variance-Controlled Shrinkage Deployment: Bias--Variance Trade-off, OOF-GBMA, and Recalibration}
\label{sec:pooling}

Unlocking cure atoms and heavy tails during pretraining exposes a fundamental finite-sample statistical trade-off at deployment.
For a target training cohort $\Dfit$ with ground-truth conditional survival law $S^*(t \mid x)$, effective likelihood information scales with the observed event count $\Nev = \sum_{i \in \Dfit} \Delta_i$ rather than raw cohort size \citep{harrell2015regression}.
Across random training cohorts $\Dfit$ at effective event count $\Nev$, the expected pointwise squared error of a pretrained PFN survival estimator $\hat{S}_{\Pi}(t \mid x, \Dfit)$ decomposes into squared prior-induced bias and cross-context marginalization variance:
\begin{equation}
  \E_{\Dfit}\!\Big[\big(\hat{S}_{\Pi}(t \mid x, \Dfit) - S^*(t \mid x)\big)^2\Big]
  =
  \underbrace{\Big(\E_{\Dfit}\!\big[\hat{S}_{\Pi}(t \mid x, \Dfit)\big] - S^*(t \mid x)\Big)^2}_{\mathrm{Bias}^2_{\Pi}(t \mid x;\,\Nev)}
  +
  \underbrace{\mathrm{Var}_{\Dfit}\!\big(\hat{S}_{\Pi}(t \mid x, \Dfit)\big)}_{\mathrm{Var}_{\Pi}(t \mid x;\,\Nev)}.
  \label{eq:bv-decomp}
\end{equation}
Comparing the narrow bounded prior $\Pi_0$ (\texttt{SurvivalPFN}) against the broad $(0, \infty]$ FHT SDE mixture prior $\Pi_1$ (\texttt{FHT-CRPS}) through \eqref{eq:bv-decomp} reveals two opposing regimes governed by $\Nev$:
\begin{itemize}[leftmargin=*,itemsep=2pt]
  \item \emph{High-event regime ($\Nev$ large, $\mathrm{Bias}^2$-dominated):} Abundant observed events concentrate the posterior predictive trajectory so $\mathrm{Var}_{\Pi_m}(t \mid x;\,\Nev) \to 0$ for both experts. Whenever $S^*$ exhibits heavy tails, multi-wave crossing hazards, or survivor plateaus outside bounded support, $\Pi_0$ hits a non-vanishing asymptotic misspecification floor ($\lim_{\Nev \to \infty} \mathrm{Bias}^2_{\Pi_0} > 0$), whereas $\Pi_1$'s expanded support sharply reduces $\mathrm{Bias}^2_{\Pi_1}$.
  \item \emph{Scarce-event regime ($\Nev$ small, $\mathrm{Var}$-dominated):} Under few observed events, right-censored likelihoods leave late horizons weakly constrained (Proposition~\ref{prop:nonident}). Marginalizing \eqref{eq:bayes-posterior} under $\Pi_1$ therefore integrates across wide equivalence classes of proper-decay, heavy-tail, and cure mechanisms compatible with the sparse data, inflating posterior predictive variance ($\mathrm{Var}_{\Pi_1} \gg \mathrm{Var}_{\Pi_0}$) while retaining positive prior cure mass on strictly uncured clinical cohorts \citep{rutherford2020nice}. Moreover, as verified in Sections~\ref{sec:synthetic} and~\ref{sec:realworld}, widening pretraining context lengths (\texttt{FHT-DynCtx}) lowers small-sample $\mathrm{Var}_{\Pi_1}$ only by raising large-sample $\mathrm{Bias}^2_{\Pi_1}$, tracing an irreducible single-checkpoint Pareto frontier.
\end{itemize}

Guided by \eqref{eq:bv-decomp}, rather than forcing one prior across both regimes or performing per-dataset gradient fine-tuning, we deploy frozen bounded (\texttt{SurvivalPFN}, $p^{(0)}$) and FHT SDE (\texttt{FHT-CRPS}, $p^{(1)}$) experts as a variance-controlled linear opinion pool on their shared histogram grid:
\begin{equation}
  p_w(x) \;=\; (1 - w)\, p^{(0)}(x) \;+\; w\, p^{(1)}(x), \qquad w \in [0, 1],
  \label{eq:pool}
\end{equation}
shrinking $w \to 0$ when small-$\Nev$ marginalization variance dominates and releasing $w \to 1$ when observed evidence confirms reduced tail bias.
We study three strictly zero-gradient, fit-only shrinkage estimators for $w$ (exact hyperparameters in Appendix~\ref{app:impl}):
\begin{enumerate}[leftmargin=*,itemsep=2pt]
  \item \emph{Analytic event-count gate (\texttt{Static}).} Requiring zero out-of-fold risk evaluation, the BIC-inspired logistic gate $w_{\mathrm{static}}(\Nev) = \sigma\!\big(\log\frac{\eta}{1-\eta} + 0.04\,\Nev - \frac{\Delta k}{2}\log(1 + \Nev)\big)$ (\eqref{eq:gate} in Appendix~\ref{app:impl}, with conservative prior odds $\eta = 0.20$ and complexity penalty $\Delta k = 3$) shrinks strongly toward $p^{(0)}$ at small $\Nev$ and crosses $0.5$ past $\Nev \approx 240$. Because $w_{\mathrm{static}}$ depends solely on $\Nev$ without inspecting cohort fit, it serves as a diagnostic baseline exposing high-event cohorts that happen to follow strictly bounded or proper decay.
  \item \emph{Evidence-adaptive out-of-fold Generalized-Bayes model averaging (\texttt{OOF-GBMA}).} Using only the training split $\Dfit$, we compute cross-fitted, post-calibrated $K$-fold out-of-fold survival curves for candidate weights $w \in [0, 1]$ and evaluate the composite Kaplan--Meier IPCW proper risk
  \begin{equation}
    R_{\mathrm{OOF}}(w) \;=\; 0.65\,\IBS^{\mathrm{OOF}}_{\mathrm{full}}(w) \;+\; 0.35\,\IBS^{\mathrm{OOF}}_{\tau_{0.8}}(w),
    \label{eq:oof-risk}
  \end{equation}
  with zero test-split access. Blending full-fit-support $\IBS^{\mathrm{OOF}}_{\mathrm{full}}$ with interior $\IBS^{\mathrm{OOF}}_{\tau_{0.8}}$ (where the at-risk censoring survival estimate $\hat{G}_{\mathrm{fit}}(\tau_{0.8})$ remains bounded well away from zero) retains late-plateau sensitivity while stabilizing extreme-right $1/\hat{G}_{\mathrm{fit}}(t)$ IPCW variance on heavily censored splits. Forming a Gibbs / Generalized-Bayes posterior-odds update scaled by effective event evidence $\Delta R_{\mathrm{OOF}} = \Nev\,[R_{\mathrm{OOF}}(0) - R_{\mathrm{OOF}}(1)] / \max(R_{\mathrm{OOF}}(0), 10^{-4})$ yields
  \begin{equation}
    w_{\mathrm{GBMA}} \;=\; \sigma\!\left(\log\frac{\eta}{1-\eta} + \beta_{\mathrm{rel}}\,\Delta R_{\mathrm{OOF}} - \frac{\Delta k}{2}\log(1 + \Nev)\right),
    \label{eq:oof-gbma}
  \end{equation}
  with $\eta = 0.20$, $\beta_{\mathrm{rel}} = 1.0$, and $\Delta k = 3$. At small $\Nev$, conservative prior odds and the $-\frac{\Delta k}{2}\log(1 + \Nev)$ Occam penalty keep $w_{\mathrm{GBMA}}$ shrunk near zero; at large $\Nev$, $w_{\mathrm{GBMA}}$ releases \texttt{FHT-CRPS} \emph{only} when out-of-fold proper-score gain $\Delta R_{\mathrm{OOF}} > 0$ supports it, automatically reverting to $w_{\mathrm{GBMA}} \approx 0$ on large uncured cohorts where $\Pi_0$ fits better.
  \item \emph{Prior-regularized OOF-IBS convex stacking (\texttt{OOF-Stack}).} To allow smooth interior convex combinations across intermediate regimes rather than near-binary posterior odds selection, we also solve the quadratic-shrunk proper-risk program
  \begin{equation}
    w_{\mathrm{stack}} \;=\; \arg\min_{w \in \{0, 0.1, \dots, 1.0\}} \left\{ R_{\mathrm{OOF}}(w) + \frac{\Delta k\, R_{\mathrm{OOF}}(0)}{2\max(\Nev, 1)}\,(w - \eta)^2 \right\},
    \label{eq:oof-stack}
  \end{equation}
  whose regularization strength decays inversely with $\Nev$, shrinking scarce-event cohorts toward $\eta$ while permitting optimal interior blends as $\Nev$ grows.
\end{enumerate}
Alongside \texttt{Pool(SurvivalPFN, FHT-CRPS)}, we evaluate the equal-pretraining-budget control \texttt{Pool(Base-CRPS, FHT-CRPS)} under both static gating and \texttt{OOF-GBMA}.

\paragraph{Event-adaptive post-pooling recalibration.}
By a classical theorem of \citet{ranjan2010combining}, any non-trivial linear opinion pool of distinct calibrated survival distributions becomes over-dispersed and uncalibrated, an effect amplified under right-censoring.
We therefore apply one zero-leakage, zero-gradient recalibration map \emph{after} pooling \eqref{eq:pool}, fitted strictly on $5$-fold out-of-fold predictions from $\Dfit$ with complexity matched to $\Nev$: empirical-Bayes-shrunk right-censored conformal quantile alignment (\texttt{CSD-iPOT}; \citealp{qi2024conformalized,qi2024conditional}) when $\Nev \ge 40$, a regularized single-parameter survival power map $\tilde{S}(t \mid x) = \hat{S}_w(t \mid x)^{\hat{\alpha}}$ when $10 \le \Nev < 40$, and the identity map when $\Nev < 10$ (Appendix~\ref{app:impl}).
Every internal single-model control receives the identical recalibration pipeline, and Section~\ref{sec:realworld} confirms via matched-threshold ablation that post-pooling recalibration outperforms or matches pre-pooling recalibration.

\subsection{Plateau-Compatible Evaluation: Multi-Horizon IBS and Finite-Horizon RMST}
\label{sec:eval-protocol}

Whenever a cure-capable model accurately predicts long-term survival plateaus above $50\%$ ($\hat{S}(t_{\max} \mid x) > 0.5$ on $(0, \infty]$), predicted median survival equals $+\infty$, collapsing distinct low-risk subjects into tied rankings.
Following non-proportional-hazards biostatistical practice \citep{royston2013restricted} and assumption-aligned survival evaluation principles \citep{lillelund2026position}, we evaluate discrimination via the \emph{restricted mean survival time} (RMST) up to a shared finite horizon $\tau$ determined strictly from $\Dfit$:
\begin{equation}
  \widehat{\RMST}_{\tau}(x) \;=\; \int_{0}^{\tau} \hat{S}(t \mid x)\, dt,
  \label{eq:rmst}
\end{equation}
using the 80th training-time quantile $\tau_{0.8}$ as our primary ranking horizon ($C^{\mathrm{RMST}}_{0.8}$) alongside full training-support RMST ($C^{\mathrm{RMST}}_{\max}$) and tie-sanitized median concordance ($C^{\mathrm{median}}$).

\begin{proposition}[Boundedness and stochastic-dominance order preservation of RMST]
\label{prop:rmst}
For any finite horizon $\tau \in (0, \infty)$ and any valid (proper or improper) survival function $\hat{S}(\cdot \mid x) \in [0, 1]$ on $(0, \infty]$, $\widehat{\RMST}_{\tau}(x)$ is strictly finite in $[0, \tau]$.
Moreover, if $\hat{S}(\cdot \mid x_1)$ strictly first-order stochastically dominates $\hat{S}(\cdot \mid x_2)$ on $[0, \tau]$, then $\widehat{\RMST}_{\tau}(x_1) > \widehat{\RMST}_{\tau}(x_2)$, even when both curves plateau strictly above $0.5$ throughout $[0, \tau]$.
\end{proposition}

We pair RMST concordance with multi-horizon IPCW integrated Brier scores \citep{graf1999assessment} across two explicitly separated regimes: (i)~strictly in-support training-quantile horizons ($\IBS@\tau_{0.8}$ and $\IBS@\tau_{0.9}$, requiring zero extrapolation past $\max T_{\mathrm{fit}}$), and (ii)~benchmark full-follow-up $\IBS$ following \citet{qi2026survivalpfn} (Appendix~\ref{app:impl}).
To isolate late-tail divergence as follow-up lengthens, we track the horizon-extension shift $\Dlate = \IBS - \IBS@\tau_{0.8}$, whose cross-model differences cancel irreducible outcome variance $\mathrm{BS}_{\mathrm{oracle}}(t) = S^*(t)(1 - S^*(t))$ identically, alongside 10-bin D-calibration $\chi^2$ and pass rate ($p \ge 0.05$; \citealp{haider2020effective}) and IPCW $\mathrm{iAUC}@\tau_{0.8}$ (Appendix~\ref{app:extended}).

\section{Controlled Mechanism Study on Synthetic Benchmarks}
\label{sec:synthetic}

Before evaluating heterogeneous real-world cohorts, we test the theoretical chain established in Sections~\ref{sec:fht-sde}--\ref{sec:unlocking} in controlled synthetic settings where ground-truth latent survival curves $S^*(t \mid x)$ and compactified post-grid survival probabilities $p_{K-1}^*$ on $(0, \infty]$ are known exactly.
Specifically, five progressively targeted experiments verify:
(i)~macro-level synergy between $(0, \infty]$ FHT SDE boundary-projection support and compactified latent supervision (Propositions~\ref{prop:nonident} and~\ref{prop:crps});
(ii)~single-factor attribution separating interior cumulative-$L^2$ CRPS geometry, the $\lambda_{\mathrm{HL}} = 0.1$ open-terminal-bin logarithmic barrier gradient, and within-task causal censoring isolation (Section~\ref{sec:crps});
(iii)~out-of-prior forward marginalization \eqref{eq:bayes-posterior} onto independent non-homologous biostatistical mechanisms;
(iv)~finite-context censoring-scale hazard tilt \eqref{eq:rcll-tilt} (Proposition~\ref{prop:confounding}); and
(v)~the event-count-governed posterior marginalization $\mathrm{Bias}^2$--Variance phase transition \eqref{eq:bv-decomp} ($2{,}272$ benchmark tasks in total, supplemented by $3{,}000$ repeated-context draws across $30$ non-homologous mechanisms for exact $\mathrm{Bias}^2$--Variance decomposition).

\paragraph{Macro-factorial design, prior--supervision synergy, and phase-transition selectivity.}
Holding architecture, initialization (from \texttt{survivalpfn\_v0.1}), and $10{,}000$-step optimization budget fixed (Appendix~\ref{app:impl}), we first vary two macro-factors in a $2 \times 2$ design:
\begin{enumerate}[leftmargin=*,itemsep=1pt]
  \item \emph{Synthetic prior package:} the default bounded-support base prior ($100\%$) versus the $50/50$ \texttt{Base+FHT} boundary-projection mixture prior \eqref{eq:wiener}--\eqref{eq:calendar-map} (paired with within-task context-only causal censoring isolation);
  \item \emph{Supervision regime:} upstream \texttt{SurvivalPFN}'s default dual-query observed discrete right-censored negative log-likelihood (\texttt{RCLL}; {\small\texttt{loss\_mode="observed\_surv\_nll"}} on $T = \min(E^*, C^*)$) versus complete latent-time cure-compatible supervision (\texttt{CRPS}, shorthand for \texttt{Latent CRPS+HL}: bounded-grid CRPS \eqref{eq:bounded-crps} plus $\lambda_{\mathrm{HL}} = 0.1$ open-terminal-bin HL-Gaussian cross-entropy on latent $(E^*, C^*)$).
\end{enumerate}
Because switching from \texttt{RCLL} to \texttt{CRPS} transitions from observed right-censored targets to complete latent supervision with cumulative-$L^2$ grid scoring and open-bin smoothing, this $2 \times 2$ study tests macro-level alignment between \emph{improper-capable boundary-projection support} and \emph{compactified latent supervision}; the next subsection decouples each individual factor via four matched-budget single-factor controls (Table~\ref{tab:single-factor-ablation}).
The four macro arms---\texttt{Base-RCLL} (\texttt{A\_official\_nll}), \texttt{Base-CRPS} (\texttt{B\_official\_crps}), \texttt{FHT-RCLL} (\texttt{C\_ot\_fht\_nll}), and \texttt{FHT-CRPS} (\texttt{D\_ot\_fht\_crps})---are evaluated zero-shot on $768$ in-distribution (ID) test tasks ($192$ tasks across each of four families: base-prior, cure-plateau, multimodal-clock, and non-PH uncured; true mean query cure rate $0.1326$) and $384$ out-of-distribution (OOD) stress-test tasks ($128$ tasks across each of three families outside pretraining functional or parameter support: \texttt{bump\_clock\_ood}, \texttt{heavy\_tail\_levy}, and \texttt{high\_censor\_cure}; true mean query cure rate $0.1772$).

\begin{table}[t]
\centering
\caption{Controlled $2 \times 2$ synthetic factorial evaluation across $768$ in-distribution (ID) test tasks and $384$ out-of-distribution (OOD) tasks under matched architecture, initialization, and $10{,}000$-step optimization budget. \texttt{RCLL} denotes dual-query observed discrete right-censored likelihood on $\min(E^*,C^*)$; \texttt{CRPS} denotes complete latent supervision under bounded-grid CRPS + $0.1$ open-bin HL-CE. Tail Abs.\ Err.\ measures mean absolute error on post-grid residual survival probability; Pred.\ Tail Mass reports mean predicted residual probability $p_{K-1}$. Best value per column is in \textbf{bold}.}
\label{tab:synthetic-factorial}
\footnotesize
\setlength{\tabcolsep}{3.5pt}
\resizebox{\textwidth}{!}{%
\begin{tabular}{lllccccccc}
\toprule
 & & & \multicolumn{5}{c}{ID Test ($n = 768$ tasks)} & \multicolumn{2}{c}{OOD Test ($n = 384$ tasks)} \\
\cmidrule(lr){4-8}\cmidrule(lr){9-10}
Model Arm & Prior Support & Loss & Latent IBS $\downarrow$ & IBS@$\tau_{0.8}$ $\downarrow$ & Latent $C_{\mathrm{RMST}}$ $\uparrow$ & Tail Abs.\ Err.\ $\downarrow$ & Pred.\ Tail Mass & Latent IBS $\downarrow$ & Tail Abs.\ Err.\ $\downarrow$ \\
\midrule
\texttt{Base-RCLL} & Base (100\%) & RCLL & 0.1411 & 0.1404 & 0.6631 & 0.1770 & 0.0004 & 0.1289 & 0.2984 \\
\texttt{Base-CRPS} & Base (100\%) & CRPS & 0.1409 & 0.1404 & 0.6654 & 0.1766 & 0.0001 & 0.1289 & 0.2984 \\
\texttt{FHT-RCLL}  & Base+FHT (50/50) & RCLL & \textbf{0.1320} & \textbf{0.1317} & 0.6734 & 0.1767 & 0.0006 & 0.1233 & 0.2982 \\
\texttt{FHT-CRPS}  & Base+FHT (50/50) & CRPS & 0.1321 & \textbf{0.1317} & \textbf{0.6752} & \textbf{0.0286} & \textbf{0.1759} & \textbf{0.1230} & \textbf{0.0650} \\
\bottomrule
\end{tabular}%
}
\end{table}

Table~\ref{tab:synthetic-factorial} exhibits a sharp multiplicative gate corroborating Propositions~\ref{prop:nonident} and~\ref{prop:crps}.
Changing only the loss while keeping bounded prior support (\texttt{Base-CRPS}) leaves finite-window error ($0.1411 \to 0.1409$) and tail error ($0.1770 \to 0.1766$) unchanged because a proper scoring rule cannot invent cure atoms absent from $\Pi$.
Conversely, expanding the prior to FHT SDE while retaining observed right-censored likelihood (\texttt{FHT-RCLL}) lowers interior ID latent IBS by $6.4\%$ ($0.1411 \to 0.1320$) and OOD IBS ($0.1289 \to 0.1233$), yet leaves terminal survival mass collapsed near zero ($0.0006$) and tail error unimproved ($0.1767$ ID; $0.2982$ OOD)---confirming Proposition~\ref{prop:nonident}'s post-censoring non-identifiability.
Only when $(0, \infty]$ FHT SDE projection is paired with compactified latent supervision (\texttt{FHT-CRPS}) does post-grid survival mass recover ($0.1759$ ID; $0.2738$ OOD), cutting tail absolute error by $83.8\%$ ID ($0.1770 \to 0.0286$) and $78.2\%$ OOD ($0.2984 \to 0.0650$) while attaining the best latent $C_{\mathrm{RMST}}$ ($0.6752$) and OOD IBS ($0.1230$).
Decomposing ID latent IBS across the four 192-task families further confirms selective alignment with each structural degree of freedom of \eqref{eq:wiener}--\eqref{eq:calendar-map}: accuracy on original base-prior tasks is preserved ($0.1377$ vs.\ $0.1380$), while error drops selectively on positive-drift cure-plateau tasks ($0.1529 \to 0.1344$, $-12.1\%$), nonlinear multimodal-clock tasks ($0.1453 \to 0.1334$, $-8.2\%$), and reserve--drift crossing uncured tasks ($0.1286 \to 0.1225$, $-4.7\%$).

\paragraph{Single-factor attribution of compactified loss geometry and censoring isolation.}
To verify the gradient-geometry analysis of Section~\ref{sec:crps} and the censoring-isolation design of Section~\ref{sec:fht-prior}, we train four matched-budget ($10{,}000$-step, seed~$211$, identical $1024$-bin open-terminal grid and warm-start) single-factor controls alongside our $2 \times 2$ arms: \texttt{Base-Latent-NLL} and \texttt{FHT-Latent-NLL} (replacing CRPS+HL with exact open-terminal-bin latent categorical cross-entropy $-\log p_k$, mapping $T^* \ge b_{K-1}$ and $T^* = \infty$ to $-\log p_{K-1}$), \texttt{FHT-CRPS} ($\lambda_{\mathrm{HL}} = 0$, pure bounded-grid CRPS \eqref{eq:bounded-crps} with zero auxiliary cross-entropy), and \texttt{FHT-CRPS} (no C-iso, replacing context-only censoring calibration with upstream-style positive multiplicative event-time rescaling across all context+query rows).
Table~\ref{tab:single-factor-ablation} establishes four precise mechanistic attributions:
\begin{enumerate}[leftmargin=*,itemsep=1pt]
  \item \emph{Ordered cumulative-$L^2$ vs.\ unordered categorical NLL on bounded support:} \texttt{Base-CRPS} outperforms \texttt{Base-Latent-NLL} across all three synthetic suites (ID IBS $0.1409$ vs.\ $0.1453$; OOD $0.1289$ vs.\ $0.1306$; 3rd-party $0.1617$ vs.\ $0.1633$), confirming that cumulative-$L^2$ distance sensitivity across the $K-1$ interior bins improves curve estimation over unordered $1024$-class cross-entropy.
  \item \emph{Robustness of compactified latent supervision and interior refinement via CRPS:} Under the FHT SDE prior, \texttt{FHT-Latent-NLL} already recovers post-grid survival mass (ID tail error $0.0292$, OOD $0.0626$, \texttt{MCM Cure} $0.1247$, and $63$-cohort static-pool IBS $0.1396$ vs.\ $0.1395$, with slightly lower standalone recalibrated 63-cohort IBS $0.1449$ vs.\ $0.1459$ on predominantly small uncured cohorts). This confirms that tail recovery stems fundamentally from pairing $(0, \infty]$ FHT SDE simulation with complete latent supervision over the compactified terminal bin $[b_{K-1}, \infty]$, rather than fragile reliance on one scoring rule. Incorporating bounded-grid CRPS (\texttt{FHT-CRPS}) then consistently sharpens finite-window curve accuracy across \emph{every} synthetic suite ($0.1330 \to 0.1321$ ID, $0.1240 \to 0.1230$ OOD, $0.1592 \to 0.1584$ 3rd-party), lowers \texttt{MCM Cure} tail error ($0.1247 \to 0.1193$), and cuts extreme real-world plateau error on \texttt{hdfail} by $17.5\%$ ($0.1893 \to 0.1561$).
  \item \emph{Gradient complementarity of bounded-grid CRPS and $\lambda_{\mathrm{HL}} = 0.1$ terminal barrier smoothing:} Pure bounded-grid CRPS ($\lambda_{\mathrm{HL}} = 0$) already reduces ID tail error by $65.0\%$ ($0.1770 \to 0.0620$) and moderates tail retention on uncured tasks, yet---exactly as predicted by its bounded linear derivative $\propto (1 - p_{K-1})$ when warm-starting from $p_{K-1} \approx 0$ (Section~\ref{sec:crps})---under-recovers high survivor plateaus relative to full \texttt{FHT-CRPS} (ID tail error $0.0620$ vs.\ $0.0286$; \texttt{MCM Cure} $0.2691$ vs.\ $0.1193$; \texttt{hdfail} $0.1910$ vs.\ $0.1561$; pooled 63-cohort IBS $0.1401$ vs.\ $0.1395$). Combining \eqref{eq:bounded-crps} with the $0.1$ logarithmic terminal barrier captures the best of both geometries.
  \item \emph{Within-task censoring isolation as a causal and numerical safeguard:} Whereas upstream additive censoring shifts overflow \texttt{float32} variance on critical $\alpha = 1/2$ L\'evy draws, removing context-only isolation under positive multiplicative scaling yields virtually identical synthetic and pooled real-world accuracy ($0.1321$ ID, $0.1231$ OOD, $0.1584$ 3rd-party, $0.1394$ pooled 63-cohort IBS), proving that censoring isolation safeguards uncorrupted query laws and numerical stability rather than acting as a hidden performance confounder under latent supervision.
\end{enumerate}

\begin{table}[t]
\centering
\caption{Matched-budget ($10{,}000$-step, seed~$211$, identical $1024$-bin open-terminal grid) single-factor attribution ablations isolating latent open-bin categorical NLL ($-\log p_k$), pure bounded-grid CRPS ($\lambda_{\mathrm{HL}}=0$), and within-task causal censoring isolation across synthetic suites (ID $n=768$, OOD $n=384$, 3rd-Party $n=480$) and 63 real-world cohorts (single-model recalibrated IBS, static-gated pool with \texttt{SurvivalPFN}, and extreme plateau cohort \texttt{hdfail}). Best value per column is in \textbf{bold}.}
\label{tab:single-factor-ablation}
\footnotesize
\setlength{\tabcolsep}{2.6pt}
\resizebox{\textwidth}{!}{%
\begin{tabular}{lllccccccccc}
\toprule
 & & & \multicolumn{2}{c}{ID ($n=768$)} & \multicolumn{2}{c}{OOD ($n=384$)} & \multicolumn{2}{c}{3rd-Party ($n=480$)} & \multicolumn{3}{c}{Real 63 Cohorts (IBS $\downarrow$)} \\
\cmidrule(lr){4-5}\cmidrule(lr){6-7}\cmidrule(lr){8-9}\cmidrule(lr){10-12}
Model Arm & Prior & Loss & IBS $\downarrow$ & Tail $\downarrow$ & IBS $\downarrow$ & Tail $\downarrow$ & All IBS $\downarrow$ & MCM Tail $\downarrow$ & Single & Pool & \texttt{hdfail} \\
\midrule
\texttt{Base-RCLL} & Base & Obs.\ RCLL & 0.1411 & 0.1770 & 0.1289 & 0.2984 & 0.1615 & 0.4526 & -- & -- & -- \\
\texttt{Base-Latent-NLL} & Base & Latent $-\log p_k$ & 0.1453 & 0.1766 & 0.1306 & 0.2984 & 0.1633 & 0.4526 & 0.1454 & 0.1445 & 0.4370 \\
\texttt{Base-CRPS} & Base & Latent CRPS+HL & 0.1409 & 0.1766 & 0.1289 & 0.2984 & 0.1617 & 0.4526 & 0.1463 & -- & 0.4655 \\
\midrule
\texttt{FHT-RCLL} & Base+FHT & Obs.\ RCLL & \textbf{0.1320} & 0.1767 & 0.1233 & 0.2982 & 0.1592 & 0.4524 & -- & -- & -- \\
\texttt{FHT-Latent-NLL} & Base+FHT & Latent $-\log p_k$ & 0.1330 & 0.0292 & 0.1240 & \textbf{0.0626} & 0.1592 & 0.1247 & \textbf{0.1449} & 0.1396 & 0.1893 \\
\texttt{FHT-CRPS} ($\lambda_{\mathrm{HL}}=0$) & Base+FHT & Pure CRPS & 0.1330 & 0.0620 & 0.1235 & 0.1299 & 0.1591 & 0.2691 & 0.1470 & 0.1401 & 0.1910 \\
\texttt{FHT-CRPS} (no C-iso) & Base+FHT (no iso) & Latent CRPS+HL & 0.1321 & \textbf{0.0286} & 0.1231 & 0.0666 & \textbf{0.1584} & 0.1240 & 0.1460 & \textbf{0.1394} & \textbf{0.1477} \\
\texttt{FHT-CRPS} (full) & Base+FHT (iso) & Latent CRPS+HL & 0.1321 & \textbf{0.0286} & \textbf{0.1230} & 0.0650 & \textbf{0.1584} & \textbf{0.1193} & 0.1459 & 0.1395 & 0.1561 \\ 
\bottomrule
\end{tabular}%
}
\end{table}

\paragraph{Out-of-prior marginalization on independent non-homologous mechanisms (480 tasks) and uncured tail retention.}
To verify that forward marginalization \eqref{eq:bayes-posterior} under our boundary-projection prior generalizes beyond SDE-generated data rather than exploiting generator homology, we evaluate an independent $480$-task suite drawn exclusively from three classical biostatistical families absent from our training prior ($160$ tasks each): (i)~improper logistic--Weibull mixture cure models (\texttt{MCM Cure}), (ii)~strictly proper multimodal log-normal--gamma mixtures without cure (\texttt{Multimodal}), and (iii)~strictly proper piecewise-exponential crossing-hazard models without cure (\texttt{Crossing}).
Table~\ref{tab:third-party-synth} confirms two predictions of our theory.
First, \texttt{FHT-CRPS} generalizes decisively out-of-family, attaining the lowest overall latent IBS ($0.1584$), highest overall latent $C_{\mathrm{RMST}}$ ($0.6533$), and lowest latent IBS on \emph{every} individual classical mechanism ($0.1514$ on \texttt{MCM Cure}, $0.1638$ on \texttt{Multimodal}, and $0.1601$ on \texttt{Crossing}); in paired $480$-task bootstrap tests, \texttt{FHT-CRPS} significantly beats zero-shot \texttt{SurvivalPFN} ($\Delta\IBS = -0.0049$, $95\%$ CI $[-0.0054, -0.0043]$, $82.3\%$ task wins; latent $C_{\mathrm{RMST}}$ $+0.0086$), \texttt{Base-RCLL} ($\Delta\IBS = -0.0031$ $[-0.0035, -0.0027]$, $78.1\%$ wins), and \texttt{FHT-RCLL} ($\Delta\IBS = -0.0007$ $[-0.0010, -0.0005]$, $60.4\%$ wins).
Second, decomposing post-grid tail absolute error exposes the exact improper-prior trade-off anticipated in Section~\ref{sec:pooling}: overall $480$-task tail error drops by $29.7\%$ ($0.1553 \to 0.1092$, $\Delta = -0.0461$, $95\%$ CI $[-0.0562, -0.0358]$), driven by a $73.6\%$ reduction on improper \texttt{MCM Cure} ($0.4524 \to 0.1193$, recovering $0.3368$ mean residual tail mass vs.\ $\le 0.0002$ for all bounded and observed-RCLL arms).
Conversely, on the two \emph{strictly proper uncured} families where true post-grid mass is near zero, marginalizing under an improper-capable prior retains moderate residual tail mass ($0.1234$ on \texttt{Multimodal}; $0.0981$ on \texttt{Crossing}), raising post-grid tail error relative to \texttt{FHT-RCLL} ($0.0081 \to 0.1152$ and $0.0052 \to 0.0930$)---directly motivating shrinkage pooling toward the bounded expert when empirical tail evidence is absent.

\begin{table}[t]
\centering
\caption{Independent third-party non-homologous synthetic benchmark ($480$ tasks; $160$ per classical biostatistical mechanism: improper \texttt{MCM Cure} and strictly proper uncured \texttt{Multimodal} and \texttt{Crossing}) evaluated zero-shot across five arms. Both finite-window Latent IBS and post-grid residual Tail Abs.\ Err.\ are reported for every mechanism (\texttt{FHT-RCLL} corresponds to \texttt{C\_ot\_fht\_nll}, trained under dual-query observed discrete \texttt{surv\_nll} on the $50/50$ \texttt{Base+FHT} prior). Best value per column is in \textbf{bold}.}
\label{tab:third-party-synth}
\footnotesize
\setlength{\tabcolsep}{3.2pt}
\resizebox{\textwidth}{!}{%
\begin{tabular}{lccccccccc}
\toprule
 & \multicolumn{3}{c}{All Tasks ($n=480$)} & \multicolumn{2}{c}{MCM Cure ($n=160$)} & \multicolumn{2}{c}{Multimodal Uncured ($n=160$)} & \multicolumn{2}{c}{Crossing Uncured ($n=160$)} \\
\cmidrule(lr){2-4}\cmidrule(lr){5-6}\cmidrule(lr){7-8}\cmidrule(lr){9-10}
Model Arm & IBS $\downarrow$ & $C_{\mathrm{RMST}}$ $\uparrow$ & Tail Err.\ $\downarrow$ & IBS $\downarrow$ & Tail Err.\ $\downarrow$ & IBS $\downarrow$ & Tail Err.\ $\downarrow$ & IBS $\downarrow$ & Tail Err.\ $\downarrow$ \\
\midrule
SurvivalPFN (zero-shot) & 0.1633 & 0.6448 & 0.1553 & 0.1563 & 0.4526 & 0.1681 & 0.0082 & 0.1655 & 0.0052 \\
\texttt{Base-RCLL}      & 0.1615 & 0.6476 & 0.1553 & 0.1543 & 0.4526 & 0.1666 & 0.0082 & 0.1637 & 0.0052 \\
\texttt{Base-CRPS}      & 0.1617 & 0.6490 & 0.1553 & 0.1540 & 0.4526 & 0.1667 & 0.0082 & 0.1643 & 0.0053 \\
\texttt{FHT-RCLL}       & 0.1592 & 0.6530 & 0.1553 & 0.1531 & 0.4524 & 0.1641 & \textbf{0.0081} & 0.1604 & \textbf{0.0052} \\
\texttt{FHT-CRPS}       & \textbf{0.1584} & \textbf{0.6533} & \textbf{0.1092} & \textbf{0.1514} & \textbf{0.1193} & \textbf{0.1638} & 0.1152 & \textbf{0.1601} & 0.0930 \\
 
\bottomrule
\end{tabular}%
}
\end{table}

\begin{figure}[t]
  \centering
  \includegraphics[width=\textwidth]{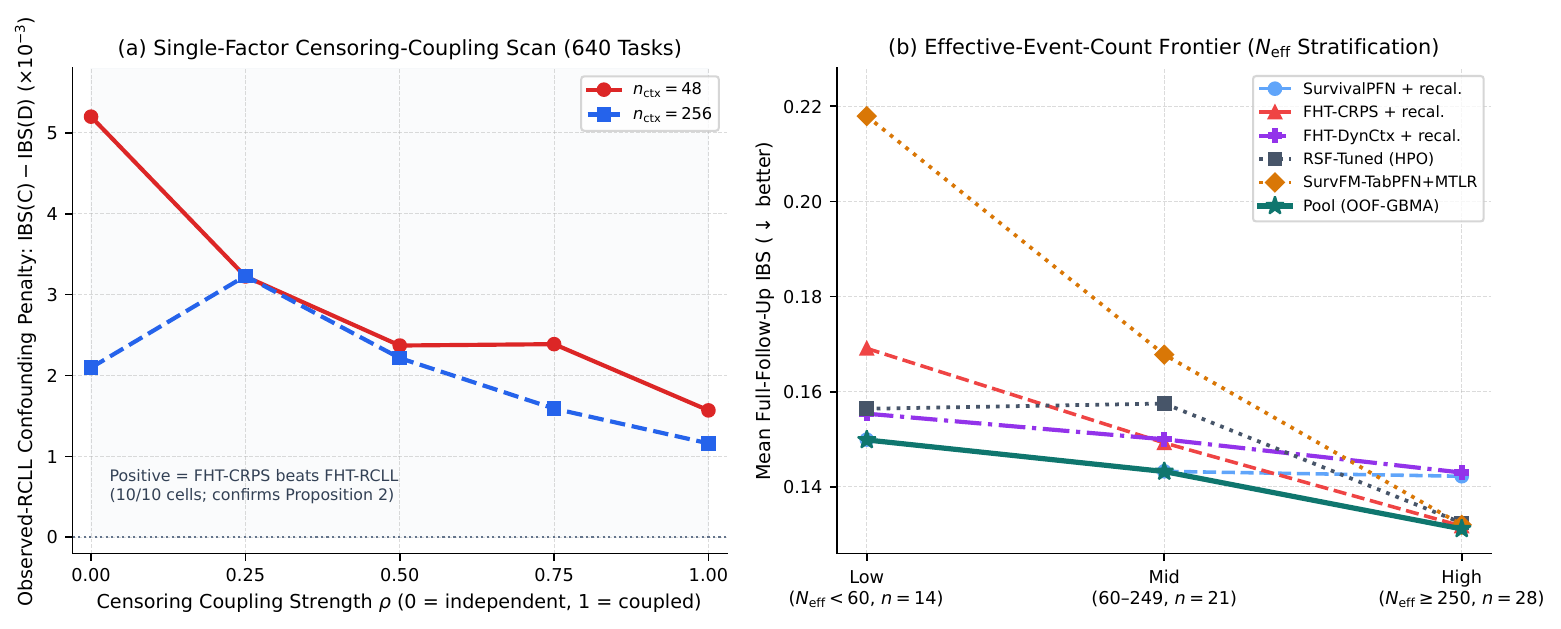}
  \caption{Mechanistic confirmation of finite-context censoring confounding and the real-world sample-size frontier.
  (a)~Single-factor test-time censoring-coupling sweep across $640$ synthetic tasks ($10$ cells): pretrained under coupled target-censoring tasks ($\rho_{\mathrm{train}} \approx 1$), observed-RCLL incurs a positive IBS penalty relative to latent-time bounded-grid CRPS in all $10/10$ cells---largest when test censoring decouples at small context ($n_{\mathrm{ctx}} = 48, \rho_{\mathrm{test}} = 0$) and attenuating toward larger context ($n_{\mathrm{ctx}} = 256$)---directly verifying Proposition~\ref{prop:confounding}.
  (b)~Real-world mean full-follow-up IBS stratified by effective training event count $N_{\mathrm{eff}}$ across 63 cohorts: dynamic-context training (\texttt{FHT-DynCtx}) cuts small-cohort degradation by $71.6\%$ yet regresses on large cohorts, and trainable \texttt{SurvFM-TabPFN+MTLR} improves large cohorts yet overfits severely on small and medium cohorts, whereas \texttt{Pool (OOF-GBMA)} hugs the lower error envelope across every sample-size stratum.}
  \label{fig:coupling-frontier}
\end{figure}

\paragraph{Single-factor censoring-coupling sweep (640 tasks; verifying Proposition~\ref{prop:confounding}).}
To test Proposition~\ref{prop:confounding}'s prediction that cross-task censoring-scale correlation distorts observed-RCLL predictions inside finite contexts via \eqref{eq:rcll-tilt}, we hold the latent event generator fixed and sweep test-time censoring-to-event scale coupling $\rho_{\mathrm{test}} \in \{0.00, 0.25, 0.50, 0.75, 1.00\}$ across context sizes $n_{\mathrm{ctx}} \in \{48, 256\}$ ($64$ tasks per cell; $640$ tasks total).
Because target-censoring calibration during pretraining induces $\rho_{\mathrm{train}} \approx 1$ across tasks (Section~\ref{sec:fht-prior}), Proposition~\ref{prop:confounding} predicts that \texttt{FHT-RCLL} internalizes this censoring-scale cue, suffering peak error when test censoring decouples ($\rho_{\mathrm{test}} = 0$) at small context ($n_{\mathrm{ctx}} = 48$) and attenuating as $n_{\mathrm{ctx}} = 256$ concentrates the posterior.
Figure~\ref{fig:coupling-frontier}(a) confirms every aspect of \eqref{eq:rcll-tilt}: \texttt{FHT-CRPS} beats \texttt{FHT-RCLL} in \emph{all $10/10$ cells}, with the observed-RCLL penalty $\IBS(\texttt{FHT-RCLL}) - \IBS(\texttt{FHT-CRPS})$ peaking at $+0.00520$ under $(n_{\mathrm{ctx}}=48, \rho_{\mathrm{test}}=0)$, contracting systematically at $n_{\mathrm{ctx}} = 256$ across every coupling level ($+0.00520 \to +0.00210$ at $\rho_{\mathrm{test}}=0$; $+0.00157 \to +0.00116$ at $\rho_{\mathrm{test}}=1.0$), and cutting post-grid tail error by $0.0426\text{--}0.0732$ in every cell.

\begin{figure}[t]
  \centering
  \includegraphics[width=\textwidth]{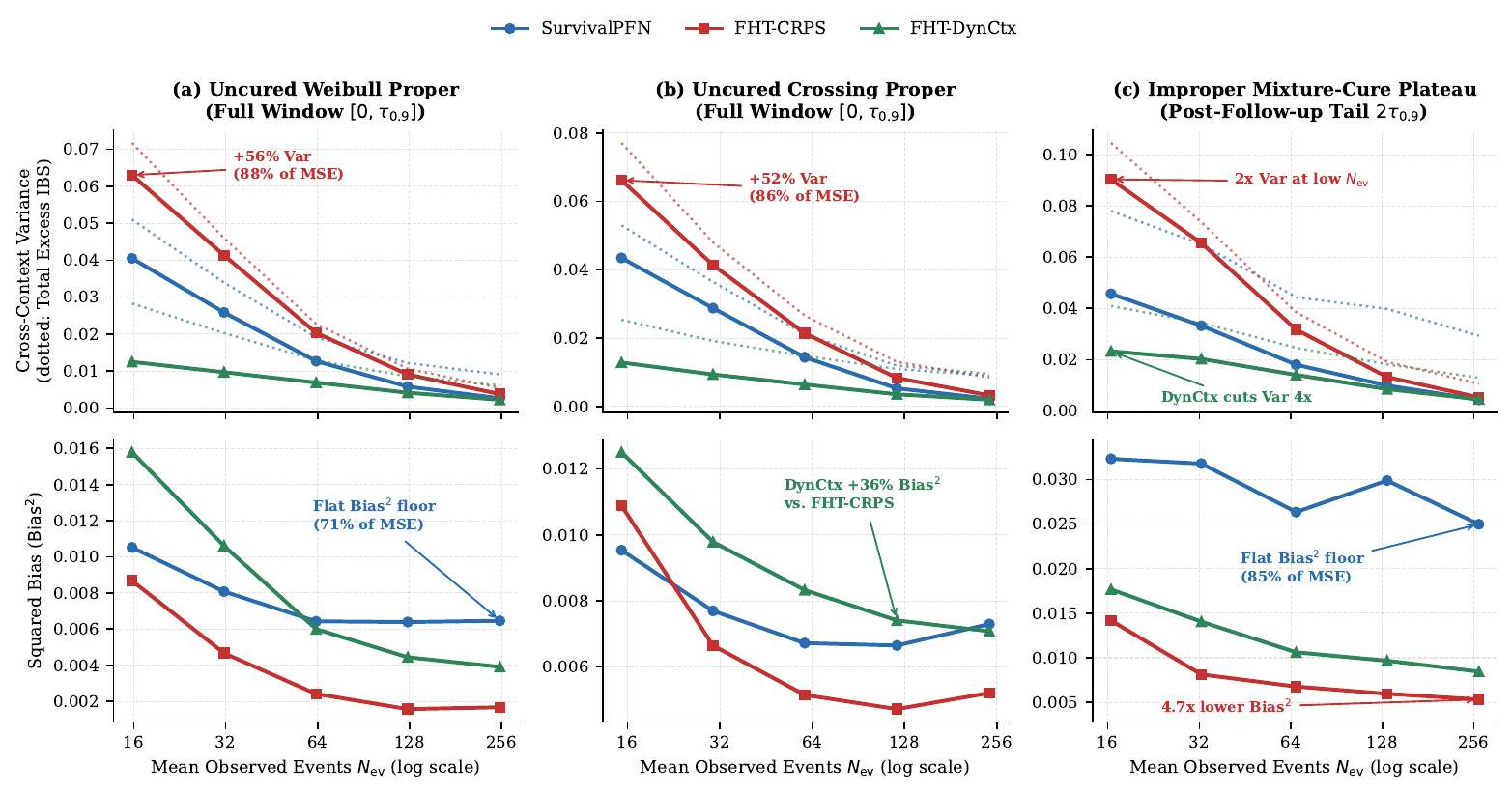}
  \caption{Exact empirical $\mathrm{Bias}^2$--Variance decomposition of excess squared survival error ($\mathrm{MSE} = \mathrm{Bias}^2 + \mathrm{Var}$) across three non-homologous synthetic regimes ($10$ mechanisms $\times$ $20$ context replicates $\times$ $96$ query points per cell) as mean observed event count $\Nev$ scales from $\approx 16$ ($n_{\mathrm{ctx}}=32$) to $\approx 255$ ($n_{\mathrm{ctx}}=512$). Top row: cross-context variance (solid) and total excess MSE (dotted); bottom row: squared bias ($\mathrm{Bias}^2$). Standalone \texttt{FHT-CRPS} loses at low $\Nev$ purely from $+52\%\text{--}98\%$ marginalization variance inflation while already achieving lower $\mathrm{Bias}^2$, then wins at high $\Nev$ by $40\%\text{--}64\%$ as \texttt{SurvivalPFN} stalls on a flat misspecification $\mathrm{Bias}^2$ floor; \texttt{FHT-DynCtx} cuts low-$\Nev$ variance $4\text{--}5\times$ only by inflating high-$\Nev$ $\mathrm{Bias}^2$.}
  \label{fig:bias-variance}
\end{figure}

\paragraph{Exact empirical $\mathrm{Bias}^2$--Variance decomposition across event counts (verifying \eqref{eq:bv-decomp}).}
Finally, to test the posterior marginalization trade-off \eqref{eq:bv-decomp} that underpins our shrinkage-pooling design in Section~\ref{sec:pooling}, we compute an exact empirical decomposition of excess squared survival error ($\mathrm{MSE} = \mathrm{Bias}^2 + \mathrm{Var}$) across three non-homologous synthetic regimes: strictly proper uncured Weibull, strictly proper uncured crossing hazards (both integrated over $[0, \tau_{0.9}]$), and improper logistic--Weibull mixture cure (\texttt{MCM Cure}, evaluated on the post-follow-up plateau horizon $2\tau_{0.9}$).
For each regime, we fix $10$ ground-truth mechanisms ($96$ query points per mechanism) and evaluate $20$ independent right-censored context draws at each context size $n_{\mathrm{ctx}} \in \{32, 64, 128, 256, 512\}$, spanning mean observed event counts $\Nev \approx 16 \to 255$ ($3{,}000$ context evaluations total; Figure~\ref{fig:bias-variance} and Table~\ref{tab:bias-variance}).
Three quantitative laws confirm the exact predictions of Section~\ref{sec:pooling}:
\begin{enumerate}[leftmargin=*,itemsep=1pt]
  \item \emph{Low-event error of standalone \texttt{FHT-CRPS} is posterior marginalization variance, not structural bias.} At $n_{\mathrm{ctx}} = 32$ ($\Nev \approx 16$), \texttt{FHT-CRPS} \emph{already} achieves lower $\mathrm{Bias}^2$ than \texttt{SurvivalPFN} on uncured Weibull ($0.0087$ vs.\ $0.0105$) and improper \texttt{MCM Cure} ($0.0142$ vs.\ $0.0323$), yet incurs higher total MSE purely because marginalizing over its broad $(0, \infty]$ prior under sparse censored endpoints inflates cross-context variance by $+52\%$ to $+98\%$ ($0.0630$ vs.\ $0.0405$ on Weibull; $0.0662$ vs.\ $0.0435$ on Crossing; $0.0904$ vs.\ $0.0457$ on \texttt{MCM Cure}), accounting for $86\%\text{--}89\%$ of total error.
  \item \emph{High-event error of bounded priors is a non-vanishing asymptotic $\mathrm{Bias}^2$ floor.} As $\Nev$ grows to $\approx 255$ ($n_{\mathrm{ctx}} = 512$), cross-context variance contracts $16\text{--}20\times$ for every estimator, exposing a flat misspecification $\mathrm{Bias}^2$ floor in bounded-prior \texttt{SurvivalPFN} ($71\%$ of Weibull MSE; $76\%$ of Crossing MSE; $85\%$ of \texttt{MCM Cure} tail MSE, with persistent signed downward plateau bias $-0.109$). By contrast, \texttt{FHT-CRPS} cuts high-event $\mathrm{Bias}^2$ by $3.9\times$ on Weibull ($0.0065 \to 0.0017$) and $4.7\times$ on \texttt{MCM Cure} ($0.0250 \to 0.0053$, signed bias $-0.016$), lowering total excess MSE by $40\%\text{--}64\%$.
  \item \emph{Single-checkpoint context scaling traces a variance-versus-bias Pareto frontier.} Dynamic-context pretraining (\texttt{FHT-DynCtx}) compresses low-event variance $4\text{--}5\times$ across all three regimes ($0.0630 \to 0.0125$ Weibull; $0.0662 \to 0.0129$ Crossing; $0.0904 \to 0.0233$ \texttt{MCM Cure}), yet raises high-event asymptotic $\mathrm{Bias}^2$ by $+36\%$ to $+134\%$ relative to \texttt{FHT-CRPS} ($0.0017 \to 0.0039$ Weibull; $0.0052 \to 0.0071$ Crossing; $0.0053 \to 0.0085$ \texttt{MCM Cure}).
\end{enumerate}
Together, Figure~\ref{fig:bias-variance} and Table~\ref{tab:bias-variance} prove that no single fixed-prior checkpoint simultaneously minimizes risk across scarce- and rich-event cohorts, establishing why evidence-adaptive Generalized-Bayes shrinkage pooling (\texttt{OOF-GBMA} / \texttt{OOF-Stack}) toward the low-variance bounded expert is statistically required rather than an ad-hoc ensemble heuristic.

\begin{table}[t]
\centering
\caption{Exact $\mathrm{Bias}^2$--Variance decomposition ($\mathrm{MSE} = \mathrm{Bias}^2 + \mathrm{Var}$) across three non-homologous synthetic regimes at low ($n_{\mathrm{ctx}}=32$, $\Nev \approx 16$), medium ($n_{\mathrm{ctx}}=128$, $\Nev \approx 63$), and high ($n_{\mathrm{ctx}}=512$, $\Nev \approx 255$) observed event counts. Best value per column within each regime is in \textbf{bold}.}
\label{tab:bias-variance}
\footnotesize
\setlength{\tabcolsep}{3.5pt}
\resizebox{\textwidth}{!}{%
\begin{tabular}{lccccccccc}
\toprule
 & \multicolumn{3}{c}{Low Events ($n_{\mathrm{ctx}}=32$, $\Nev \approx 16$)} & \multicolumn{3}{c}{Medium ($n_{\mathrm{ctx}}=128$, $\Nev \approx 63$)} & \multicolumn{3}{c}{High Events ($n_{\mathrm{ctx}}=512$, $\Nev \approx 255$)} \\
\cmidrule(lr){2-4}\cmidrule(lr){5-7}\cmidrule(lr){8-10}
Model & MSE $\downarrow$ & $\mathrm{Bias}^2$ $\downarrow$ & Var $\downarrow$ & MSE $\downarrow$ & $\mathrm{Bias}^2$ $\downarrow$ & Var $\downarrow$ & MSE $\downarrow$ & $\mathrm{Bias}^2$ $\downarrow$ & Var $\downarrow$ \\
\midrule
\multicolumn{10}{l}{\emph{Regime 1: Uncured Weibull Proper (full window $[0, \tau_{0.9}]$; $N_{\mathrm{ev}} \approx 15.8$ vs.\ $252.7$)}} \\
\texttt{SurvivalPFN} & 0.0510 & 0.0105 & 0.0405 & 0.0191 & 0.0064 & 0.0127 & 0.0091 & 0.0065 & 0.0026 \\
\texttt{Base-CRPS}   & 0.0481 & 0.0130 & 0.0351 & 0.0193 & 0.0055 & 0.0139 & 0.0079 & 0.0052 & 0.0027 \\
\texttt{FHT-CRPS}    & 0.0717 & \textbf{0.0087} & 0.0630 & 0.0228 & \textbf{0.0024} & 0.0203 & \textbf{0.0054} & \textbf{0.0017} & 0.0038 \\
\texttt{FHT-DynCtx}  & \textbf{0.0283} & 0.0158 & \textbf{0.0125} & \textbf{0.0129} & 0.0060 & \textbf{0.0069} & 0.0061 & 0.0039 & \textbf{0.0022} \\
\midrule
\multicolumn{10}{l}{\emph{Regime 2: Uncured Crossing Hazards Proper (full window $[0, \tau_{0.9}]$; $N_{\mathrm{ev}} \approx 15.3$ vs.\ $242.0$)}} \\
\texttt{SurvivalPFN} & 0.0530 & \textbf{0.0095} & 0.0435 & 0.0212 & 0.0067 & 0.0144 & 0.0096 & 0.0073 & 0.0023 \\
\texttt{Base-CRPS}   & 0.0499 & 0.0118 & 0.0381 & 0.0232 & 0.0060 & 0.0172 & 0.0089 & 0.0063 & 0.0026 \\
\texttt{FHT-CRPS}    & 0.0771 & 0.0109 & 0.0662 & 0.0266 & \textbf{0.0052} & 0.0215 & \textbf{0.0085} & \textbf{0.0052} & 0.0033 \\
\texttt{FHT-DynCtx}  & \textbf{0.0254} & 0.0125 & \textbf{0.0129} & \textbf{0.0148} & 0.0083 & \textbf{0.0065} & 0.0091 & 0.0071 & \textbf{0.0020} \\
\midrule
\multicolumn{10}{l}{\emph{Regime 3: Improper Mixture-Cure Plateau (post-follow-up tail $2\tau_{0.9}$; $N_{\mathrm{ev}} \approx 16.4$ vs.\ $265.8$)}} \\
\texttt{SurvivalPFN} & 0.0780 & 0.0323 & 0.0457 & 0.0444 & 0.0264 & 0.0180 & 0.0293 & 0.0250 & \textbf{0.0044} \\
\texttt{Base-CRPS}   & 0.0903 & 0.0306 & 0.0598 & 0.0425 & 0.0209 & 0.0215 & 0.0248 & 0.0201 & 0.0046 \\
\texttt{FHT-CRPS}    & 0.1046 & \textbf{0.0142} & 0.0904 & 0.0385 & \textbf{0.0068} & 0.0318 & \textbf{0.0106} & \textbf{0.0053} & 0.0053 \\
\texttt{FHT-DynCtx}  & \textbf{0.0410} & 0.0177 & \textbf{0.0233} & \textbf{0.0247} & 0.0106 & \textbf{0.0141} & 0.0130 & 0.0085 & 0.0045 \\ 
\bottomrule
\end{tabular}%
}
\end{table}

\section{Real-World Evaluation Across 63 Deduplicated Cohorts}
\label{sec:realworld}

We now test whether the theoretical mechanisms established in Sections~\ref{sec:fht-sde}--\ref{sec:synthetic} govern real-world survival prediction across heterogeneous clinical and industrial cohorts:
(i)~whether combining frozen bounded and $(0, \infty]$ FHT SDE experts via zero-gradient shrinkage pooling outperforms standalone priors, tuned classical estimators, and representation-transfer neural heads both strictly inside identifiable follow-up support and across full follow-up (Section~\ref{sec:rw-overall});
(ii)~whether real cohorts exhibit the two-regime early-agreement versus late-tail divergence predicted by \eqref{eq:bayes-posterior} across both bounded-support and unbounded strictly proper foundation models (Section~\ref{sec:rw-multihorizon});
(iii)~whether real-world accuracy across observed event counts obeys the posterior marginalization $\mathrm{Bias}^2$--Variance law \eqref{eq:bv-decomp} while exposing per-cohort inverse-fitting overfitting in trainable neural heads (Section~\ref{sec:rw-regime}); and
(iv)~whether conclusions remain invariant across cohort-inclusion scopes, pretraining seeds, recalibration ordering, runtime budgets, and infinite-median plateau regimes (Section~\ref{sec:rw-robustness}).

\subsection{Experimental Setup}

We evaluate across two public panels totaling \textbf{63 deduplicated real-world cohorts} spanning oncology, cardiovascular, transplant, intensive-care, labor-duration, customer-churn, and hardware-reliability studies: a \emph{primary panel} ($n = 42$) and a strictly deduplicated \emph{supplementary external panel} ($n = 21$, after excluding two source-overlapping entries prior to pooling).
To verify that conclusions do not rely on any single outlier or cohort-inclusion convention, we report sensitivity scopes excluding the extreme industrial benchmark \texttt{hdfail} ($n = 62$), restricting to cohorts completed by every baseline (\texttt{common61}, $n = 61$; primary $n = 40$), excluding non-independent or alternate-encoding cohorts (\texttt{strict59}, $n = 59$, removing \texttt{NCCTG}, \texttt{FRTCS}, \texttt{diabetes}, \texttt{hdfail}, and \texttt{hepatoCellular}), and isolating Freiburg \texttt{SurvPFN}'s official operating domain ($n_{\mathrm{total}} \le 1{,}000$ and $2 \le d \le 10$; $n = 16$ cohorts).

Each cohort is evaluated across 10 event-stratified random $70\%/30\%$ train/test splits with all preprocessing fitted strictly on each training split $\Dfit$.
We compare our recalibrated static pools (\texttt{Pool(SPFN, FHT)} and equal-budget \texttt{Pool(Base, FHT)}, including $3$-seed averages across seeds $211, 307, 401$) and fit-only evidence-adaptive shrinkage pools (\texttt{OOF-GBMA} and \texttt{OOF-Stack}) against three groups of comparators: (i)~internal single-model controls (raw and recalibrated \texttt{SurvivalPFN}, recalibrated \texttt{Base-CRPS}, raw and recalibrated \texttt{FHT-CRPS}, and dynamic-context \texttt{FHT-DynCtx}); (ii)~five classical survival models comprising three out-of-the-box baselines (\texttt{CoxPH}, \texttt{RSF}, \texttt{GBSA}) plus two fit-only $3$-fold hyperparameter-tuned tree ensembles (\texttt{RSF-Tuned}, \texttt{GBSA-Tuned}); and (iii)~six contemporary foundation-model baselines comprising four zero-shot survival foundation models (\texttt{SIC}, \citealp{seletkov2026sic}; Freiburg \texttt{SurvPFN}, \citealp{bohm2026survpfn}; \texttt{SurvFM-TabPFN} and \texttt{SurvFM-TabICL}, \citealp{lyu2026survfm}) plus two per-cohort inverse-fitted representation-transfer baselines training neural multi-task logistic regression heads atop frozen TabPFN and TabICL embeddings (\texttt{SurvFM-TabPFN+MTLR}, \texttt{SurvFM-TabICL+MTLR})---totaling \textbf{11 external baselines}.
Every internal arm and 9 of the 11 external baselines (including all $650$ splits of \texttt{RSF-Tuned}, \texttt{GBSA-Tuned}, \texttt{SurvFM-TabPFN+MTLR}, and \texttt{SurvFM-TabICL+MTLR}) achieved $100\%$ completion across all 63 cohorts; \texttt{SIC} failed on \texttt{hepatoCellular} and \texttt{SurvPFN} failed on \texttt{hdfail} (both marked with $\dagger$ and left un-imputed).
Metrics are averaged across splits within each cohort and macro-averaged equally across cohorts; paired comparisons use two-sided Wilcoxon signed-rank tests with Holm--Bonferroni adjustment within pre-specified contrast families and $5{,}000$-replicate dataset-level bootstrap $95\%$ confidence intervals (full protocol in Appendix~\ref{app:impl}).

\subsection{Overall Performance Across 63 Cohorts}
\label{sec:rw-overall}

\begin{table}[t]
\centering
\caption{Macro-averaged performance across all 63 deduplicated real-world cohorts (42 primary + 21 supplementary). $\Dlate = \IBS - \IBS@\tau_{0.8}$ denotes the descriptive horizon-extension IBS shift (cross-model differences cancel irreducible outcome variance identically; lower indicates smaller relative late-tail degradation). $\dagger$ marks 62 completed cohorts (\texttt{SIC} missing \texttt{hepatoCellular}; \texttt{SurvPFN} missing the extreme heavy-censoring cohort \texttt{hdfail}---on the matched 62 non-\texttt{hdfail} cohorts in Table~\ref{tab:main-excl-hdfail}, our pools achieve $0.1389$ [\texttt{OOF-Stack}] / $0.1391$ [\texttt{OOF-GBMA}] / $0.1392$ [static] and raw \texttt{SurvivalPFN} achieves $0.1417$ vs.\ $0.1561$ for \texttt{SurvPFN}). Best value per column is in \textbf{bold}.}
\label{tab:main-pooled63}
\footnotesize
\setlength{\tabcolsep}{4pt}
\resizebox{\textwidth}{!}{%
\begin{tabular}{lccccccc}
\toprule
Model & IBS $\downarrow$ & IBS@$\tau_{0.8}$ $\downarrow$ & $\Dlate$ $\downarrow$ & $C^{\mathrm{RMST}}_{0.8}$ $\uparrow$ & $C^{\mathrm{RMST}}_{\max}$ $\uparrow$ & D-cal $\chi^2$ $\downarrow$ & Pass (\%) $\uparrow$ \\
\midrule
CoxPH & 0.1549 & 0.1474 & +0.0075 & 0.6805 & 0.6805 & 13.77 & 83.3 \\
RSF & 0.1483 & 0.1415 & +0.0067 & 0.6821 & 0.6790 & 13.97 & 87.5 \\
RSF-Tuned (HPO) & 0.1461 & 0.1408 & +0.0054 & \textbf{0.6843} & \textbf{0.6820} & 16.87 & 88.1 \\
GBSA & 0.1466 & 0.1445 & +0.0021 & 0.6791 & 0.6791 & 16.52 & 81.9 \\
GBSA-Tuned (HPO) & 0.1459 & 0.1429 & +0.0030 & 0.6810 & 0.6810 & 18.09 & 84.3 \\
SIC$^{\dagger}$ & 0.1485 & 0.1482 & +0.0003 & 0.6577 & 0.6575 & 56.58 & 77.6 \\
SurvPFN$^{\dagger}$ & 0.1561 & 0.1445 & +0.0115 & 0.6710 & 0.6700 & 27.86 & 67.1 \\
SurvFM-TabPFN & 0.1558 & 0.1437 & +0.0122 & 0.6782 & 0.6721 & 72.33 & 44.3 \\
SurvFM-TabICL & 0.1582 & 0.1493 & +0.0089 & 0.6691 & 0.6635 & 78.23 & 37.6 \\
SurvFM-TabPFN+MTLR & 0.1630 & 0.1515 & +0.0116 & 0.6659 & 0.6650 & 24.89 & 54.1 \\
SurvFM-TabICL+MTLR & 0.1699 & 0.1587 & +0.0113 & 0.6536 & 0.6532 & 31.56 & 45.9 \\
\midrule
SurvivalPFN & 0.1455 & 0.1435 & +0.0020 & 0.6716 & 0.6720 & 13.28 & 77.5 \\
SurvivalPFN + recal. & 0.1443 & 0.1427 & +0.0016 & 0.6716 & 0.6718 & 6.30 & 95.1 \\
Base-CRPS + recal. & 0.1463 & 0.1423 & +0.0039 & 0.6791 & 0.6787 & 6.25 & 95.4 \\
FHT-CRPS & 0.1492 & 0.1467 & +0.0025 & 0.6808 & 0.6793 & 30.47 & 68.1 \\
FHT-CRPS + recal. & 0.1459 & 0.1434 & +0.0025 & 0.6809 & 0.6792 & 6.38 & 94.4 \\
FHT-DynCtx + recal. & 0.1481 & 0.1442 & +0.0039 & 0.6795 & 0.6786 & \textbf{5.93} & \textbf{96.5} \\
\midrule
Pool(SPFN, FHT) + recal. (Static) & 0.1395 & 0.1416 & -0.0021 & 0.6796 & 0.6798 & 6.33 & 94.8 \\
Pool(Base, FHT) + recal. (Static) & 0.1407 & 0.1416 & -0.0009 & 0.6818 & 0.6818 & 6.30 & 94.8 \\
Pool(SPFN, FHT) + recal. (3-seed) & 0.1394 & 0.1416 & \textbf{-0.0022} & 0.6797 & 0.6797 & 6.32 & 95.3 \\
Pool(SPFN, FHT) + OOF-GBMA & \textbf{0.1393} & 0.1415 & -0.0021 & 0.6760 & 0.6761 & 6.17 & 94.9 \\
Pool(Base, FHT) + OOF-GBMA & 0.1409 & 0.1418 & -0.0009 & 0.6805 & 0.6800 & 6.23 & 94.9 \\
Pool(SPFN, FHT) + OOF-Stack & 0.1423 & \textbf{0.1403} & +0.0020 & 0.6822 & 0.6812 & 6.19 & 94.6 \\
 
\bottomrule
\end{tabular}%
}
\end{table}

\begin{table}[t]
\centering
\caption{Pre-specified paired IBS tests for \texttt{Pool(SurvivalPFN, FHT-CRPS) + recal.} versus each reference model within the primary ($n=42$) and supplementary ($n=21$) panels separately. $\Delta$ is focal minus reference (negative favors our pool); W/L gives cohort win/loss counts; $p_{\mathrm{Holm}}$ is Holm-adjusted within each contrast family (external + raw \texttt{SurvivalPFN} above the rule; recalibrated internal single models below).}
\label{tab:prespecified-tests}
\footnotesize
\begin{tabular}{lcccccc}
\toprule
 & \multicolumn{3}{c}{Primary panel ($n=42$)} & \multicolumn{3}{c}{Supplementary panel ($n=21$)} \\
\cmidrule(lr){2-4}\cmidrule(lr){5-7}
Reference model & $\Delta$ IBS & W/L & $p_{\mathrm{Holm}}$ & $\Delta$ IBS & W/L & $p_{\mathrm{Holm}}$ \\
\midrule
SurvivalPFN & -0.0080 & 20/22 & 0.5605 & -0.0022 & 18/3 & 0.0112 \\
CoxPH & -0.0220 & 30/12 & 0.0007 & -0.0021 & 11/10 & 0.5168 \\
RSF & -0.0098 & 33/9 & 0.0012 & -0.0068 & 13/8 & 0.1052 \\
GBSA & -0.0091 & 33/9 & 0.0007 & -0.0031 & 17/4 & 0.1190 \\
SIC & -0.0101 & 31/10 & 0.0007 & -0.0087 & 16/5 & 0.0277 \\
SurvPFN & -0.0183 & 31/10 & 0.0003 & -0.0140 & 16/5 & 0.0454 \\
SurvFM-TabPFN & -0.0186 & 35/7 & $<10^{-4}$ & -0.0119 & 18/3 & 0.0005 \\
SurvFM-TabICL & -0.0198 & 36/6 & $<10^{-4}$ & -0.0165 & 19/2 & $<10^{-4}$ \\
\midrule
SurvivalPFN + recal. & -0.0069 & 26/16 & 0.0325 & -0.0008 & 16/5 & 0.0263 \\
FHT-CRPS + recal. & -0.0087 & 27/15 & 0.0040 & -0.0018 & 17/4 & 0.0050 \\
 
\bottomrule
\end{tabular}
\end{table}

\begin{table}[t]
\centering
\caption{Exploratory pooled paired tests across all 63 deduplicated cohorts for \texttt{Pool(SPFN, FHT) + OOF-GBMA} against all 11 external baselines, raw \texttt{SurvivalPFN}, and both recalibrated single-model constituents across full-follow-up IBS, finite-horizon RMST concordance ($C^{\mathrm{RMST}}_{0.8}$), and D-calibration $\chi^2$. $p_{\mathrm{Holm}}$ is Holm-adjusted within each contrast family per metric (12 external/raw comparators above the rule; recalibrated internal constituents below). Companion \texttt{OOF-Stack} tests on \texttt{common61} appear in Appendix Table~\ref{tab:pooled-tests-stack}.}
\label{tab:pooled-tests}
\footnotesize
\setlength{\tabcolsep}{3.5pt}
\resizebox{\textwidth}{!}{%
\begin{tabular}{lccccccccc}
\toprule
 & \multicolumn{3}{c}{IBS ($\downarrow$)} & \multicolumn{3}{c}{$C^{\mathrm{RMST}}_{0.8}$ ($\uparrow$)} & \multicolumn{3}{c}{D-cal $\chi^2$ ($\downarrow$)} \\
\cmidrule(lr){2-4}\cmidrule(lr){5-7}\cmidrule(lr){8-10}
Reference model & $\Delta$ & W/L & $p_{\mathrm{Holm}}$ & $\Delta$ & W/L & $p_{\mathrm{Holm}}$ & $\Delta$ & W/L & $p_{\mathrm{Holm}}$ \\
\midrule
SurvivalPFN & -0.0062 & 37/26 & 0.0137 & +0.0044 & 39/21 & 0.0726 & -7.11 & 39/24 & 0.0054 \\
CoxPH & -0.0155 & 44/19 & 0.0007 & -0.0044 & 29/34 & 1.0000 & -7.60 & 35/28 & 0.6535 \\
RSF & -0.0089 & 45/18 & 0.0003 & -0.0061 & 25/38 & 1.0000 & -7.80 & 32/31 & 0.9872 \\
RSF-Tuned (HPO) & -0.0068 & 45/18 & 0.0008 & -0.0082 & 27/36 & 0.9291 & -10.70 & 29/34 & 0.9872 \\
GBSA & -0.0073 & 50/13 & 0.0001 & -0.0031 & 31/32 & 1.0000 & -10.35 & 38/25 & 0.0039 \\
GBSA-Tuned (HPO) & -0.0066 & 48/15 & 0.0002 & -0.0049 & 30/33 & 1.0000 & -11.92 & 36/27 & 0.0310 \\
SIC & -0.0097 & 46/16 & $<10^{-4}$ & +0.0177 & 33/29 & 0.3453 & -50.41 & 37/25 & 0.0101 \\
SurvPFN & -0.0170 & 47/15 & $<10^{-4}$ & +0.0024 & 30/32 & 1.0000 & -21.61 & 44/18 & $<10^{-4}$ \\
SurvFM-TabPFN & -0.0165 & 55/8 & $<10^{-4}$ & -0.0021 & 28/35 & 1.0000 & -66.16 & 62/1 & $<10^{-4}$ \\
SurvFM-TabICL & -0.0188 & 55/8 & $<10^{-4}$ & +0.0069 & 33/30 & 1.0000 & -72.06 & 62/1 & $<10^{-4}$ \\
SurvFM-TabPFN+MTLR & -0.0237 & 46/17 & $<10^{-4}$ & +0.0101 & 35/28 & 1.0000 & -18.72 & 59/4 & $<10^{-4}$ \\
SurvFM-TabICL+MTLR & -0.0306 & 47/16 & $<10^{-4}$ & +0.0224 & 41/22 & 0.0539 & -25.39 & 62/1 & $<10^{-4}$ \\
\midrule
SurvivalPFN + recal. & -0.0050 & 44/19 & 0.0002 & +0.0045 & 29/9 & 0.0013 & -0.13 & 30/33 & 0.9939 \\
FHT-CRPS + recal. & -0.0065 & 37/20 & 0.0009 & -0.0049 & 26/30 & 0.2259 & -0.21 & 32/25 & 0.9939 \\
 
\bottomrule
\end{tabular}%
}
\end{table}

\begin{figure}[t]
  \centering
  \includegraphics[width=0.84\textwidth]{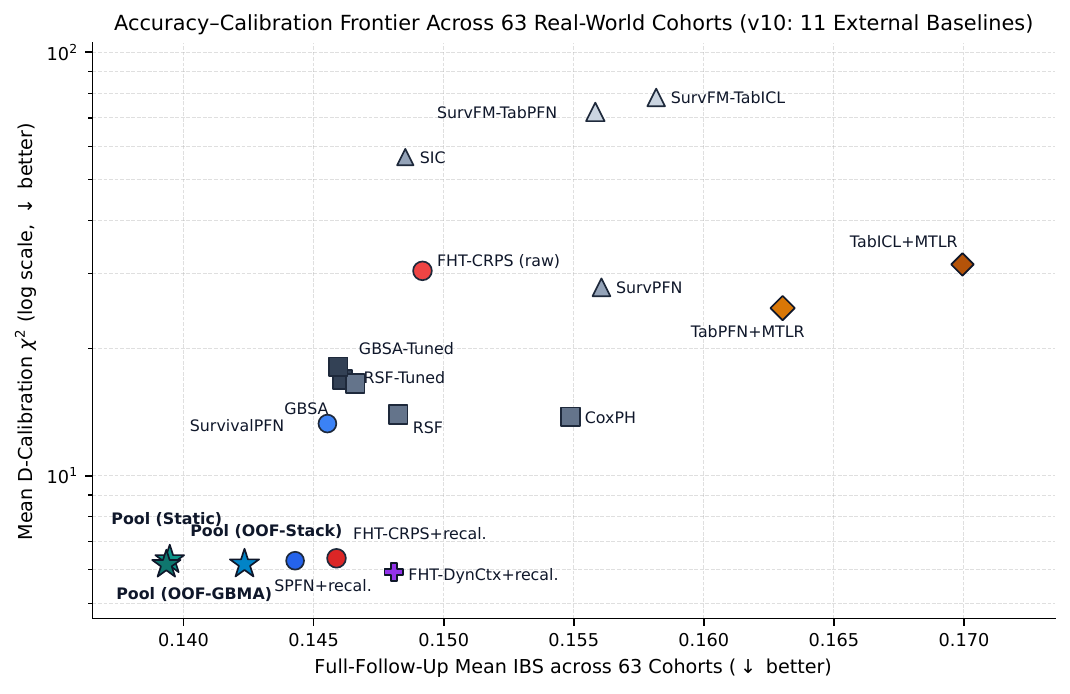}
  \caption{Accuracy--calibration frontier across 63 deduplicated real-world cohorts against all 11 external baselines. Horizontal axis: full-follow-up mean IBS (lower is better). Vertical axis: mean D-calibration $\chi^2$ on a log scale (lower is better). Marker area scales with $C^{\mathrm{RMST}}_{0.8}$. Both \texttt{OOF-GBMA} and the static recalibrated pool anchor the lower-left frontier, while \texttt{OOF-Stack} balances strong in-support accuracy and concordance; trainable \texttt{SurvFM+MTLR} heads improve calibration over zero-shot \texttt{SurvFM} yet remain far behind on both axes.}
  \label{fig:pareto}
\end{figure}

Tables~\ref{tab:main-pooled63}--\ref{tab:pooled-tests} and Figure~\ref{fig:pareto} summarize overall benchmark performance across three dimensions:
\begin{itemize}[leftmargin=*,itemsep=2pt]
  \item \textbf{Multi-horizon curve accuracy (IBS) and the selection-versus-aggregation duality:} \texttt{Pool(SPFN, FHT) + OOF-GBMA} attains the lowest mean full-follow-up IBS across all 63 cohorts ($0.1393$), closely followed by the $3$-seed static pool ($0.1394$) and single-seed static pool ($0.1395$). Fit-only $3$-fold HPO genuinely strengthens both classical tree baselines (\texttt{RSF}: $0.1483 \to 0.1461$; \texttt{GBSA}: $0.1466 \to 0.1459$), yet \texttt{OOF-GBMA} significantly outperforms \emph{all 11 external baselines} on pooled full-follow-up IBS (Table~\ref{tab:pooled-tests})---including \texttt{RSF-Tuned} ($-0.0068$, $-4.64\%$, $45/18$, $p_{\mathrm{Holm}} = 0.0008$), \texttt{GBSA-Tuned} ($-0.0066$, $-4.53\%$, $48/15$, $p_{\mathrm{Holm}} = 0.0002$), \texttt{CoxPH} ($-0.0155$, $p_{\mathrm{Holm}} = 0.0007$), \texttt{SIC} ($-0.0097$, $p_{\mathrm{Holm}} < 10^{-4}$), \texttt{SurvPFN} ($-0.0170$, $p_{\mathrm{Holm}} < 10^{-4}$), \texttt{SurvFM-TabPFN}/\texttt{TabICL} ($p_{\mathrm{Holm}} < 10^{-4}$), and both per-cohort trainable neural-head baselines \texttt{SurvFM-TabPFN+MTLR} ($-0.0237$, $-14.53\%$, $46/17$, $p_{\mathrm{Holm}} < 10^{-4}$) and \texttt{SurvFM-TabICL+MTLR} ($-0.0306$, $-18.01\%$, $47/16$, $p_{\mathrm{Holm}} < 10^{-4}$). Equally important, \texttt{Pool(SPFN, FHT) + OOF-Stack} attains the \emph{lowest} IBS strictly inside identifiable training follow-up support $[0, \max T_{\mathrm{fit}}]$ with \emph{zero post-support extrapolation} across all 40 evaluated models ($\IBS@\tau_{0.8} = 0.1403$ and $\IBS@\tau_{0.9} = 0.1445$, beating \texttt{RSF-Tuned} at $0.1408 / 0.1455$, with \texttt{OOF-GBMA} at $0.1415 / 0.1456$ also ahead of all foundation and GBSA baselines), as well as the lowest full IBS across every cohort scope excluding \texttt{hdfail} ($0.1389$ on 62 cohorts, $0.1383$ on \texttt{common61}, $0.1398$ on \texttt{strict59}, and $0.1457$ on Freiburg's 16-cohort official domain; Appendix Table~\ref{tab:pooled-tests-stack} confirms $p_{\mathrm{Holm}} \le 0.0003$ vs.\ both tuned trees). This contrast reflects a clean statistical duality between Gibbs posterior model selection \eqref{eq:oof-gbma} and convex forecast aggregation \eqref{eq:oof-stack}: on \texttt{hdfail} ($\Nev = 2{,}032$), $\Nev$-scaled posterior odds drive $w_{\mathrm{GBMA}} = 1.000$ and completely sever \texttt{SurvivalPFN}'s post-$\tau_{0.8}$ cliff, whereas \texttt{OOF-Stack} retains slight interior weight on \texttt{SurvivalPFN} from in-fold fit (raising 63-cohort full IBS to $0.1423$) while optimizing smooth variance reduction across all 62 regular cohorts. Crucially, both \texttt{OOF-GBMA} and the static pool significantly beat \emph{both} recalibrated single-model experts (\texttt{OOF-GBMA} vs.\ \texttt{SurvivalPFN + recal.}: $-0.0050$, $44/19$, $p_{\mathrm{Holm}} = 0.0002$; vs.\ \texttt{FHT-CRPS + recal.}: $-0.0065$, $37/20$, $p_{\mathrm{Holm}} = 0.0009$; significant in \emph{both} pre-specified panels individually in Table~\ref{tab:prespecified-tests}), ruling out recalibration as the sole driver. Transparently, \texttt{hdfail} accounts for roughly $73\%$ of the mean full-IBS magnitude gap relative to \texttt{SurvivalPFN + recal.} across 63 cohorts ($-0.0048$ vs.\ $-0.0013$ on the 62 remaining cohorts); on the 21 clinical supplementary cohorts without extreme outliers, the mean reduction is modest ($-0.0008$) yet consistent ($16/21 = 76.2\%$, $p_{\mathrm{Holm}} = 0.0263$).
  \item \textbf{Distributional calibration (D-calibration):} Consistent with its broader improper tail retention on uncured cohorts (Section~\ref{sec:synthetic}), uncalibrated \texttt{FHT-CRPS} exhibits substantial marginal miscalibration across the 63 cohorts (mean $\chi^2 = 30.47$, pass rate $68.1\%$), and zero-shot external foundation models fare even worse (\texttt{SurvPFN} $27.86$, \texttt{SIC} $56.58$, \texttt{SurvFM-TabPFN} $72.33$, \texttt{SurvFM-TabICL} $78.23$). Trainable MTLR heads partially improve \texttt{SurvFM} calibration ($24.89$ / $31.56$, pass rates $54.1\%$ / $45.9\%$) yet remain $4\text{--}5\times$ worse calibrated than our pools, while HPO tuning degrades classical tree calibration (\texttt{RSF}: $13.97 \to 16.87$; \texttt{GBSA}: $16.52 \to 18.09$). Event-adaptive post-pooling recalibration lowers \texttt{OOF-GBMA} mean $\chi^2$ to $6.17$ ($94.9\%$ pass rate; $6.19$ for \texttt{OOF-Stack}, $6.33$ for static pool, and $5.93$ / $96.5\%$ for \texttt{FHT-DynCtx + recal.}), significantly outperforming raw \texttt{SurvivalPFN} ($p_{\mathrm{Holm}} = 0.0054$), \texttt{GBSA}, \texttt{GBSA-Tuned} ($p_{\mathrm{Holm}} = 0.0310$), and all six external foundation baselines ($p_{\mathrm{Holm}} < 10^{-4}$).
  \item \textbf{Plateau-compatible discrimination ($C^{\mathrm{RMST}}_{0.8}$ and $C^{\mathrm{RMST}}_{\max}$):} \texttt{Pool(SPFN, FHT) + OOF-Stack} achieves $C^{\mathrm{RMST}}_{0.8} = 0.6822$ ($+0.0105$ over raw \texttt{SurvivalPFN}, $43/20$, $p_{\mathrm{Holm}} = 0.0004$), edging out default \texttt{RSF} ($0.6821$), \texttt{GBSA-Tuned} ($0.6810$), and \texttt{CoxPH} ($0.6805$) and matching \texttt{RSF-Tuned} ($0.6843$, $p_{\mathrm{Holm}} = 1.0$). Static \texttt{Pool(SPFN, FHT)} reaches $0.6796$ ($p_{\mathrm{Holm}} = 0.0039$ vs.\ raw \texttt{SurvivalPFN}) and equal-budget \texttt{Pool(Base, FHT)} reaches $0.6818$. Because \texttt{OOF-GBMA} applies stronger Occam shrinkage toward \texttt{SurvivalPFN} on small cohorts (mean weight $w_{\mathrm{GBMA}} = 0.175$ vs.\ $w_{\mathrm{static}} = 0.485$), its mean $C^{\mathrm{RMST}}_{0.8}$ is slightly more conservative ($0.6760$, $+0.0044$ over raw \texttt{SurvivalPFN}, at statistical parity with all classical baselines, $p_{\mathrm{Holm}} \ge 0.93$), offering practitioners a transparent choice between \texttt{OOF-GBMA} (lowest full-horizon IBS and best D-calibration) and \texttt{OOF-Stack} (highest concordance and zero-extrapolation in-support IBS).
\end{itemize}

\paragraph{Supplementary-panel comparison with classical baselines.}
On the 21-cohort supplementary panel alone (Table~\ref{tab:prespecified-tests}), our pool achieves lower mean full IBS than all three classical baselines---\texttt{CoxPH} ($0.1425$ vs.\ $0.1446$, $11/10$, $p_{\mathrm{Holm}} = 0.5168$), \texttt{RSF} ($-0.0068$, $13/8$, $p_{\mathrm{Holm}} = 0.1052$), and \texttt{GBSA} ($-0.0031$, $17/4$, $p_{\mathrm{Holm}} = 0.1190$)---though individual-panel contrasts against classical trees do not reach significance at $n=21$ after $8$-way Holm correction.
On the same 21 cohorts, however, our pool significantly beats all four external survival foundation baselines plus raw and recalibrated \texttt{SurvivalPFN}, and across all 63 pooled cohorts it significantly outperforms \texttt{CoxPH}, \texttt{RSF}, \texttt{RSF-Tuned}, \texttt{GBSA}, and \texttt{GBSA-Tuned} (all $p_{\mathrm{Holm}} \le 0.0013$) with $>2\times$ lower D-calibration $\chi^2$.

\paragraph{Real-world attribution across latent supervision, loss geometry, and FHT SDE prior expansion.}
Comparing single-model arms across the 63 cohorts aligns directly with our single-factor synthetic attributions in Table~\ref{tab:single-factor-ablation}.
Transitioning from released \texttt{SurvivalPFN} (observed discrete RCLL on the bounded Bernstein prior) to $10{,}000$-step continued pretraining on the \emph{same} bounded prior under latent supervision (\texttt{Base-Latent-NLL} at $0.1454$ recalibrated IBS and \texttt{Base-CRPS} at $0.1463$) eliminates Proposition~\ref{prop:confounding}'s censoring-scale hazard tilt and drives the bulk of the interior concordance gain ($C^{\mathrm{RMST}}_{0.8}$ $+0.0076$, $38/25$, $p = 0.0063$ for \texttt{Base-CRPS}), yet leaves post-boundary plateau collapse completely unresolved (\texttt{hdfail} IBS $0.4370$ for \texttt{Base-Latent-NLL} and $0.4655$ for \texttt{Base-CRPS + recal.}).
Holding $10{,}000$-step budget and latent CRPS+HL supervision strictly fixed while relaxing the prior to our $50/50$ FHT SDE boundary-projection mixture (\texttt{Base-CRPS} $\to$ \texttt{FHT-CRPS}) adds a further concordance increment ($+0.0015$, $41/22$, $p = 0.082$) and slashes \texttt{hdfail} plateau error by $>66\%$ ($0.4655 \to 0.1561$, outperforming both \texttt{FHT-Latent-NLL} at $0.1893$ and $\lambda_{\mathrm{HL}}=0$ pure CRPS at $0.1910$ in Table~\ref{tab:single-factor-ablation}), while incurring small-cohort marginalization variance that shrinkage pooling subsequently removes.

\subsection{Verifying Two-Regime Posterior Fallback: Multi-Horizon Tail Separation}
\label{sec:rw-multihorizon}

\begin{figure}[t]
  \centering
  \includegraphics[width=\textwidth]{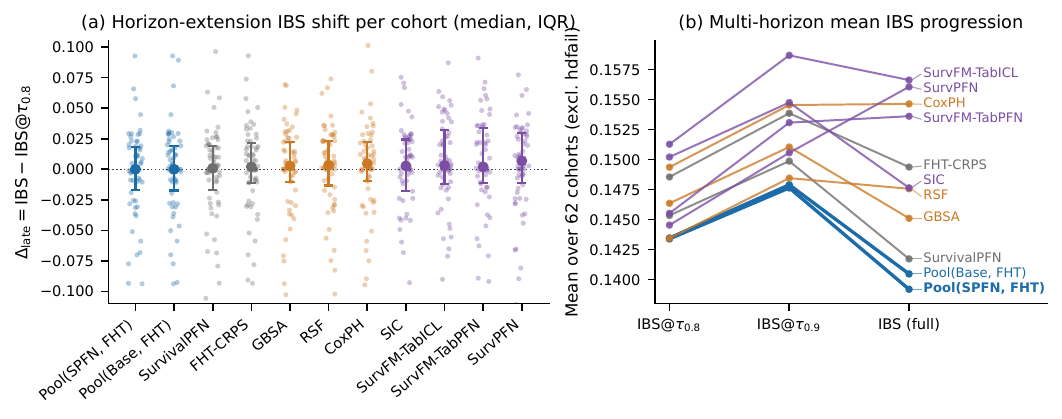}
  \caption{Multi-horizon IBS separation across the 62 cohorts excluding \texttt{hdfail}.
  (a)~Per-cohort distribution (median and IQR) of the descriptive horizon-extension IBS shift $\Dlate = \IBS - \IBS@\tau_{0.8}$; cross-model differences cancel irreducible oracle variance identically.
  (b)~Mean IBS progression across $\IBS@\tau_{0.8}$, strictly in-support $\IBS@\tau_{0.9}$, and full follow-up. \texttt{Pool(SurvivalPFN, FHT-CRPS) + recal.} occupies the lowest mean error across all three horizons ($0.1434 \to 0.1476 \to 0.1392$), whereas external foundation baselines and classical models separate upward as follow-up extends.}
  \label{fig:late-window}
\end{figure}

\begin{figure}[t]
  \centering
  \includegraphics[width=0.78\textwidth]{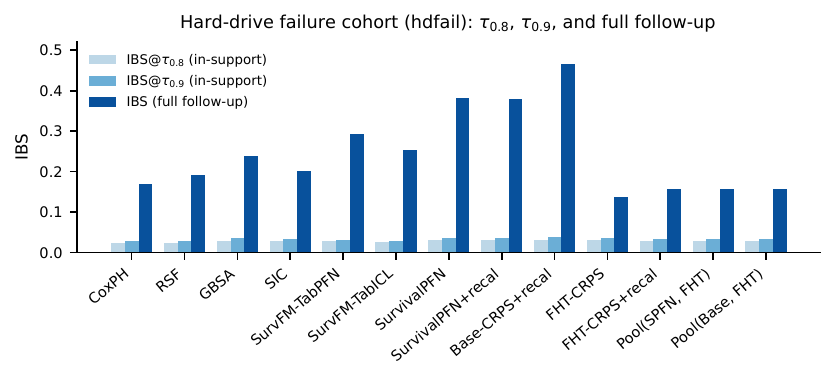}
  \caption{Multi-horizon IBS on the heavily censored hard-drive failure cohort (\texttt{hdfail}) across strictly in-support $\tau_{0.8}$ and $\tau_{0.9}$ as well as full follow-up. While all methods sit within a narrow band inside $\tau_{0.8}$ ($[0.024, 0.032]$) and $\tau_{0.9}$ ($[0.028, 0.039]$, where \texttt{FHT-CRPS + recal.} / \texttt{Pool} at $0.0335$ already improves over all \texttt{SurvivalPFN} and \texttt{Base-CRPS} arms at $0.0364\text{--}0.0394$), bounded-prior models surge in full follow-up (\texttt{SurvivalPFN} $0.3811$, \texttt{Base-CRPS + recal.} $0.4655$), whereas the FHT SDE prior reduces full-follow-up IBS to $0.1370$ uncalibrated and $0.1561$ after recalibration.}
  \label{fig:hdfail}
\end{figure}

Equation~\eqref{eq:bayes-posterior} in Section~\ref{sec:fht-sde} predicts a distinct temporal signature on real cohorts: during early-to-mid follow-up ($\tau_{0.8}$), dense at-risk counts constrain $\Pi(d\theta \mid \Dfit)$ so diverse priors agree closely; across sparse late tails ($\tau_{0.9}$ and full follow-up), predictions fall back onto $\Pi$, causing \emph{both} bounded-support ($\Prob(T^* \le b) = 1$) and unbounded strictly proper ($\Prob(T^* < \infty) = 1$) foundation models to diverge upward relative to a cure-capable $(0, \infty]$ pool.
Figures~\ref{fig:late-window} and~\ref{fig:hdfail} confirm this prediction.

Even after excluding \texttt{hdfail} ($n = 62$, Figure~\ref{fig:late-window}b; Appendix Table~\ref{tab:main-excl-hdfail}), \texttt{Pool(SurvivalPFN, FHT-CRPS) + recal.} ($0.1434$) and \texttt{RSF} ($0.1434$) tie at $\IBS@\tau_{0.8}$, while unbounded-Weibull Freiburg \texttt{SurvPFN} ($0.1445$) and truncated-window \texttt{SurvFM-TabPFN} ($0.1455$) trail by only $0.001\text{--}0.002$.
At strictly in-support, zero-extrapolation $\IBS@\tau_{0.9}$, our pool already separates to first place ($0.1476$ vs.\ \texttt{RSF} $0.1485$, raw \texttt{SurvivalPFN} $0.1499$, \texttt{SurvPFN} $0.1506$, and \texttt{SurvFM-TabPFN} $0.1531$).
Across full follow-up, every external comparator suffers a significantly larger horizon-extension shift $\Dlate$ than our pool ($\Dlate = -0.0042$, full IBS $0.1392$): notably, unbounded strictly proper \texttt{SurvPFN} diverges sharply to $0.1561$ ($\Dlate = +0.0115$; paired $\Dlate$ test vs.\ our pool: $50/7$ wins, $p = 5.4 \times 10^{-8}$), alongside \texttt{SurvFM-TabPFN} ($0.1536$, $\Dlate = +0.0081$, $44/13$, $p = 7.9 \times 10^{-7}$), \texttt{CoxPH} ($0.1546$, $+0.0053$, $p < 10^{-4}$), and \texttt{RSF} ($0.1476$, $+0.0041$, $45/12$, $p = 2.4 \times 10^{-5}$)---demonstrating empirically that unbounded proper support on $(0, \infty)$ without compactified $(0, \infty]$ cure dynamics and latent tail supervision still degrades across late follow-up.

Figure~\ref{fig:hdfail} exhibits this phase transition in its sharpest form on \texttt{hdfail} ($>94\%$ right-censoring with a pronounced reliability plateau).
Strictly inside training support, all methods cluster within $\IBS@\tau_{0.8} \in [0.0236, 0.0319]$ and $\IBS@\tau_{0.9} \in [0.0280, 0.0394]$, with \texttt{FHT-CRPS + recal.} and our pool ($0.0284$ / $0.0335$) already outperforming \texttt{SurvivalPFN} ($0.0302$ / $0.0364$) and \texttt{Base-CRPS} ($0.0308$ / $0.0375$).
Over full follow-up, bounded-prior \texttt{SurvivalPFN} surges twelvefold to $0.3811$ and \texttt{Base-CRPS + recal.} reaches $0.4655$, whereas \texttt{FHT-CRPS} slashes full IBS to $0.1370$ ($0.1561$ recalibrated and pooled).
Across all 63 cohorts (Appendix Figure~\ref{fig:late-vs-spfn}), uncalibrated \texttt{FHT-CRPS} delivers large late-horizon reductions on high-event plateau and heavy-tail cohorts (\texttt{hdfail}, \texttt{churn}, \texttt{employee}, \texttt{SUPPORT}, \texttt{NWTCO}, \texttt{PDM}, \texttt{dataOvarian1}) while incurring variance penalties on scarce-event clinical studies (\texttt{vlbw}, \texttt{burn}, \texttt{micro.censure}, \texttt{Bergamaschi})---the exact two-sided regime transition governed by \eqref{eq:bv-decomp}.

\subsection{Verifying the Real-World Bias--Variance Frontier, OOF-GBMA Recovery, and Inverse-Fitting Overfitting}
\label{sec:rw-regime}

\begin{table}[t]
\centering
\caption{Stratified analysis by static event-count gate saturation across all 63 cohorts. Cohorts are partitioned into the 15 high-event cohorts where the analytic gate \eqref{eq:gate} places full weight on \texttt{FHT-CRPS} (all four core metrics identical within $10^{-6}$) and the 48 remaining small-to-moderate event cohorts.}
\label{tab:regime}
\footnotesize
\begin{tabular}{lclccc}
\toprule
Regime & $n$ & Comparison (all arms recalibrated) & $\Delta$ & W/L & $p$ \\
\midrule
Gate saturated & 15 & FHT-CRPS vs.\ SurvivalPFN (IBS) & -0.0172 & 10/5 & 0.1514 \\
 &  & Pool vs.\ SurvivalPFN (IBS) & -0.0172 & 10/5 & 0.1514 \\
 &  & Pool vs.\ FHT-CRPS (IBS) & +0.0000 & 8/7 & 1.0000 \\
 &  & FHT-CRPS vs.\ SurvivalPFN ($C^{\mathrm{RMST}}_{0.8}$) & +0.0192 & 12/3 & 0.0015 \\
\midrule
Gate not saturated & 48 & FHT-CRPS vs.\ SurvivalPFN (IBS) & +0.0075 & 17/31 & 0.0055 \\
 &  & Pool vs.\ SurvivalPFN (IBS) & -0.0009 & 32/16 & 0.0036 \\
 &  & Pool vs.\ FHT-CRPS (IBS) & -0.0084 & 36/12 & $<10^{-4}$ \\
 &  & FHT-CRPS vs.\ SurvivalPFN ($C^{\mathrm{RMST}}_{0.8}$) & +0.0062 & 26/22 & 0.2960 \\
 
\bottomrule
\end{tabular}
\end{table}

\begin{figure}[t]
  \centering
  \includegraphics[width=\textwidth]{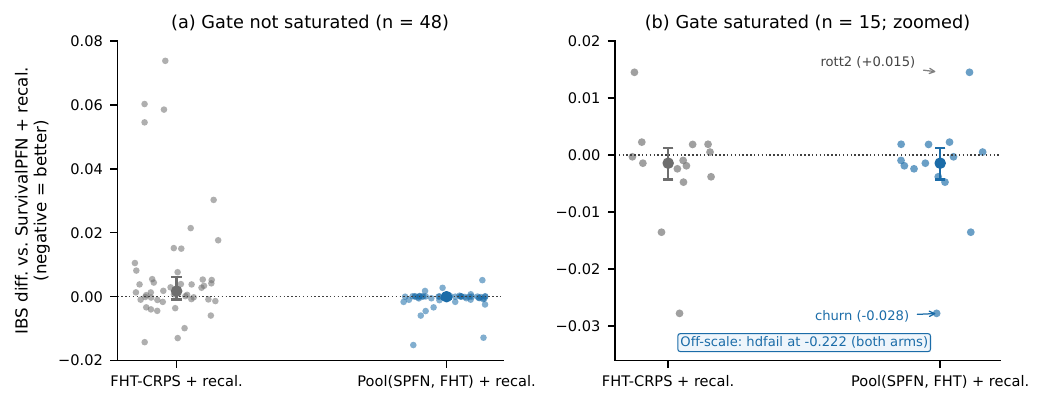}
  \caption{IBS difference relative to \texttt{SurvivalPFN + recal.} (negative favors the tested model) stratified by static gate saturation.
  (a)~On the 48 small-to-moderate event cohorts where the gate is not saturated, standalone \texttt{FHT-CRPS + recal.} degrades significantly ($+0.0075$, $p = 0.0055$), whereas pooling eliminates the variance penalty and significantly improves over \emph{both} single models ($32/16$, $p = 0.0036$ vs.\ \texttt{SurvivalPFN + recal.}; $36/12$, $p < 10^{-4}$ vs.\ \texttt{FHT-CRPS + recal.}).
  (b)~On the 15 high-event cohorts where the static gate saturates to \texttt{FHT-CRPS}, 10/15 cohorts improve (led by \texttt{hdfail} at $-0.222$ and \texttt{churn} at $-0.028$), while 5/15 regress (most notably \texttt{rott2} at $+0.015$), exposing the exact boundary that \texttt{OOF-GBMA} resolves in Table~\ref{tab:oof-recovery}.}
  \label{fig:regime}
\end{figure}

To test whether our synthetic $\mathrm{Bias}^2$--Variance law (Table~\ref{tab:bias-variance}, Figure~\ref{fig:bias-variance}) and our forward-versus-inverse amortization thesis (Section~\ref{sec:fht-sde}) hold on clinical tables, we stratify the 63 cohorts by mean training-split observed event count $\Nev = \sum_{i \in \Dfit} \Delta_i$ (denoted $N_{\mathrm{eff}} \equiv \Nev$ in Figure~\ref{fig:coupling-frontier}b and Tables~\ref{tab:oof-recovery}--\ref{tab:neff-frontier}).
Tables~\ref{tab:regime}--\ref{tab:neff-frontier} and Figures~\ref{fig:coupling-frontier}(b) and~\ref{fig:regime} confirm three theoretical predictions:
\begin{enumerate}[leftmargin=*,itemsep=2pt]
  \item \emph{Variance-dominated small-to-moderate event regime ($n = 48$):} Matching \eqref{eq:bv-decomp}, standalone \texttt{FHT-CRPS + recal.} degrades significantly relative to \texttt{SurvivalPFN + recal.} across the 48 non-saturated cohorts (mean IBS $+0.0075$, $17/31$, $p = 0.0055$). Shrinkage pooling eliminates this marginalization-variance penalty and significantly outperforms \emph{both} single experts ($-0.0009$, $32/16$, $p = 0.0036$ vs.\ \texttt{SurvivalPFN + recal.}; $-0.0084$, $36/12$, $p < 10^{-4}$ vs.\ \texttt{FHT-CRPS + recal.}), strictly beating both constituents simultaneously on $20$ of $44$ interior-blended cohorts.
  \item \emph{Separating high-event proper decay from true plateaus via \texttt{OOF-GBMA} (Table~\ref{tab:oof-recovery}):} Even when $\Nev$ is large ($380\text{--}1{,}100+$), several chronic clinical mortality cohorts follow persistent proper decay without a substantial cure plateau (e.g., Rotterdam breast cancer mortality \texttt{rott2} at $\Nev = 892$ and post-myocardial-infarction mortality \texttt{TRACE} at $\Nev = 670$). Because the static gate inspects only $\Nev$, it switches unconditionally to \texttt{FHT-CRPS} and incurs improper-tail misspecification (\texttt{rott2} $+0.0145$, \texttt{rdata} $+0.0051$, \texttt{TRACE} $+0.0023$, \texttt{scania} $+0.0019$). Conditioning Gibbs posterior odds on fit-only OOF proper risk via \eqref{eq:oof-gbma} eliminates \emph{every} such regression---automatically reverting to $w_{\mathrm{GBMA}} = 0.000$ on \texttt{rott2}, \texttt{rdata}, \texttt{TRACE}, and \texttt{scania}, selecting variance-reducing interior blends that beat \emph{both} single experts on \texttt{Dialysis} ($w_{\mathrm{GBMA}} = 0.081$, $-0.0029$) and \texttt{divorce} ($w_{\mathrm{GBMA}} = 0.046$, $-0.0021$, where uncalibrated late slope improved yet overall recalibrated fit favors mostly bounded decay), and preserving $w_{\mathrm{GBMA}} = 1.000$ on every genuine plateau cohort (\texttt{hdfail}, \texttt{churn}, \texttt{employee}, \texttt{SUPPORT}, \texttt{NWTCO}). Its conservative prior occasionally under-weights \texttt{FHT-CRPS} on modest-gain cohorts (\texttt{dataDIVAT1} $+0.0038$, \texttt{colon} $+0.0036$), yielding $0.1393$ overall IBS alongside our best pooled D-calibration ($\chi^2 = 6.17$).
  \item \emph{Real-world $\mathrm{Bias}^2$--Variance Pareto frontier and per-cohort inverse-fitting collapse in \texttt{SurvFM+MTLR} (Table~\ref{tab:neff-frontier}, Figure~\ref{fig:coupling-frontier}b):} Partitioning cohorts into Low ($\Nev < 60$, $n=14$), Mid ($60\text{--}249$, $n=21$), and High ($\ge 250$, $n=28$; plus High ex-\texttt{hdfail}, $n=27$) reproduces our synthetic mechanism laws verbatim on real data. First, on Low-$\Nev$ cohorts, the $+0.0192$ gap of standalone \texttt{FHT-CRPS + recal.} ($0.1691$ vs.\ $0.1499$) is $77\%$ prior-breadth marginalization variance ($+0.0148$, \texttt{FHT-CRPS} minus \texttt{Base-CRPS}); dynamic-context pretraining (\texttt{FHT-DynCtx + recal.}) cuts Low-$\Nev$ degradation by $71.6\%$ ($0.1691 \to 0.1554$, Low D-cal $3.24$) \emph{only by inflating High-$\Nev$ IBS by $+0.0112$} ($0.1318 \to 0.1430$)---mirroring Table~\ref{tab:bias-variance}'s synthetic variance-versus-bias frontier, whereas \texttt{OOF-GBMA} dominates every stratum ($0.1499 / 0.1432 / 0.1312$). Second, trainable \texttt{SurvFM-TabPFN+MTLR} and \texttt{TabICL+MTLR} provide a striking real-world demonstration of Section~\ref{sec:fht-sde}'s forward-versus-inverse asymmetry: while per-cohort gradient fitting of neural MTLR survival heads excels when events are abundant (High-$\Nev$ IBS $0.1468 \to 0.1320$, $C^{\mathrm{RMST}}_{0.8} = 0.6944$), solving an inverse multi-horizon survival problem by gradient descent on a single scarce-event right-censored table collapses into severe overfitting across the $55.6\%$ of cohorts with $\Nev < 250$ (Low IBS $0.2179 / 0.2342$, D-cal $22.30 / 34.61$; Mid IBS $0.1678 / 0.1771$). Even on High-$\Nev$ cohorts where MTLR is strongest, zero-gradient \texttt{OOF-GBMA} still leads in IBS ($0.1312$ vs.\ $0.1320 / 0.1324$) with $4.7\times$ better calibration ($6.58$ vs.\ $30.46 / 32.48$), and both \texttt{OOF-GBMA} ($0.1302$) and \texttt{OOF-Stack} ($0.1296$) beat \texttt{RSF-Tuned} ($0.1303$), \texttt{GBSA-Tuned} ($0.1305$), and both \texttt{SurvFM+MTLR} arms ($0.1337 / 0.1346$) on High ex-\texttt{hdfail}.
\end{enumerate}

\begin{table}[t]
\centering
\caption{Per-cohort adaptation of fit-only \texttt{OOF-GBMA} versus the analytic static gate across high-event cohorts ($N_{\mathrm{eff}} \equiv \Nev$): \texttt{OOF-GBMA} automatically shrinks back toward the bounded expert on proper-decay regression cohorts (top) while preserving $w_{\mathrm{GBMA}} = 1.000$ on genuine plateau/heavy-tail cohorts (bottom).}
\label{tab:oof-recovery}
\footnotesize
\setlength{\tabcolsep}{4.5pt}
\begin{tabular}{lcccccc}
\toprule
Cohort & $N_{\mathrm{eff}}$ & $w_{\mathrm{static}}$ & $w_{\mathrm{GBMA}}$ & Static IBS & OOF-GBMA IBS & $\Delta$ IBS ($\downarrow$) \\
\midrule
\multicolumn{7}{l}{\emph{High-event cohorts where static gate blindly switched to FHT-CRPS (recovered by OOF-GBMA)}} \\
\texttt{rott2} & 892 & 1.000 & 0.000 & 0.1746 & 0.1600 & \textbf{-0.0145} \\
\texttt{rdata} & 383 & 0.993 & 0.000 & 0.1724 & 0.1672 & \textbf{-0.0051} \\
\texttt{Dialysis} & 1118 & 1.000 & 0.081 & 0.1470 & 0.1442 & \textbf{-0.0029} \\
\texttt{TRACE} & 670 & 1.000 & 0.000 & 0.1599 & 0.1577 & \textbf{-0.0023} \\
\texttt{divorce} & 724 & 1.000 & 0.046 & 0.1897 & 0.1875 & \textbf{-0.0021} \\
\texttt{scania} & 756 & 1.000 & 0.000 & 0.1691 & 0.1672 & \textbf{-0.0019} \\
\midrule
\multicolumn{7}{l}{\emph{High-event plateau / heavy-tail cohorts (tail gains preserved by OOF-GBMA)}} \\
\texttt{hdfail} & 2032 & 1.000 & 1.000 & 0.1561 & 0.1561 & 0.0000 \\
\texttt{churn} & 654 & 1.000 & 1.000 & 0.0737 & 0.0737 & 0.0000 \\
\texttt{employee} & 1392 & 1.000 & 1.000 & 0.1211 & 0.1211 & 0.0000 \\
\texttt{SUPPORT} & 4225 & 1.000 & 1.000 & 0.1831 & 0.1831 & 0.0000 \\
\texttt{NWTCO} & 400 & 0.996 & 1.000 & 0.0974 & 0.0974 & 0.0000 \\
 
\bottomrule
\end{tabular}
\end{table}

\begin{table}[t]
\centering
\caption{Observed-event-count ($N_{\mathrm{eff}} \equiv \Nev$) stratified IBS and D-calibration $\chi^2$ across all 63 cohorts (Low $<60$, Mid $60\text{--}249$, High $\ge 250$, and High excluding \texttt{hdfail}). Best value per column is in \textbf{bold}.}
\label{tab:neff-frontier}
\footnotesize
\setlength{\tabcolsep}{3.2pt}
\resizebox{\textwidth}{!}{%
\begin{tabular}{lcccccccc}
\toprule
 & \multicolumn{2}{c}{Low ($<60$, $n=14$)} & \multicolumn{2}{c}{Mid ($60\text{--}249$, $n=21$)} & \multicolumn{2}{c}{High ($\ge 250$, $n=28$)} & \multicolumn{2}{c}{High ex-\texttt{hdfail} ($n=27$)} \\
\cmidrule(lr){2-3}\cmidrule(lr){4-5}\cmidrule(lr){6-7}\cmidrule(lr){8-9}
Model & IBS $\downarrow$ & D-cal $\downarrow$ & IBS $\downarrow$ & D-cal $\downarrow$ & IBS $\downarrow$ & D-cal $\downarrow$ & IBS $\downarrow$ & D-cal $\downarrow$ \\
\midrule
RSF-Tuned (HPO) & 0.1564 & 3.52 & 0.1575 & 6.51 & 0.1324 & 31.32 & 0.1303 & 32.39 \\
GBSA-Tuned (HPO) & 0.1575 & 3.70 & 0.1538 & 8.18 & 0.1343 & 32.71 & 0.1305 & 32.80 \\
SurvFM-TabPFN & 0.1797 & 7.85 & 0.1520 & 18.22 & 0.1468 & 145.14 & 0.1414 & 141.95 \\
SurvFM-TabPFN+MTLR & 0.2179 & 22.30 & 0.1678 & 19.18 & 0.1320 & 30.46 & 0.1337 & 31.48 \\
SurvFM-TabICL+MTLR & 0.2342 & 34.61 & 0.1771 & 28.31 & 0.1324 & 32.48 & 0.1346 & 33.58 \\
\midrule
SurvivalPFN + recal. & 0.1499 & 4.37 & 0.1433 & 6.84 & 0.1422 & 6.86 & 0.1335 & 7.08 \\
Base-CRPS + recal. & 0.1543 & 4.44 & 0.1438 & 6.76 & 0.1441 & 6.77 & 0.1322 & 6.97 \\
FHT-CRPS + recal. & 0.1691 & 5.35 & 0.1492 & \textbf{6.43} & 0.1318 & 6.86 & 0.1308 & 7.08 \\
FHT-DynCtx + recal. & 0.1554 & \textbf{3.24} & 0.1500 & 6.90 & 0.1430 & \textbf{6.54} & 0.1364 & \textbf{6.76} \\
\midrule
Pool(SPFN, FHT) + recal. (Static) & \textbf{0.1497} & 4.33 & \textbf{0.1430} & 6.84 & 0.1317 & 6.95 & 0.1308 & 7.17 \\
Pool(SPFN, FHT) + OOF-GBMA & 0.1499 & 4.36 & 0.1432 & 6.82 & \textbf{0.1312} & 6.58 & 0.1302 & 6.79 \\
Pool(SPFN, FHT) + OOF-Stack & 0.1503 & 4.22 & 0.1434 & 6.84 & 0.1376 & 6.68 & \textbf{0.1296} & 6.89 \\
 
\bottomrule
\end{tabular}%
}
\end{table}

\subsection{Robustness, Multi-Seed Stability, Runtime, and RMST Concordance Audit}
\label{sec:rw-robustness}

\begin{table}[t]
\centering
\caption{Sensitivity of full-follow-up IBS conclusions across four benchmark scopes, including Freiburg \texttt{SurvPFN}'s official domain ($n_{\mathrm{total}} \le 1{,}000, 2 \le d \le 10$). ``Best external'' selects the lowest-IBS model among all 11 external baselines (including HPO-tuned trees). Paired tests report cohort W/L and Holm-adjusted $p_{\mathrm{Holm}}$ for \texttt{OOF-GBMA} within each scope.}
\label{tab:sensitivity}
\footnotesize
\setlength{\tabcolsep}{3.0pt}
\resizebox{\textwidth}{!}{%
\begin{tabular}{lcccccccc}
\toprule
Cohort scope & $n$ & OOF-GBMA & OOF-Stack & Static Pool & SPFN+recal & Best external & vs.\ SPFN+recal & vs.\ Best ext. \\
\midrule
All deduplicated cohorts & 63 & \textbf{0.1393} & 0.1423 & 0.1395 & 0.1443 & GBSA-Tuned (HPO) (0.1459) & 44/19, 0.0002 & 48/15, 0.0002 \\
All baselines complete (\texttt{common61}) & 61 & 0.1385 & \textbf{0.1383} & 0.1386 & 0.1400 & GBSA-Tuned (HPO) (0.1437) & 43/18, 0.0002 & 46/15, 0.0006 \\
Strict independent complete (\texttt{strict59}) & 59 & 0.1400 & \textbf{0.1398} & 0.1402 & 0.1415 & GBSA-Tuned (HPO) (0.1456) & 42/17, 0.0002 & 45/14, 0.0004 \\
Freiburg official domain ($n\le 1000, d\le 10$) & 16 & 0.1461 & \textbf{0.1457} & 0.1459 & 0.1471 & RSF-Tuned (HPO) (0.1509) & 10/6, 0.3500 & 13/3, 0.0251 \\
 
\bottomrule
\end{tabular}%
}
\end{table}

Table~\ref{tab:sensitivity} confirms scope invariance across four cohort subsets against the strongest of all 11 external baselines (\texttt{GBSA-Tuned} on the 63-, 61-, and 59-cohort views; \texttt{RSF-Tuned} on Freiburg's 16-cohort official domain): \texttt{OOF-GBMA} leads all 63 cohorts ($0.1393$, $p_{\mathrm{Holm}} = 0.0002$ vs.\ \texttt{GBSA-Tuned}), while \texttt{OOF-Stack} leads \texttt{common61} ($0.1383$), \texttt{strict59} ($0.1398$), and Freiburg's official 16-cohort domain ($0.1457$; $13/3$, $p_{\mathrm{Holm}} \le 0.0107$ vs.\ both tuned trees; \texttt{OOF-GBMA} $p_{\mathrm{Holm}} = 0.0251$), as well as the 62 non-\texttt{hdfail} cohorts ($0.1389$ vs.\ \texttt{OOF-GBMA} $0.1391$, \texttt{GBSA-Tuned} $0.1445$, \texttt{RSF-Tuned} $0.1454$; Appendix Table~\ref{tab:main-excl-hdfail}).
In the primary panel alone ($n = 42$), although pooled mean IBS drops by $-0.0080$ ($-5.5\%$) versus raw \texttt{SurvivalPFN} (bootstrap $95\%$ CI $[-0.0204, -0.0006]$), the Wilcoxon test against \emph{uncalibrated} \texttt{SurvivalPFN} is non-significant ($20/22$, $p = 0.5605$) due to minor bidirectional recalibration jitter on tiny cohorts; holding recalibration constant (\texttt{SurvivalPFN + recal.}), our pool wins significantly in \emph{both} primary ($26/16$, $p = 0.0325$) and supplementary ($16/5$, $p = 0.0263$) panels.

\begin{table}[t]
\centering
\caption{Multi-seed continued-pretraining stability across three independent seeds ($211, 307, 401$; Part~A) and matched $40$-event-threshold pre-pooling versus post-pooling recalibration ablation (Part~B).}
\label{tab:multiseed-cal}
\footnotesize
\setlength{\tabcolsep}{4.5pt}
\begin{tabular}{lccc}
\toprule
Model / Ablation Variant & IBS $\downarrow$ & $C^{\mathrm{RMST}}_{0.8}$ $\uparrow$ & D-cal $\chi^2$ $\downarrow$ \\
\midrule
\multicolumn{4}{l}{\emph{Part A: Multi-seed continued-pretraining stability (seeds 211, 307, 401; pooled 63 cohorts)}} \\
Base-CRPS + recal. & $0.14629 \pm 0.00008$ & $0.67924 \pm 0.00009$ & $6.244 \pm 0.021$ \\
FHT-CRPS + recal. & $0.14601 \pm 0.00015$ & $0.68116 \pm 0.00027$ & $6.484 \pm 0.100$ \\
Pool(SPFN, FHT) + recal. & $0.13941 \pm 0.00014$ & $0.67967 \pm 0.00013$ & $6.321 \pm 0.011$ \\
Pool(Base, FHT) + recal. & $0.14065 \pm 0.00024$ & $0.68177 \pm 0.00016$ & $6.344 \pm 0.037$ \\
\midrule
\multicolumn{4}{l}{\emph{Part B: Matched 40-event pre-pooling vs.\ post-pooling recalibration ablation (pooled 63 / Freiburg 16)}} \\
Pool(SPFN, FHT) uncalibrated & 0.14128 / 0.14660 & 0.67968 / 0.66728 & 26.43 / 14.85 \\
Pool(SPFN, FHT) + pre-recal. & 0.13955 / 0.14595 & 0.67938 / 0.66640 & 6.40 / 6.93 \\
Pool(SPFN, FHT) + post-recal. & 0.13947 / 0.14586 & 0.67962 / 0.66699 & 6.33 / 6.42 \\
Pool(SPFN, FHT) + OOF-GBMA (post-recal.) & 0.13934 / 0.14611 & 0.67603 / 0.66620 & 6.17 / 6.38 \\
 
\bottomrule
\end{tabular}
\end{table}

\begin{table}[t]
\centering
\caption{Unified end-to-end wall-clock runtime across all 63 cohorts (split~0, measured on a single NVIDIA A100 80GB GPU for neural/foundation models and multi-core CPU for classical estimators and CPU pooling/recalibration overhead).}
\label{tab:runtime}
\footnotesize
\setlength{\tabcolsep}{5pt}
\begin{tabular}{llcccc}
\toprule
Device & Method & Cohorts & Median (s) & Mean (s) & P90 (s) \\
\midrule
A100 80GB & SurvivalPFN (single pass) & 63 & 0.015 & 1.31 & 0.23 \\
A100 80GB & SurvivalPFN + 5-fold OOF recal. & 63 & 0.093 & 1.67 & 3.42 \\
A100 80GB & FHT-CRPS + 5-fold OOF recal. & 63 & 0.092 & 1.67 & 3.39 \\
A100 80GB & \textbf{Pool(SPFN, FHT) full (OOF + post-recal.)} & 63 & 0.174 & 3.27 & 6.69 \\
A100 80GB & SIC & 62 & 0.098 & 3.03 & 1.44 \\
A100 80GB & SurvPFN (completed cohorts) & 61 & 0.024 & 1.19 & 1.67 \\
A100 80GB & SurvFM-TabPFN & 63 & 3.201 & 11.21 & 22.87 \\
A100 80GB & SurvFM-TabICL & 63 & 7.123 & 27.40 & 51.26 \\
\midrule
CPU & Pool + OOF-GBMA/recal. CPU overhead only & 63 & 0.017 & 0.09 & 0.15 \\
CPU & CoxPH & 63 & 0.036 & 0.25 & 0.26 \\
CPU & RSF (default) & 63 & 0.224 & 2.69 & 4.55 \\
CPU & GBSA (default) & 63 & 0.192 & 25.96 & 19.76 \\
 
\bottomrule
\end{tabular}
\end{table}

\paragraph{Multi-seed stability, Ranjan--Gneiting recalibration order, and wall-clock runtime.}
Table~\ref{tab:multiseed-cal} (Part~A) verifies negligible pretraining variance across three independent seeds ($211, 307, 401$): cross-seed standard deviations are $\pm 0.00014$ in pooled IBS (mean $0.13941$) and $\pm 0.00009\text{--}0.00027$ in $C^{\mathrm{RMST}}_{0.8}$---$20\text{--}45\times$ smaller than main effect sizes.
Part~B directly validates \citet{ranjan2010combining} under a matched $40$-event conformal threshold: post-pooling recalibration ($0.13947$, D-cal $6.33$) matches or improves over pre-pooling recalibration ($0.13955$, D-cal $6.40$) globally and lowers Freiburg-domain D-calibration $\chi^2$ by $7.3\%$ ($6.42$ vs.\ $6.93$).
Table~\ref{tab:runtime} confirms that complete dual-expert deployment including $5$-fold OOF passes and post-pooling recalibration executes in \textbf{$0.174\,\mathrm{s}$ median / $3.27\,\mathrm{s}$ mean} on one A100 GPU ($0.017\,\mathrm{s}$ median pure-CPU pooling/recalibration overhead)---$3.4\times$ faster than zero-shot \texttt{SurvFM-TabPFN} ($11.21\,\mathrm{s}$), $8.4\times$ faster than \texttt{SurvFM-TabICL} ($27.40\,\mathrm{s}$), and $7.9\times$ faster than CPU \texttt{GBSA} ($25.96\,\mathrm{s}$).

\begin{figure}[t]
  \centering
  \includegraphics[width=0.76\textwidth]{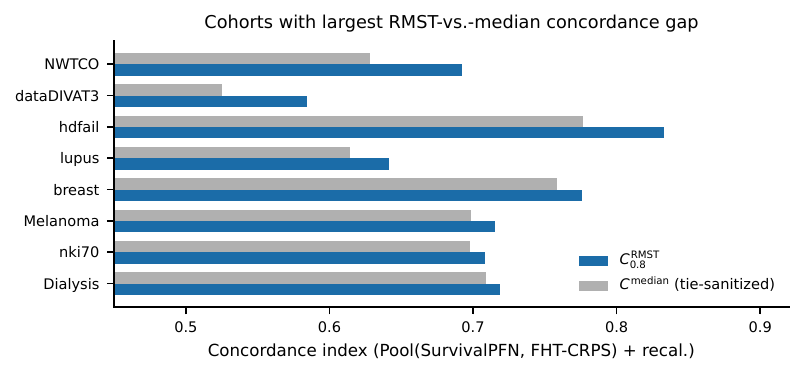}
  \caption{Comparison of finite-horizon RMST concordance ($C^{\mathrm{RMST}}_{0.8}$) against tie-sanitized median survival concordance ($C^{\mathrm{median}}$) for \texttt{Pool(SurvivalPFN, FHT-CRPS) + recal.} on the eight cohorts with the largest discrepancy. Even after fixing undefined $\infty - \infty$ errors via order-preserving projection, high-survival cohorts collapse many low-risk subjects into tied infinite medians, depressing $C^{\mathrm{median}}$ by $0.057\text{--}0.065$ on \texttt{NWTCO}, \texttt{dataDIVAT3}, and \texttt{hdfail}.}
  \label{fig:median-rmst}
\end{figure}

\paragraph{Infinite-median micro-anatomy on real survivor plateaus (verifying Proposition~\ref{prop:rmst}).}
Finally, Figure~\ref{fig:median-rmst} confirms Proposition~\ref{prop:rmst} on real high-plateau cohorts.
On \texttt{NWTCO} ($85.9\%$ censoring) and \texttt{hdfail} ($94.7\%$ censoring), our recalibrated pool predicts genuine survivor plateaus above $50\%$---yielding infinite predicted medians on $(0, \infty]$ for \textbf{$80.3\%$} and \textbf{$87.3\%$} of test subjects, respectively---whereas bounded-prior \texttt{SurvivalPFN} and \texttt{Base-CRPS} force $0.0\%$ infinite medians.
Naive median concordance ($\infty - \infty \to \mathrm{NaN}$ given zero credit) artificially collapses \texttt{NWTCO} concordance to $0.4191$ despite $-14.6\%$ lower IBS ($0.1140 \to 0.0974$) and $-89.0\%$ lower D-calibration $\chi^2$ ($16.63 \to 1.83$), and even after order-preserving finite projection of $+\infty$ medians, tying subjects with $\hat{S}(t_{\max} \mid x) > 0.5$ still depresses $C^{\mathrm{median}}$ by $0.0567\text{--}0.0645$ across \texttt{NWTCO}, \texttt{dataDIVAT3}, and \texttt{hdfail}.
Finite-horizon $\widehat{\RMST}_{\tau_{0.8}}$ \eqref{eq:rmst} restores strict stochastic-dominance ordering across all 63 cohorts.
\clearpage
\section{Limitations and Future Work}
\label{sec:limitations}

Having addressed third-party non-homologous synthetic validation, matched-budget single-factor loss/smoothing/isolation attribution ablations, exact $\mathrm{Bias}^2$--Variance decompositions across observed event counts, single-factor censoring-coupling verification, fit-only OOF evidence-adaptive shrinkage pooling, dynamic-context ablations, multi-seed stability, fit-only HPO tree baselines, trainable \texttt{SurvFM+MTLR} comparisons, and unified runtime benchmarking in this work, we highlight three remaining open directions for future study:

\begin{enumerate}[leftmargin=*,itemsep=2pt]
  \item \textbf{Expressiveness-matched static mixture-cure and piecewise-hazard training priors.}
  While our matched-budget single-factor controls (Table~\ref{tab:single-factor-ablation}) cleanly isolate open-terminal-bin latent categorical NLL, bounded-grid CRPS, $\lambda_{\mathrm{HL}} = 0.1$ terminal barrier smoothing, and within-task causal censoring isolation under the $50/50$ FHT SDE mixture prior, directly comparing continuous-time operational-time FHT SDE boundary projection against an expressiveness-matched static mixture-cure or multi-wave piecewise-hazard training prior at the same pretraining budget remains valuable to further separate continuous diffusion structural inductive bias from pure tail-support breadth.
  \item \textbf{Dense IPCW integration grids and additional emerging foundation baselines.}
  Following \citet{qi2026survivalpfn}, full-follow-up IBS integrates IPCW Brier scores on a 10-point grid with linear slope extrapolation beyond $\max T_{\mathrm{fit}}$, and our $\tau_{0.8}$ and $\tau_{0.9}$ evaluations confirm that gains persist strictly inside training support.
  Incorporating dense integration grids, censoring-weight stability diagnostics ($\hat{G}(t)$ truncation sensitivity), and direct empirical comparisons against newly released models such as \texttt{SurvICL} \citep{alberge2026survicl} as public checkpoints stabilize remains valuable.
  \item \textbf{Extension beyond static single-event right-censoring.}
  Both the first-hitting-time SDE boundary-projection prior (via multi-boundary or multi-state diffusion processes) and the compactified cure-compatible latent supervision framework extend naturally to competing risks, interval censoring, and longitudinal landmarking, where forward simulators retain complete latent trajectories even though real-world clinical observations are severely coarsened.
\end{enumerate}

\section{Conclusion}
\label{sec:conclusion}

While prior-data fitted networks invert classical per-cohort survival estimation through offline forward simulation, mainstream survival-pretrained PFNs remain constrained by prescribed bounded-support ($\Prob(T^* \le b) = 1$) or strictly proper ($\Prob(T^* < \infty) = 1$) event-time laws that assign zero prior probability to long-term survivor plateaus.
By shifting synthetic prior generation from prescribed timestamp curves to exact closed-form boundary-hitting projection of a drifted Wiener diffusion in multimodal operational time, we unified proper inverse Gaussian decay, heavy-tailed L\'evy decay, endogenous crossing curves, and improper cure atoms on the compactified half-line $(0, \infty]$ with zero numerical SDE discretization error.
Unlocking this expressive prior across heterogeneous clinical and industrial tables required three coupled statistical alignments: cure-compatible latent supervision via threshold-weighted bounded-grid CRPS and open-terminal-bin barrier smoothing on $[b_{K-1}, \infty]$; zero-gradient Generalized-Bayes shrinkage pooling (\texttt{OOF-GBMA}) and convex stacking (\texttt{OOF-Stack}) with event-adaptive post-pooling recalibration, guided by the exact $\Nev$-governed posterior marginalization $\mathrm{Bias}^2$--Variance trade-off; and plateau-compatible finite-horizon RMST concordance.
Validated across $2{,}272$ synthetic benchmark tasks plus $3{,}000$ repeated-context $\mathrm{Bias}^2$--Variance evaluations (including matched single-factor attribution controls and independent non-FHT biostatistical mechanisms) and 63 deduplicated real-world cohorts against 11 classical, HPO-tuned, and foundation baselines, our framework achieves state-of-the-art multi-horizon accuracy ($0.1393$ full IBS via \texttt{OOF-GBMA}; $0.1403$ zero-extrapolation $\IBS@\tau_{0.8}$ and $0.1383$ \texttt{common61} IBS via \texttt{OOF-Stack}) and calibration ($\chi^2 = 6.17$, $94.9\%$ pass rate) at $0.174\,\mathrm{s}$ median GPU inference.

\bibliographystyle{plainnat}
\bibliography{references}

\appendix

  \section{Mathematical Proofs}
\label{app:proofs}

\begin{proof}[Proof of Proposition~\ref{prop:nonident}]
Under $C_* \le c_{\max}$ almost surely, the observed time satisfies $T_* = \min(T_*^*, C_*) \le c_{\max}$ almost surely.
On the event $\Delta_* = 1$, we have $T_* = T_*^* \le c_{\max}$, so $\hat{f}_1(T_*) = -\frac{d}{dt}\hat{S}_1(T_*) = -\frac{d}{dt}\hat{S}_2(T_*) = \hat{f}_2(T_*)$ almost everywhere on $[0, c_{\max}]$.
On the event $\Delta_* = 0$, we have $T_* = C_* \le c_{\max}$, so $\hat{S}_1(T_*) = \hat{S}_2(T_*)$.
Hence $\mathcal{L}_{\mathrm{RCLL}}(\hat{S}_1; T_*, \Delta_*) = \mathcal{L}_{\mathrm{RCLL}}(\hat{S}_2; T_*, \Delta_*)$ almost surely.
\end{proof}

\begin{proof}[Proof of Proposition~\ref{prop:confounding}]
Fix $(X_*, \Dctx)$ and suppress them from notation; write expectations $\E[\cdot] = \E_{\theta \mid \Dctx}[\cdot]$.
For any candidate survival function $\hat{S}$ with hazard $\hat{h}(t) = \hat{f}(t)/\hat{S}(t)$ and cumulative hazard $\hat{H}(t) = \int_0^t \hat{h}(u)\,du = -\log \hat{S}(t)$, the RCLL \eqref{eq:rcll} takes the counting-process form
\[
  \mathcal{L}_{\mathrm{RCLL}}(\hat{h}; T_*, \Delta_*)
  \;=\;
  -\Delta_* \log \hat{h}(T_*) + \int_0^{\infty} \Ind(T_* \ge t)\, \hat{h}(t)\, dt.
\]
Under within-task conditional independent censoring ($T_*^* \perp C_* \mid \theta$), the conditional sub-density of an observed event at $t$ is $\E[f_\theta(t) G_\theta(t)]$ and the conditional at-risk probability is $\Prob(T_* \ge t \mid \Dctx) = \E[S_\theta(t) G_\theta(t)]$.
Taking expectations of $\mathcal{L}_{\mathrm{RCLL}}$ over $(T_*, \Delta_*)$ given $(X_*, \Dctx)$ gives
\[
  \E\big[\mathcal{L}_{\mathrm{RCLL}}(\hat{h}; T_*, \Delta_*)\big]
  \;=\;
  \int_0^{\infty}
  \Big\{
    -\E[f_\theta(t) G_\theta(t)] \log \hat{h}(t)
    + \E[S_\theta(t) G_\theta(t)]\, \hat{h}(t)
  \Big\}\, dt.
\]
For each $t > 0$ with $\E[S_\theta(t) G_\theta(t)] > 0$, the integrand is strictly convex in $\hat{h}(t) > 0$ and uniquely minimized pointwise by setting its derivative to zero, yielding \eqref{eq:rcll-tilt}.
If $G_\theta(t)$ is constant in $\theta$ across the posterior support, it cancels between numerator and denominator and $h_{\mathrm{RCLL}}(t) = h_{\Pi}(t)$.
Otherwise, writing $h_\theta(t) = f_\theta(t)/S_\theta(t)$, \eqref{eq:rcll-tilt} rewrites as the weighted average of $h_\theta(t)$ with weights proportional to $S_\theta(t) G_\theta(t)$ instead of $S_\theta(t)$, which biases $h_{\mathrm{RCLL}}(t)$ downward whenever $h_\theta(t)$ and $G_\theta(t)$ are negatively correlated (as occurs when faster-failing tasks also experience faster censoring).
\end{proof}

\begin{proof}[Proof of Proposition~\ref{prop:crps}]
Fix $z \in [b_0, b_{K-1}]$ and let $Y(z) = \Ind(T^* \le z) \in \{0, 1\}$, so that $\E[Y(z)] = F^*(z)$ (noting that when $T^* = \infty$, $Y(z) = 0$ for every $z \in [b_0, b_{K-1}]$).
Adding and subtracting $F^*(z)$ yields
\[
  \E\big[(F_p(z) - Y(z))^2\big]
  \;=\;
  \big(F_p(z) - F^*(z)\big)^2 + \mathrm{Var}(Y(z)),
\]
where $\mathrm{Var}(Y(z)) = F^*(z)(1 - F^*(z))$ does not depend on $p$.
Integrating over $z \in [b_0, b_{K-1}]$ and applying Tonelli's theorem (valid since the integrand lies in $[0, 1]$) gives the claimed $L^2$ decomposition with $C(P^*) = (b_{K-1} - b_0)^{-1} \int_{b_0}^{b_{K-1}} F^*(z)(1 - F^*(z))\, dz$.
Because the mapping $p \mapsto F_p \in L^2([b_0, b_{K-1}])$ is affine and injective on $\mathcal{P}_K$ (the first $K-1$ coordinates of $p$ uniquely determine the increments $F_p(b_{k+1}) - F_p(b_k) = p_k$, and $p_{K-1} = 1 - F_p(b_{K-1})$), the quadratic functional $p \mapsto \|F_p - F^*\|_{L^2}^2$ is strictly convex on $\mathcal{P}_K$ and admits a unique minimizer.
If $P^*$ is piecewise-uniform on each finite bin with residual tail mass $p_{K-1}^*$, then $F^* = F_{p^*}$, making $p = p^*$ the unique global minimizer.
\end{proof}

\begin{remark}[Finite-grid projection bias and auxiliary histogram smoothing]
\label{rem:crps-grid}
When $P^*$ is smooth rather than piecewise-uniform within each finite bin, the unique $L^2$ minimizer $F_p$ approximates $F^*$ up to a discretization error that vanishes as $\max_k (b_{k+1} - b_k) \to 0$ (for illustration, on a single finite bin $[0,1]$ with $F^*(z) = z^2$ and $p_1^* = 0$, the piecewise-linear $L^2$ projection yields $p_0 = 3/4$ and $p_1 = 1/4$).
Moreover, Proposition~\ref{prop:crps} characterizes the pure bounded-grid CRPS objective \eqref{eq:bounded-crps}; during continued pretraining we pair it with the lightweight auxiliary histogram-smoothing cross-entropy term ($\lambda_{\mathrm{HL}} = 0.1$) described in Appendix~\ref{app:impl}, which gently smooths finite bins while mapping $T^* = \infty$ strictly to the terminal bin $e_{K-1}$.
\end{remark}

\begin{proof}[Proof of Proposition~\ref{prop:rmst}]
Since $0 \le \hat{S}(t \mid x) \le 1$ for all $t \ge 0$, integrating over $[0, \tau]$ yields $0 \le \widehat{\RMST}_{\tau}(x) \le \tau < \infty$.
Under strict first-order stochastic dominance on $[0, \tau]$, the non-negative function $g(t) = \hat{S}(t \mid x_1) - \hat{S}(t \mid x_2) \ge 0$ is strictly positive on a set of positive Lebesgue measure, whence $\widehat{\RMST}_{\tau}(x_1) - \widehat{\RMST}_{\tau}(x_2) = \int_0^{\tau} g(t)\, dt > 0$.
\end{proof}

\section{Implementation Details and Experimental Protocol}
\label{app:impl}

\paragraph{Continued pretraining, FHT prior configuration, and auxiliary smoothing.}
Because our histogram output head matches the native architecture of \texttt{SurvivalPFN} \citep{qi2026survivalpfn}, all four controlled factorial arms (\texttt{Base-RCLL}, \texttt{Base-CRPS}, \texttt{FHT-RCLL}, \texttt{FHT-CRPS}) are initialized directly from the official open-source \texttt{SurvivalPFN} checkpoint and trained for $10{,}000$ gradient steps with identical architecture and optimizer budget, without modifying the Transformer backbone.
In the latent-time CRPS arms, \eqref{eq:bounded-crps} is combined with a small-weight auxiliary histogram-smoothing cross-entropy term ($\lambda_{\mathrm{HL}} = 0.1$) that applies narrow Gaussian smoothing ($\sigma_{\mathrm{HL}} = 0.05$) to finite outcomes while mapping cured outcomes $T^* = \infty$ strictly to the one-hot terminal bin vector $e_{K-1}$ so that cure probability mass never leaks into finite bins.
Table~\ref{tab:fht-hyperparams} lists the exact sampling configuration of the $50/50$ FHT mixture prior.

\begin{table}[htbp]
\centering
\caption{Generative configuration of the $50/50$ first-hitting-time (FHT) mixture prior used to train \texttt{FHT-RCLL} and \texttt{FHT-CRPS}.}
\label{tab:fht-hyperparams}
\footnotesize
\setlength{\tabcolsep}{4pt}
\begin{tabularx}{\textwidth}{ll>{\raggedright\arraybackslash}X}
\toprule
Component / Parameter & Value & Generative Specification \\
\midrule
Task-level mixture proportion & $0.50$ & Each batch mixes $50\%$ base survival prior tasks and $50\%$ FHT prior tasks. \\
Covariate generator & SCM-MLP & Structural causal model with random MLP edges generating tabular covariates $X$. \\
Cure-plateau regime ($\mu > 0$) & Prob.\ $0.45$ & Individual cure fraction $\pi(X) = 1 - \exp(-2\mu(X)y_0(X))$ (task mean capped at $0.55$); conditional on hitting zero ($S^* < \infty$), exact Doob $h$-transform law $S^* \mid (S^* < \infty) \sim \mathrm{IG}(y_0(X)/\mu(X),\, y_0(X)^2)$. \\
Critical heavy-tail regime ($\mu = 0$) & Prob.\ $0.15$ & Exact L\'evy (positive $1/2$-stable) hitting time $S^* = y_0(X)^2 / Z^2$ ($Z \sim \mathcal{N}(0,1)$), density tail $s^{-3/2}$. \\
Degradation regime ($\mu < 0$) & Prob.\ $0.40$ & Exact inverse Gaussian hitting time $S^* \sim \mathrm{IG}(y_0(X)/|\mu(X)|,\, y_0(X)^2)$, almost-sure failure. \\
Process parameter ranges & Log $y_0 \in [-0.5, 0.9]$ & Drift scale $\in [0.25, 1.4]$; individual time-acceleration scale $\in [0.0, 0.8]$. \\
Operational-time clocks $\Lambda_0$ & 4 families (equal) & Unbounded bijections $\Lambda_0(0)=0, \lim_{t\to\infty}\Lambda_0(t)=\infty$: Weibull (shape $\exp(\mathcal{U}[\ln 0.45, \ln 2.8])$), log-logistic (shape $\exp(\mathcal{U}[\ln 0.6, \ln 3.0])$), Gaussian-bump multi-wave (1--4 hazard peaks plus positive linear baseline hazard $h_0 \in [0.15, 1.2]$), and monotone Bernstein log-odds splines; calendar scale $\in [5, 1000]$. \\
Causally isolated censoring $C$ & 4 families (equal) & Covariate-dependent Weibull, covariate-dependent log-normal, uniform administrative, and staggered administrative; target censoring rate $\in [0.10, 0.85]$ calibrated on context-split uncured quantiles without modifying $T^*$. \\
\bottomrule
\end{tabularx}
\end{table}

\paragraph{Event-count gating and post-pooling recalibration specification.}
In \eqref{eq:pool}, the fixed heuristic logistic gate evaluated solely from the reference split's observed event count $\Nev = \sum_{i \in \Dfit} \Delta_i$ is
\begin{equation}
  w(\Nev) \;=\; \sigma\!\left(\log\frac{0.2}{0.8} + 0.04\,\Nev - \frac{3}{2}\log(1 + \Nev)\right),
  \label{eq:gate}
\end{equation}
where $\sigma(u) = (1 + e^{-u})^{-1}$.
Rather than representing a formal Bayesian model-selection derivation between two neural models, \eqref{eq:gate} is an analytic, BIC-inspired heuristic frozen prior to evaluating the 21-cohort supplementary panel: $\log(0.2/0.8)$ sets conservative baseline odds favoring the bounded prior at $\Nev = 0$; $-\frac{3}{2}\log(1 + \Nev)$ acts as a logarithmic small-sample damping term; and $+0.04\,\Nev$ smoothly releases the FHT SDE prior once several hundred events are observed, with exact equal-weight crossover $w(\Nev) = 0.5$ at $\Nev \approx 240.4$ (e.g., $w(100) \approx 0.013$, $w(185) \approx 0.139$, $w(300) \approx 0.886$, and $w(400) > 0.996$).

After forming the uncalibrated pool $p_w(x)$, we fit a single zero-leakage recalibrator on $K_{\mathrm{oof}} = 5$-fold out-of-fold survival probabilities $U_i = \hat{S}_{w,\mathrm{OOF}}(T_i \mid X_i)$ and indicators $\Delta_i$ computed on $\Dfit$:
\begin{itemize}[leftmargin=*,itemsep=1pt]
  \item $\Nev \ge 40$: right-censored conformal quantile alignment (\texttt{CSD-iPOT}; \citealp{qi2024conditional}) with empirical-Bayes shrinkage weight $\lambda_{\mathrm{EB}} = \Nev / (\Nev + 10)$ toward the identity map;
  \item $10 \le \Nev < 40$: single-parameter power recalibration $\tilde{S}(t \mid x) = \hat{S}_w(t \mid x)^{\hat{\alpha}}$ minimizing the 10-bin D-calibration $\chi^2$ statistic on out-of-fold predictions plus $(\log \alpha)^2$;
  \item $\Nev < 10$: identity map ($\hat{\alpha} = 1$).
\end{itemize}
Each individual Transformer forward pass caps context size at $2{,}048$ reference rows, and on large cohorts up to $8$ subsampled context members are ensembled (so aggregate event coverage across the ensemble scales with the full reference split $\Dfit$ used to compute $\Nev$).
Because deployment evaluates both pooled models, $5$-fold out-of-fold recalibration passes on $\Dfit$, and up to $8$-member ensembling on large cohorts, inference entails a small constant number of forward passes rather than a literal single pass, while remaining strictly zero-gradient and free of per-dataset hyperparameter search.

\paragraph{Benchmark splits, classical baseline settings, and scoring parity.}
Every cohort uses 10 event-stratified random $70\%/30\%$ train/test splits with fixed seeds $0\text{--}9$.
Imputation, categorical encoding, constant-column removal, and feature scaling are fitted strictly on each $70\%$ training split.
In the supplementary panel, two source-duplicate entries (\texttt{supplementary/nwtco} and \texttt{supplementary/support2}) are excluded prior to pooling, leaving 21 strictly deduplicated external cohorts (63 cohorts total).
Out-of-the-box (Zero-HPO) classical baselines use fixed standard parameters: \texttt{CoxPH} (ridge penalty $0.01$, max $200$ iterations), \texttt{RSF} ($200$ trees, minimum split size $10$, minimum leaf size $5$), and \texttt{GBSA} ($100$ boosting stages, learning rate $0.05$, max depth $3$, subsample $0.8$).
Fit-only hyperparameter-tuned tree baselines (\texttt{RSF-Tuned} and \texttt{GBSA-Tuned}) run $3$-fold event-stratified internal cross-validation strictly on $\Dfit$ minimizing IPCW-IBS over compact grids (\texttt{RSF-Tuned}: minimum leaf size $\in \{3, 5, 10, 20\}$, max features $\in \{\sqrt{d}, 0.5\}$; \texttt{GBSA-Tuned}: learning rate $\in \{0.03, 0.05, 0.10\}$, max depth $\in \{2, 3, 4\}$, stages $\in \{50, 100, 200\}$), achieving $100\%$ completion across all $650$ splits.
Representation-transfer baselines (\texttt{SurvFM-TabPFN+MTLR} and \texttt{SurvFM-TabICL+MTLR}) extract frozen tabular embeddings/risk features on $\Dfit$ and fit a regularized discrete-time multi-task logistic regression (\texttt{MTLR}) survival head with internal validation early stopping strictly on $\Dfit$, also completing $650/650$ splits ($0$ failures).
Dynamic-context pretraining (\texttt{FHT-DynCtx}) trains identically to \texttt{FHT-CRPS} for $10{,}000$ steps while sampling context length uniformly per microbatch over the log-spaced discrete grid $n_{\mathrm{ctx}} \in \{24, 48, 96, 192, 384, 716\}$ (holding $n_{\mathrm{query}} = 308$, max total length $1{,}024$), and multi-seed stability repeats full $10{,}000$-step continued pretraining for both \texttt{Base-CRPS} and \texttt{FHT-CRPS} across independent seeds $\{211, 307, 401\}$.
All external foundation models (\texttt{SIC}, Freiburg \texttt{SurvPFN}, \texttt{SurvFM-TabPFN}, \texttt{SurvFM-TabICL}) are executed via their official repositories in isolated environments; across all $63 \times 10$ splits, exactly 20 external splits failed (\texttt{SIC} on \texttt{hepatoCellular}, 10 splits; \texttt{SurvPFN} on \texttt{hdfail}, 10 splits, due to its feature-dimension limit) and are reported as missing without imputation.

All IBS, concordance, and D-calibration metrics are computed using pinned \texttt{SurvivalEVAL} (v0.5.1) parity routines, with an explicit distinction between strictly training-support horizons and the benchmark full-follow-up horizon.
Specifically, $\IBS@\tau_{0.8}$, $\IBS@\tau_{0.9}$, $C^{\mathrm{RMST}}_{0.8}$, and $C^{\mathrm{RMST}}_{\max}$ are evaluated strictly inside the training-derived follow-up support ($\tau \le \max T_{\mathrm{fit}}$) with zero extrapolation.
By contrast, to maintain exact benchmark comparability with \citet{qi2026survivalpfn}, full-follow-up IBS integrates IPCW Brier scores over 10 equally spaced time points spanning $[0,\allowbreak \max(\max T_{\mathrm{fit}},\allowbreak \max T_{\mathrm{test}})]$ (which depends on the test split's maximum observed time), using \texttt{SurvivalEVAL}'s standard origin-to-last-point linear slope extrapolation for $t > \max T_{\mathrm{fit}}$; as verified in Section~\ref{sec:realworld}, strictly in-support $\IBS@\tau_{0.9}$ yields the exact same top-ranked model and statistically significant gains over both recalibrated single-model arms and all external foundation baselines.
Auxiliary $\mathrm{iAUC}@\tau_{0.8}$ follows the exact training-support IPCW domain guard of \texttt{scikit-survival} (v0.28.0; \citealp{polsterl2020scikit}) without constant tail extrapolation beyond $\max T_{\mathrm{fit}}$, yielding valid scores on 55 of 63 cohorts (excluding the 8 cohorts where at least one test event exceeds $\max T_{\mathrm{fit}}$).

\section{Extended Real-World Results and Per-Panel Tables}
\label{app:extended}

\begin{figure}[htbp]
  \centering
  \includegraphics[width=\textwidth]{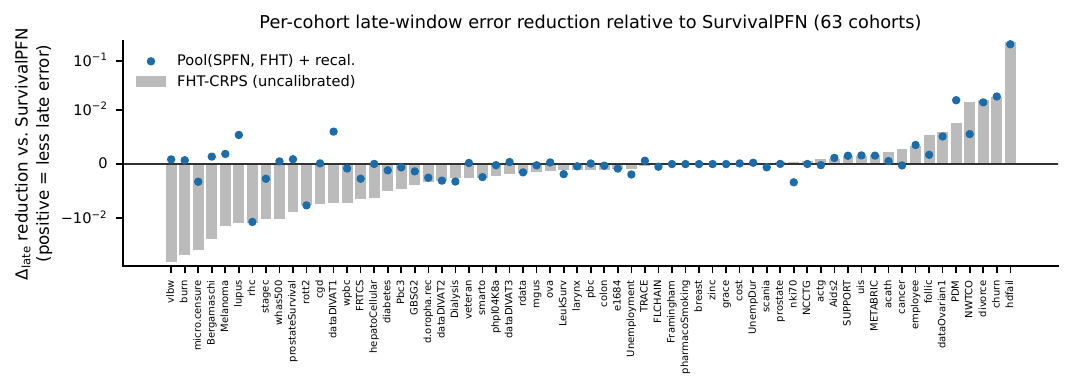}
  \caption{Per-cohort horizon-extension IBS shift reduction $\Dlate(\text{SurvivalPFN}) - \Dlate(\text{model})$ across all 63 deduplicated cohorts (positive favors the model; symlog vertical axis). Uncalibrated \texttt{FHT-CRPS} (gray bars) achieves large late-tail gains on high-event plateau/churn cohorts (right) but incurs penalties on small-event clinical cohorts (left). Event-count-gated pooling with recalibration (blue dots) neutralizes the small-cohort downside while preserving the major tail gains.}
  \label{fig:late-vs-spfn}
\end{figure}

Table~\ref{tab:main-excl-hdfail} reports the full metric summary across the 62 cohorts excluding \texttt{hdfail}, confirming that \texttt{OOF-Stack} ($0.1389$), \texttt{OOF-GBMA} ($0.1391$), and the static pool ($0.1392$) maintain the lowest full IBS, lowest $\IBS@\tau_{0.8}$ ($0.1422$ for \texttt{OOF-Stack}), and most negative horizon-extension IBS shift ($\Dlate = -0.0042$).
Table~\ref{tab:pooled-tests-stack} provides the companion Holm-adjusted paired tests for \texttt{OOF-Stack} on \texttt{common61} ($n=61$).
Tables~\ref{tab:panels-appendix} and~\ref{tab:panels-appendix-part2} provide separate per-panel breakdowns for the primary panel ($n=42$), the deduplicated supplementary panel ($n=21$), the complete-baseline primary subset ($n=40$), and Freiburg \texttt{SurvPFN}'s official domain ($n=16$).
Table~\ref{tab:iauc-appendix} reports time-dependent IPCW integrated AUC ($\mathrm{iAUC}@\tau_{0.8}$) on the 55 of 63 cohorts where every test event falls strictly within the training follow-up support.
Figure~\ref{fig:late-vs-spfn} shows the per-cohort horizon-extension shift reduction relative to raw \texttt{SurvivalPFN} across all 63 cohorts.

\begin{table}[htbp]
\centering
\caption{Macro-averaged performance across the 62 deduplicated cohorts excluding \texttt{hdfail}. $\dagger$ denotes 61 completed cohorts for \texttt{SIC}. Best value per column is in \textbf{bold}.}
\label{tab:main-excl-hdfail}
\footnotesize
\setlength{\tabcolsep}{4pt}
\resizebox{\textwidth}{!}{%
\begin{tabular}{lccccccc}
\toprule
Model & IBS $\downarrow$ & IBS@$\tau_{0.8}$ $\downarrow$ & $\Dlate$ $\downarrow$ & $C^{\mathrm{RMST}}_{0.8}$ $\uparrow$ & $C^{\mathrm{RMST}}_{\max}$ $\uparrow$ & D-cal $\chi^2$ $\downarrow$ & Pass (\%) $\uparrow$ \\
\midrule
CoxPH & 0.1546 & 0.1494 & +0.0053 & 0.6777 & 0.6777 & 13.96 & 83.1 \\
RSF & 0.1476 & 0.1434 & +0.0041 & 0.6791 & 0.6762 & 14.17 & 87.3 \\
RSF-Tuned (HPO) & 0.1454 & 0.1427 & +0.0028 & \textbf{0.6813} & \textbf{0.6791} & 17.10 & 87.9 \\
GBSA & 0.1451 & 0.1464 & -0.0012 & 0.6766 & 0.6766 & 16.37 & 83.2 \\
GBSA-Tuned (HPO) & 0.1445 & 0.1448 & -0.0003 & 0.6783 & 0.6783 & 17.89 & 85.6 \\
SIC$^{\dagger}$ & 0.1477 & 0.1502 & -0.0026 & 0.6546 & 0.6545 & 57.01 & 78.9 \\
SurvPFN & 0.1561 & 0.1445 & +0.0115 & 0.6710 & 0.6700 & 27.86 & 67.1 \\
SurvFM-TabPFN & 0.1536 & 0.1455 & +0.0081 & 0.6760 & 0.6701 & 69.76 & 45.0 \\
SurvFM-TabICL & 0.1566 & 0.1513 & +0.0053 & 0.6669 & 0.6615 & 76.45 & 38.2 \\
SurvFM-TabPFN+MTLR & 0.1643 & 0.1536 & +0.0107 & 0.6626 & 0.6619 & 25.24 & 53.4 \\
SurvFM-TabICL+MTLR & 0.1715 & 0.1609 & +0.0106 & 0.6503 & 0.6500 & 32.02 & 45.0 \\
\midrule
SurvivalPFN & 0.1417 & 0.1454 & -0.0036 & 0.6695 & 0.6698 & 12.05 & 78.7 \\
SurvivalPFN + recal. & 0.1405 & 0.1445 & -0.0040 & 0.6694 & 0.6696 & 6.39 & 95.0 \\
Base-CRPS + recal. & 0.1411 & 0.1441 & -0.0030 & 0.6766 & 0.6762 & 6.33 & 95.3 \\
FHT-CRPS & 0.1494 & 0.1486 & +0.0008 & 0.6783 & 0.6766 & 30.64 & 68.7 \\
FHT-CRPS + recal. & 0.1457 & 0.1452 & +0.0005 & 0.6784 & 0.6765 & 6.47 & 94.4 \\
FHT-DynCtx + recal. & 0.1453 & 0.1460 & -0.0007 & 0.6774 & 0.6766 & \textbf{6.01} & \textbf{96.5} \\
\midrule
Pool(SPFN, FHT) + recal. (Static) & 0.1392 & 0.1434 & \textbf{-0.0042} & 0.6771 & 0.6771 & 6.42 & 94.7 \\
Pool(Base, FHT) + recal. (Static) & 0.1405 & 0.1435 & -0.0030 & 0.6793 & \textbf{0.6791} & 6.39 & 94.7 \\
Pool(SPFN, FHT) + recal. (3-seed) & 0.1393 & 0.1434 & -0.0041 & 0.6772 & 0.6771 & 6.41 & 95.3 \\
Pool(SPFN, FHT) + OOF-GBMA & 0.1391 & 0.1433 & \textbf{-0.0042} & 0.6735 & 0.6733 & 6.25 & 94.8 \\
Pool(Base, FHT) + OOF-GBMA & 0.1406 & 0.1436 & -0.0030 & 0.6780 & 0.6773 & 6.32 & 94.8 \\
Pool(SPFN, FHT) + OOF-Stack & \textbf{0.1389} & \textbf{0.1422} & -0.0032 & 0.6796 & 0.6786 & 6.27 & 94.5 \\
 
\bottomrule
\end{tabular}%
}
\end{table}

\begin{table}[htbp]
\centering
\caption{Companion paired Holm-adjusted tests for \texttt{Pool(SPFN, FHT) + OOF-Stack} across all 61 complete-baseline cohorts (\texttt{common61}) against raw \texttt{SurvivalPFN} and all 11 external baselines.}
\label{tab:pooled-tests-stack}
\footnotesize
\setlength{\tabcolsep}{3.5pt}
\resizebox{\textwidth}{!}{%
\begin{tabular}{lccccccccc}
\toprule
 & \multicolumn{3}{c}{IBS ($\downarrow$)} & \multicolumn{3}{c}{$C^{\mathrm{RMST}}_{0.8}$ ($\uparrow$)} & \multicolumn{3}{c}{D-cal $\chi^2$ ($\downarrow$)} \\
\cmidrule(lr){2-4}\cmidrule(lr){5-7}\cmidrule(lr){8-10}
Reference model & $\Delta$ & W/L & $p_{\mathrm{Holm}}$ & $\Delta$ & W/L & $p_{\mathrm{Holm}}$ & $\Delta$ & W/L & $p_{\mathrm{Holm}}$ \\
\midrule
SurvivalPFN & -0.0029 & 41/20 & 0.0012 & +0.0103 & 42/19 & 0.0005 & -5.89 & 37/24 & 0.0089 \\
CoxPH & -0.0151 & 47/14 & 0.0001 & +0.0012 & 33/28 & 1.0000 & -7.55 & 28/33 & 1.0000 \\
RSF & -0.0087 & 47/14 & 0.0001 & +0.0001 & 31/30 & 1.0000 & -8.03 & 29/32 & 1.0000 \\
RSF-Tuned (HPO) & -0.0064 & 45/16 & 0.0003 & -0.0021 & 31/30 & 1.0000 & -11.03 & 26/35 & 1.0000 \\
GBSA & -0.0061 & 49/12 & $<10^{-4}$ & +0.0024 & 34/27 & 1.0000 & -10.24 & 41/20 & 0.0052 \\
GBSA-Tuned (HPO) & -0.0054 & 47/14 & 0.0001 & +0.0006 & 35/26 & 1.0000 & -11.80 & 41/20 & 0.0119 \\
SIC & -0.0093 & 47/14 & $<10^{-4}$ & +0.0245 & 40/21 & 0.0011 & -50.74 & 38/23 & 0.0089 \\
SurvPFN & -0.0174 & 48/13 & $<10^{-4}$ & +0.0086 & 31/30 & 1.0000 & -21.98 & 45/16 & $<10^{-4}$ \\
SurvFM-TabPFN & -0.0148 & 52/9 & $<10^{-4}$ & +0.0033 & 32/29 & 1.0000 & -64.37 & 59/2 & $<10^{-4}$ \\
SurvFM-TabICL & -0.0179 & 52/9 & $<10^{-4}$ & +0.0123 & 37/24 & 0.1227 & -71.25 & 60/1 & $<10^{-4}$ \\
SurvFM-TabPFN+MTLR & -0.0246 & 48/13 & $<10^{-4}$ & +0.0166 & 34/27 & 0.1177 & -18.69 & 57/4 & $<10^{-4}$ \\
SurvFM-TabICL+MTLR & -0.0315 & 49/12 & $<10^{-4}$ & +0.0288 & 45/16 & 0.0012 & -25.42 & 61/0 & $<10^{-4}$ \\
 
\bottomrule
\end{tabular}%
}
\end{table}

\begin{table}[htbp]
\centering
\caption{Per-panel macro-averaged metrics (Part~1): primary panel ($n=42$) and deduplicated supplementary panel ($n=21$). $\dagger$ marks partial completion (41/42 cohorts for \texttt{SIC} and \texttt{SurvPFN}).}
\label{tab:panels-appendix}
\footnotesize
\begin{tabular}{lccccc}
\toprule
Model & IBS $\downarrow$ & IBS@$\tau_{0.8}$ $\downarrow$ & $C^{\mathrm{RMST}}_{0.8}$ $\uparrow$ & $C^{\mathrm{median}}$ $\uparrow$ & D-cal $\chi^2$ $\downarrow$ \\
\midrule
\multicolumn{6}{l}{\emph{Primary panel (42 cohorts)}} \\
CoxPH & 0.1600 & 0.1450 & 0.6822 & 0.6819 & 14.63 \\
RSF & 0.1478 & 0.1368 & 0.6887 & 0.6849 & 15.57 \\
RSF-Tuned (HPO) & 0.1462 & 0.1363 & \textbf{0.6896} & \textbf{0.6863} & 20.00 \\
GBSA & 0.1471 & 0.1402 & 0.6841 & 0.6841 & 18.32 \\
GBSA-Tuned (HPO) & 0.1467 & 0.1386 & 0.6856 & 0.6856 & 20.75 \\
SIC$^{\dagger}$ & 0.1472 & 0.1418 & 0.6555 & 0.6549 & 17.54 \\
SurvPFN$^{\dagger}$ & 0.1558 & 0.1413 & 0.6725 & 0.6713 & 28.29 \\
SurvFM-TabPFN & 0.1565 & 0.1386 & 0.6813 & 0.6746 & 79.30 \\
SurvFM-TabICL & 0.1578 & 0.1442 & 0.6728 & 0.6629 & 81.87 \\
SurvFM-TabPFN+MTLR & 0.1628 & 0.1475 & 0.6703 & 0.6692 & 24.85 \\
SurvFM-TabICL+MTLR & 0.1698 & 0.1558 & 0.6552 & 0.6542 & 31.61 \\
SurvivalPFN & 0.1460 & 0.1389 & 0.6727 & 0.6693 & 12.18 \\
SurvivalPFN + recal. & 0.1448 & 0.1384 & 0.6726 & 0.6688 & 6.45 \\
Base-CRPS + recal. & 0.1473 & 0.1375 & 0.6831 & 0.6812 & 6.22 \\
FHT-CRPS & 0.1485 & 0.1413 & 0.6842 & 0.6777 & 20.74 \\
FHT-CRPS + recal. & 0.1467 & 0.1390 & 0.6843 & 0.6766 & 6.37 \\
FHT-DynCtx + recal. & 0.1483 & 0.1389 & 0.6825 & 0.6797 & \textbf{5.79} \\
Pool(SPFN, FHT) + recal. (Static) & 0.1380 & 0.1371 & 0.6813 & 0.6770 & 6.32 \\
Pool(Base, FHT) + recal. (Static) & 0.1395 & 0.1368 & 0.6856 & 0.6820 & 6.29 \\
Pool(SPFN, FHT) + OOF-GBMA & \textbf{0.1377} & 0.1371 & 0.6791 & 0.6743 & 6.21 \\
Pool(SPFN, FHT) + OOF-Stack & 0.1424 & \textbf{0.1355} & 0.6865 & 0.6837 & 6.11 \\
\midrule
\multicolumn{6}{l}{\emph{Supplementary panel (21 cohorts)}} \\
CoxPH & 0.1446 & 0.1523 & \textbf{0.6770} & \textbf{0.6770} & 12.06 \\
RSF & 0.1492 & 0.1510 & 0.6689 & 0.6644 & 10.77 \\
RSF-Tuned (HPO) & 0.1459 & \textbf{0.1496} & 0.6736 & 0.6696 & 10.62 \\
GBSA & 0.1456 & 0.1532 & 0.6691 & 0.6691 & 12.91 \\
GBSA-Tuned (HPO) & 0.1445 & 0.1517 & 0.6716 & 0.6716 & 12.77 \\
SIC & 0.1512 & 0.1609 & 0.6621 & 0.6603 & 132.81 \\
SurvPFN & 0.1565 & 0.1508 & 0.6683 & 0.6683 & 27.04 \\
SurvFM-TabPFN & 0.1544 & 0.1537 & 0.6718 & 0.6631 & 58.39 \\
SurvFM-TabICL & 0.1589 & 0.1595 & 0.6617 & 0.6538 & 70.94 \\
SurvFM-TabPFN+MTLR & 0.1635 & 0.1594 & 0.6571 & 0.6572 & 24.97 \\
SurvFM-TabICL+MTLR & 0.1703 & 0.1644 & 0.6504 & 0.6479 & 31.47 \\
SurvivalPFN & 0.1447 & 0.1527 & 0.6695 & 0.6663 & 15.47 \\
SurvivalPFN + recal. & 0.1432 & 0.1512 & 0.6694 & 0.6659 & \textbf{6.00} \\
Base-CRPS + recal. & 0.1443 & 0.1521 & 0.6712 & 0.6730 & 6.29 \\
FHT-CRPS & 0.1506 & 0.1574 & 0.6739 & 0.6713 & 49.94 \\
FHT-CRPS + recal. & 0.1443 & 0.1521 & 0.6741 & 0.6687 & 6.40 \\
FHT-DynCtx + recal. & 0.1477 & 0.1549 & 0.6734 & 0.6739 & 6.20 \\
Pool(SPFN, FHT) + recal. (Static) & 0.1425 & 0.1504 & 0.6762 & 0.6726 & 6.35 \\
Pool(Base, FHT) + recal. (Static) & 0.1432 & 0.1514 & 0.6740 & 0.6716 & 6.34 \\
Pool(SPFN, FHT) + OOF-GBMA & 0.1426 & 0.1502 & 0.6700 & 0.6652 & 6.08 \\
Pool(SPFN, FHT) + OOF-Stack & \textbf{0.1422} & 0.1500 & 0.6736 & 0.6694 & 6.35 \\
 
\bottomrule
\end{tabular}
\end{table}

\begin{table}[htbp]
\centering
\caption{Per-panel macro-averaged metrics (Part~2): complete-baseline primary subset ($n=40$) and Freiburg \texttt{SurvPFN} official domain ($n_{\mathrm{total}} \le 1{,}000, 2 \le d \le 10$; $n=16$).}
\label{tab:panels-appendix-part2}
\footnotesize
\begin{tabular}{lccccc}
\toprule
Model & IBS $\downarrow$ & IBS@$\tau_{0.8}$ $\downarrow$ & $C^{\mathrm{RMST}}_{0.8}$ $\uparrow$ & $C^{\mathrm{median}}$ $\uparrow$ & D-cal $\chi^2$ $\downarrow$ \\
\midrule
\multicolumn{6}{l}{\emph{Primary panel, all baselines complete (40 cohorts)}} \\
CoxPH & 0.1581 & 0.1462 & 0.6784 & 0.6780 & 14.74 \\
RSF & 0.1458 & 0.1388 & 0.6843 & 0.6805 & 16.15 \\
RSF-Tuned (HPO) & 0.1441 & 0.1381 & \textbf{0.6851} & 0.6819 & 20.81 \\
GBSA & 0.1438 & 0.1420 & 0.6807 & 0.6807 & 18.41 \\
GBSA-Tuned (HPO) & 0.1433 & 0.1403 & 0.6821 & \textbf{0.6821} & 20.85 \\
SIC & 0.1458 & 0.1446 & 0.6506 & 0.6502 & 17.22 \\
SurvPFN & 0.1553 & 0.1407 & 0.6717 & 0.6705 & 28.88 \\
SurvFM-TabPFN & 0.1524 & 0.1405 & 0.6779 & 0.6715 & 77.07 \\
SurvFM-TabICL & 0.1548 & 0.1464 & 0.6695 & 0.6598 & 80.98 \\
SurvFM-TabPFN+MTLR & 0.1627 & 0.1491 & 0.6653 & 0.6645 & 24.96 \\
SurvFM-TabICL+MTLR & 0.1696 & 0.1571 & 0.6503 & 0.6494 & 31.81 \\
SurvivalPFN & 0.1395 & 0.1410 & 0.6684 & 0.6652 & 10.43 \\
SurvivalPFN + recal. & 0.1383 & 0.1404 & 0.6683 & 0.6648 & 6.61 \\
Base-CRPS + recal. & 0.1387 & 0.1394 & 0.6783 & 0.6765 & 6.35 \\
FHT-CRPS & 0.1475 & 0.1430 & 0.6805 & 0.6758 & 20.97 \\
FHT-CRPS + recal. & 0.1453 & 0.1408 & 0.6806 & 0.6749 & 6.53 \\
FHT-DynCtx + recal. & 0.1432 & 0.1408 & 0.6786 & 0.6758 & \textbf{5.91} \\
Pool(SPFN, FHT) + recal. (Static) & 0.1366 & 0.1391 & 0.6767 & 0.6736 & 6.46 \\
Pool(Base, FHT) + recal. (Static) & 0.1383 & 0.1387 & 0.6811 & 0.6788 & 6.42 \\
Pool(SPFN, FHT) + OOF-GBMA & \textbf{0.1363} & 0.1391 & 0.6743 & 0.6708 & 6.35 \\
Pool(SPFN, FHT) + OOF-Stack & \textbf{0.1363} & \textbf{0.1374} & 0.6820 & 0.6792 & 6.23 \\
\midrule
\multicolumn{6}{l}{\emph{Freiburg official domain ($n\le 1000, d\le 10$; 16 cohorts)}} \\
CoxPH & 0.1524 & 0.1606 & \textbf{0.6719} & \textbf{0.6717} & 8.82 \\
RSF & 0.1525 & 0.1626 & 0.6620 & 0.6641 & 11.97 \\
RSF-Tuned (HPO) & 0.1509 & 0.1618 & 0.6619 & 0.6632 & 20.72 \\
GBSA & 0.1571 & 0.1672 & 0.6618 & 0.6618 & 10.49 \\
GBSA-Tuned (HPO) & 0.1533 & 0.1653 & 0.6603 & 0.6603 & 9.75 \\
SIC & 0.1542 & 0.1640 & 0.6549 & 0.6543 & 17.32 \\
SurvPFN & 0.1575 & 0.1620 & 0.6649 & 0.6644 & 29.49 \\
SurvFM-TabPFN & 0.1593 & 0.1630 & 0.6588 & 0.6519 & 33.48 \\
SurvFM-TabICL & 0.1643 & 0.1720 & 0.6402 & 0.6337 & 36.40 \\
SurvFM-TabPFN+MTLR & 0.1864 & 0.1817 & 0.6290 & 0.6311 & 26.28 \\
SurvFM-TabICL+MTLR & 0.1967 & 0.1941 & 0.6109 & 0.6109 & 38.34 \\
SurvivalPFN & 0.1486 & 0.1605 & 0.6633 & 0.6592 & 9.48 \\
SurvivalPFN + recal. & 0.1471 & 0.1600 & 0.6632 & 0.6592 & 6.52 \\
Base-CRPS + recal. & 0.1483 & 0.1606 & 0.6636 & 0.6658 & 6.56 \\
FHT-CRPS & 0.1554 & 0.1640 & 0.6629 & 0.6622 & 15.72 \\
FHT-CRPS + recal. & 0.1536 & 0.1635 & 0.6631 & 0.6624 & 6.62 \\
FHT-DynCtx + recal. & 0.1514 & 0.1616 & 0.6679 & 0.6686 & \textbf{6.36} \\
Pool(SPFN, FHT) + recal. (Static) & 0.1459 & 0.1592 & 0.6670 & 0.6636 & 6.42 \\
Pool(Base, FHT) + recal. (Static) & 0.1477 & 0.1602 & 0.6651 & 0.6671 & 6.54 \\
Pool(SPFN, FHT) + OOF-GBMA & 0.1461 & 0.1593 & 0.6662 & 0.6623 & 6.38 \\
Pool(SPFN, FHT) + OOF-Stack & \textbf{0.1457} & \textbf{0.1586} & 0.6676 & 0.6663 & 6.41 \\
 
\bottomrule
\end{tabular}
\end{table}

\begin{table}[htbp]
\centering
\caption{Supplementary time-dependent discrimination ($\mathrm{iAUC}@\tau_{0.8}$) under strict \texttt{scikit-survival} training-support guards (55/63 cohorts valid; 54/62 for \texttt{SIC} and \texttt{SurvPFN}). Paired comparisons show \texttt{Pool(SurvivalPFN, FHT-CRPS) + recal.} minus each reference model (unadjusted Wilcoxon $p$).}
\label{tab:iauc-appendix}
\footnotesize
\begin{tabular}{lccccc}
\toprule
Model & Valid $n$ & $\mathrm{iAUC}@\tau_{0.8}$ $\uparrow$ & $\Delta$ vs.\ Pool & W/L & $p$ \\
\midrule
CoxPH & 55 & 0.7040 & +0.0065 & 31/24 & 0.3480 \\
RSF & 55 & 0.7076 & +0.0030 & 30/25 & 0.4068 \\
GBSA & 55 & 0.7051 & +0.0055 & 31/24 & 0.1449 \\
SIC & 54 & 0.6892 & +0.0201 & 35/19 & 0.0121 \\
SurvPFN & 54 & 0.7062 & +0.0014 & 24/30 & 0.6762 \\
SurvFM-TabPFN & 55 & \textbf{0.7113} & -0.0007 & 35/20 & 0.2150 \\
SurvFM-TabICL & 55 & 0.6989 & +0.0117 & 42/13 & 0.0068 \\
\midrule
SurvivalPFN & 55 & 0.7060 & +0.0046 & 33/21 & 0.0154 \\
SurvivalPFN + recal. & 55 & 0.7060 & +0.0046 & 33/21 & 0.0130 \\
Base-CRPS + recal. & 55 & 0.7090 & +0.0016 & 35/20 & 0.0938 \\
FHT-CRPS & 55 & 0.7063 & +0.0043 & 37/17 & 0.0058 \\
FHT-CRPS + recal. & 55 & 0.7063 & +0.0043 & 31/14 & 0.0120 \\
\midrule
Pool(SurvivalPFN, FHT-CRPS) + recal. & 55 & 0.7106 & -- & -- & -- \\
Pool(Base-CRPS, FHT-CRPS) + recal. & 55 & 0.7105 & +0.0001 & 24/19 & 0.7905 \\
 
\bottomrule
\end{tabular}
\end{table}

\end{document}